\documentclass[]{visaresearch}

\usepackage{tabularx}
\usepackage{placeins}
\usepackage{tikz}

\usepackage{longtable}
\usepackage{booktabs}
\usepackage{array}
\usepackage{colortbl}
\definecolor{industrygray}{gray}{0.93}

\usetikzlibrary{positioning,calc,arrows.meta}

\title{Foundation Modeling for Payment Intelligence}

\author[1]{Yuehan Qin}
\author[2]{Yingtong Dou}
\author[1] {Chenxiao Yu}
\author[1] {Jiate Li}
\author[1] {Wei Yang}
\author[1] {Zixiang Xu}
\author[1]{Yue Zhao}
\author[2]{Yuzhong Chen}
\author[2]{Yiwei Cai}

\affiliation[1]{\textbf{University of Southern California, Los Angeles, CA}}
\affiliation[2]{\textbf{Visa Research, Foster City, CA}}

\correspondence{Yuzhong Chen \email{yuzchen@visa.com}}
\metadata[Website]{\url{https://github.com/Visa-Payment-Foundation-Modeling/visa-payment-fm}}

\abstract{
Decision-making in payment increasingly relies on heterogeneous transaction data, including text, graphs, tables, and temporal sequences.
Building intelligent systems that can understand, reason over, and forecast within transaction-centric environments has become a central challenge in payment AI. Recently, Payment Transaction Foundation Models (PTFMs), driven by large-scale pretraining and diverse model architectures, have shown strong potential across payment and banking tasks such as fraud detection,
user modeling,
and transaction representation learning. Their emergence marks a shift from task-specific machine learning models toward more unified foundation models for payment intelligence.
This paper provides a comprehensive review of PTFMs from a data-centric perspective. We first discuss major payment transaction data modalities, including textual, graph, tabular, and temporal sequence data.
We then examine how different foundation model architectures and learning paradigms address the characteristics and challenges of these data-task settings.
Finally, we discuss key challenges and future directions toward building unified, robust, and trustworthy PTFMs.
}

\begin{document}

\maketitle
\begin{figure}[!htbp]
    \centering
    \includegraphics[width=\linewidth]{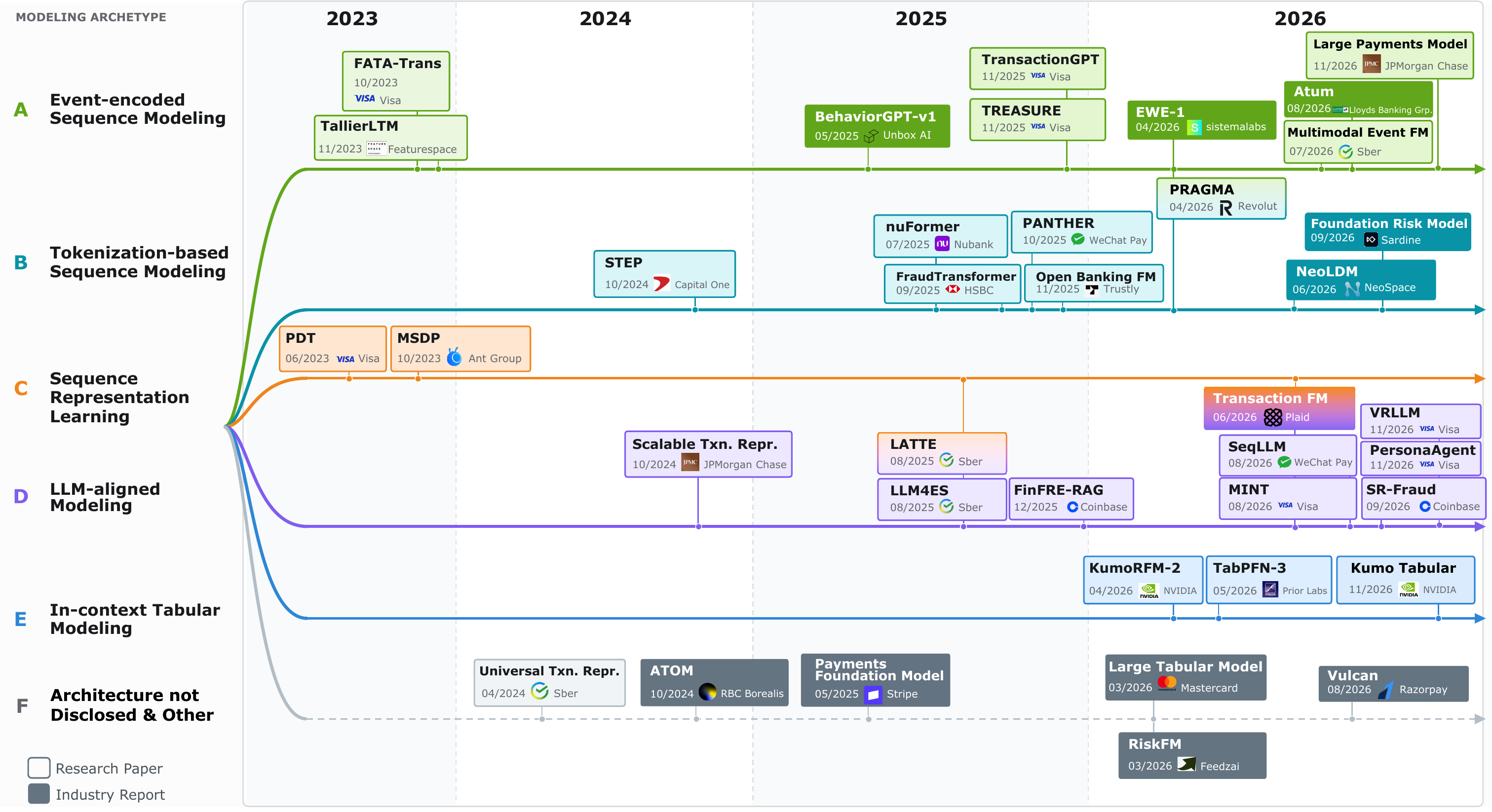}
    \caption[Evolution toward Transaction Foundation Modeling (2023--2026)]{
    Evolutionary tree toward transaction foundation modeling from 2023 to 2026. Models (with their full references in Table~\ref{tab:evolution-model-names}) are organized by architectural archetype and publication type.
    }
    \label{fig:evo_tree}
\end{figure}

\FloatBarrier
\tableofcontents

\listoffigures

\listoftables

\vspace{1cm}

\Large \textcolor{visablue}{\textbf{Paper Scope and Attribution}}

\normalsize
This paper is a technical paper that organizes research on foundation payment transaction modeling techniques through a Data–Model–Task framework and identifies open research questions. It is not a competitive assessment, commercial recommendation, or ranking of organizations, products, or services. References to organizations and their work, including Visa, are provided for scholarly attribution and technical context; they do not imply endorsement or any assessment of commercial standing or competitive superiority. The selection, ordering, and presentation of examples reflect the paper’s technical scope and organizational framework, not relative market position, and omission should not be interpreted as a negative assessment. Descriptions of models and reported results should be understood in the context of their cited sources, rather than as independent validation or like-for-like comparisons of commercial offerings.

\section{Introduction}
\label{sec:introduction}

Foundation models have fundamentally transformed applied artificial intelligence
by shifting the paradigm from task-specific learning to large-scale pretraining and adaptation to downstream tasks
\citep{openai2024gpt4technicalreport, team2023gemini, yang2025qwen3, touvron2023llamaopenefficientfoundation}.
Motivated by these successes,
researchers and practitioners in banking and payment systems have increasingly adopted foundation-model paradigms to develop unified models for transaction data towards various downstream tasks
\citep{dou2026transactiongpt, ostroukhov2026pragmarevolutfoundationmodel}.
As outlined in Figure~\ref{fig:evo_tree},
these efforts have given rise to Payment Transaction Foundation Models (PTFMs), a new generation of models designed to learn from large-scale banking and payment transaction data and support a broad range of transaction-centric tasks, including fraud detection, risk assessment, user behavior modeling, transaction representation learning, and payment decisioning.
Unlike general-purpose foundation models developed primarily for natural language and vision, PTFMs present a unique set of challenges for foundation models. Financial systems generate massive amounts of heterogeneous information spanning textual disclosures, structured tabular records, relational graph data, and multivariate temporal sequences \citep{fadeev2025lattelearningalignedtransactions,mollaev2025multimodalbankingdatasetunderstanding,Zhang_2023,rossi2020temporalgraphnetworksdeep}. Furthermore, transaction-related financial decision-making often involves complex reasoning under uncertainty, rapidly evolving environments, and stringent requirements for robustness, interpretability, privacy, and regulatory compliance \citep{fursov2021adversarialattacksdeepmodels,Chen_2026}. These characteristics make the development of general-purpose payment transaction intelligence systems substantially more challenging than conventional specialized machine learning applications.

Addressing the above domain-specific challenges has driven the recent development of specialized foundation-model architectures, pretraining objectives, and adaptation strategies for banking and payment transactions \citep{Skalski_2023,bazarova2025learningtransactionsrepresentationsinformation,dou2026transactiongpt,yeh2026treasurevisapaymentfoundation,ostroukhov2026pragmarevolutfoundationmodel}.
Driven by the growing availability of payment transaction data and advances in large-scale pretraining, recent years have witnessed rapid progress in PTFMs. Existing studies have explored foundation-model paradigms across a wide spectrum of transaction-related financial tasks, including market forecasting, risk management, fraud detection, user behavior modeling, transaction representation learning, financial question answering, report generation, portfolio optimization, and autonomous financial agents \citep{fadeev2025lattelearningalignedtransactions,Fan_2025,aminian2025fraudtransformertimeawaregpttransaction,shestov2025llm4eslearninguserembeddings,10.1145/3746252.3761504}. To support these applications, researchers have proposed a variety of model architectures and learning strategies tailored to different financial data modalities and task requirements.

Despite this growing body of literature, the field remains highly fragmented. Existing papers primarily focus on specific subareas, such as financial natural language processing \citep{tatarinov2025languagemodelingfuturefinance,DU2025102755}, financial large language models \citep{Chen_2026,li2024largelanguagemodelsfinance,Lee_2025,nie2024surveylargelanguagemodels}, financial data synthesis \citep{meldrum2025new}, time-series forecasting \citep{https://doi.org/10.1002/widm.1519,CHEN2023187}, graph learning \citep{wang2022reviewgraphneuralnetwork, kurshan2021financialcrimefraud,Cheng_2025}, or transaction fraud detection \citep{10737241, Hafez2025ASR}.
Consequently, there is still a lack of a unified perspective that systematically connects the heterogeneous payment transaction data landscape, the diverse range of transaction-related tasks, and the foundation model architectures developed to address them.

To bridge this gap, this paper presents a comprehensive review of PTFMs through a unified \emph{Data--Model--Task} perspective. Specifically, we first examine the major categories of payment transaction data, including text, tabular records, graphs, and time series. We then analyze how foundation model architectures, pretraining objectives, and adaptation strategies are designed according to the characteristics of different payment data modalities, with particular attention to the trade-offs among scalability, expressiveness, efficiency, interpretability, and generalization. Building on this data--model understanding, we further discuss representative payment transaction tasks and applications supported by PTFMs. Based on this perspective, we provide a systematic overview of recent advances in PTFMs across data modalities, data-aware model designs, representative tasks, key challenges, and future research directions.
The insights synthesized in this paper may also benefit readers working with data that share key characteristics with payment transactions.

\textbf{Literature selection criteria and time range.}
This paper reviews foundation modeling for payment transaction intelligence, emphasizing how transaction data characteristics inform model design and downstream applications.
We systematically examine representative studies published through \emph{November 2026}. Our literature collection includes peer-reviewed conference and journal papers, as well as influential preprints and tech blogs that have significantly impacted subsequent research and practice. We also briefly cover press releases related to PTFMs, highlighting industrial developments and practical applications. Papers were selected according to the following criteria: (1) the study focuses on payment transaction intelligence or closely related payment applications; (2) the study presents a methodological contribution to foundation models, including model architectures, pretraining strategies, adaptation techniques, or representation learning approaches for payment transaction data; and (3) the work provides methodological insights into data representation, task formulation, or model design.

\section{Transaction Data}
\label{sec:method}

From the data perspective, payment transaction intelligence starts from how raw payment activities are represented. Although transactions are often stored as structured records, the same underlying activity can be organized into different data modalities depending on the modeling objective. A payment event may be viewed as a tabular row with heterogeneous fields~\citep{Zhang_2023}, as one event in a temporally ordered behavioral sequence~\citep{Skalski_2023}, as an edge connecting payment entities in a transaction graph~\citep{rossi2020temporalgraphnetworksdeep}, or as a semantic object associated with textual descriptions, receipts, invoices, or merchant information~\citep{fadeev2025lattelearningalignedtransactions,Fan_2025}. Therefore, understanding transaction data requires more than listing available attributes; it requires analyzing how different representations expose different aspects of payment behavior.

\begin{figure*}[t]
    \centering
\includegraphics[width=\textwidth]{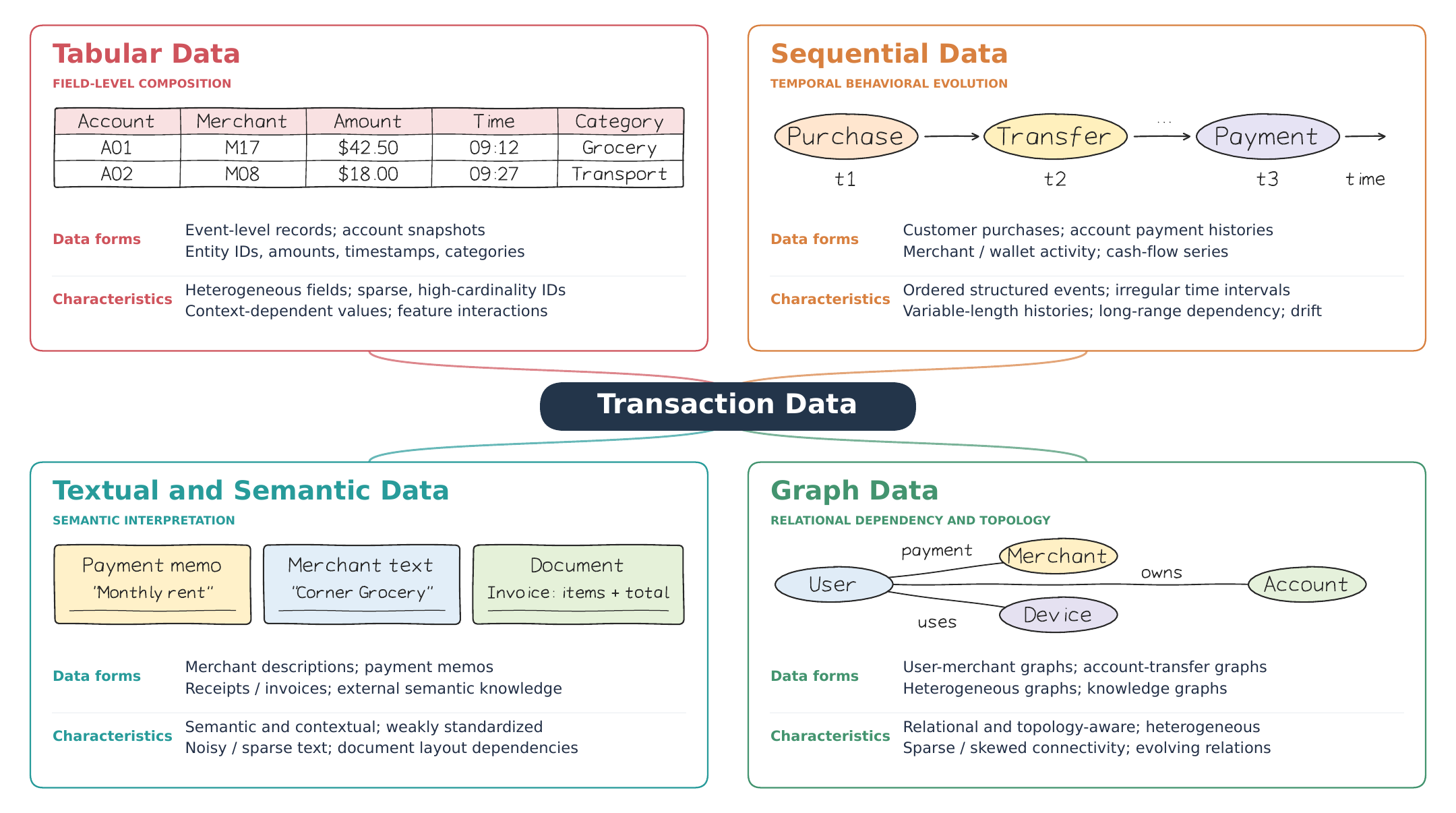}
    \caption[Payment Transaction Data]{Major representations of payment transaction data: tabular, sequential, textual, semantic, and graph data.}
    \label{fig:data}
\end{figure*}

As shown in Figure~\ref{fig:data}, we organize transaction data into several major modalities. For tabular data, the central question is what fields constitute a transaction record and how entity identifiers, numerical values, timestamps, categorical attributes, and derived behavioral statistics jointly describe an event. For sequential data, the key question is what kinds of transaction histories can be constructed, such as customer-level purchase sequences, account-level payment histories, merchant activity sequences, wallet transaction traces, or aggregated cash-flow series. For graph data, the focus shifts to how relational structures are built from transactions, including customer--merchant bipartite graphs, account-transfer graphs, and heterogeneous graphs involving customers, merchants, devices, cards, IP addresses, and locations. In addition, textual and semantic data enrich structured transactions with descriptions, memos, receipts, invoices, merchant profiles, or external knowledge, while multimodal data integrate multiple sources into a unified representation.

This data-centric taxonomy provides the foundation for the rest of the paper. Each modality captures a different structural property of transaction intelligence: tabular data emphasize field-level composition, sequential data emphasize temporal behavioral evolution, graph data emphasize relational dependency and topology, textual data emphasize semantic interpretation, and multimodal data emphasize cross-source integration. These data characteristics directly influence task formulation and model design. For example, field heterogeneity motivates field-aware tabular encoders~\citep{jiang2025representationlearningtabulardata}, temporal order motivates sequential models or temporal Transformers~\citep{wen2023transformerstimeseriessurvey}, graph topology motivates GNNs or graph foundation models~\citep{kazemi2020representationlearningdynamicgraphs}, and semantic descriptions motivate language or document understanding models~\citep{fadeev2025lattelearningalignedtransactions}. Thus, this section clarifies the representational assumptions behind each data type, while the corresponding model families, optimization objectives, and downstream trade-offs are discussed in later sections.

\subsection{Tabular Data}
\textbf{Data characteristics.}
Tabular transaction data represent the most basic yet pervasive form of structured data in payment transaction intelligence. In this representation, financial activities are organized as event-level records, where each row corresponds to a transaction, application, authorization request, or account-level observation~\citep{grover2023frauddatasetbenchmarkapplications}, and each column encodes an attribute associated with the event~\citep{jiang2025representationlearningtabulardata}.

A transaction record usually contains fields that describe both the actors involved in the event and the conditions under which the event occurs. Identifiers such as account, card, customer, merchant, device, or terminal IDs specify the participating entities~\citep{grover2023frauddatasetbenchmarkapplications}, while attributes such as transaction amount, currency, payment channel, merchant category, authorization status, and transaction type describe the financial action itself~\citep{dou2026transactiongpt}. These fields are heterogeneous: they may include continuous numerical values, categorical identifiers, timestamps, geographic indicators, processing codes, binary flags, and semi-structured operational metadata, such as authorization response codes and authentication results.
This heterogeneity is central to transaction modeling because predictive signals often emerge from interactions across field types rather than from individual attributes alone~\citep{Zhang_2023,huang2020tabtransformertabulardatamodeling,luetto2025one}.

\textbf{Entity identifiers and behavioral context.}
A key distinction between transaction tables and general tabular benchmarks lies in the role of entity identifiers~\citep{grinsztajn2022treebasedmodelsoutperformdeep,mcelfresh2024neuralnetsoutperformboosted}.
In many financial datasets, identifiers such as users, merchants, cards, accounts, and devices are sparse and high-cardinality categorical variables~\citep{grover2023frauddatasetbenchmarkapplications,jiang2025representationlearningtabulardata}. They may carry little standalone semantic meaning, yet they implicitly encode behavioral regularities and risk exposure. For example, a merchant identifier can reflect merchant-specific fraud rates, customer segments, or spending patterns~\citep{yeh2026treasurevisapaymentfoundation}, while a device or IP address may indicate account sharing, synthetic identity, or suspicious access behavior~\citep{bazarova2025learningtransactionsrepresentationsinformation}. Consequently, tabular transaction modeling often requires mechanisms that transform sparse identifiers into informative representations, such as handcrafted aggregation, target encoding~\citep{gorishniy2023revisitingdeeplearningmodels}, embedding layers~\citep{huang2020tabtransformertabulardatamodeling}, or pretrained entity representations~\citep{bazarova2025learningtransactionsrepresentationsinformation,dou2026transactiongpt}.

Transaction tables also contain contextualized numerical and temporal signals. A transaction amount, for example, cannot be interpreted independently of the user's historical spending behavior, merchant type, time of day, location, or payment channel~\citep{park2024enhancinganomalydetectionfinancial}. This contextual dependency makes transaction modeling different from standard tabular prediction, where numerical columns are often assumed to have more stable global meanings~\citep{li2024anomalydetectiontabulardata}.

\textbf{Field-aware transaction representation.}
From a foundation model perspective, field heterogeneity, sparse and high-cardinality entity identifiers, and context-dependent numerical and temporal signals create several distinctive challenges.
\textit{First}, tabular transaction data are structured and feature-based, often organized across relational tables whose records are connected through entity keys. This structure makes the data easy to be filtered, joined, queried, and aggregated in relational database systems.
The feature space is highly heterogeneous, combining continuous, categorical, temporal, and sometimes semi-structured attributes~\citep{jiang2025representationlearningtabulardata,gorishniy2023revisitingdeeplearningmodels}.
This is useful for constructing metadata, weak supervision signals, and historical behavioral features at scale. However, this relational format does not provide a natural token order or homogeneous input units. Unlike language sequences, where token order provides a strong structural prior, the meaning of a tabular value is inseparable from its column identity, data type, and financial context~\citep{huang2020tabtransformertabulardatamodeling,somepalli2021saintimprovedneuralnetworks}. Therefore, transaction tables cannot be directly treated as language sequences without carefully designing tokenization schemes, field embeddings~\citep{huang2020tabtransformertabulardatamodeling}, numerical encoders~\citep{gorishniy2023revisitingdeeplearningmodels}, and type-specific representations~\citep{jiang2025representationlearningtabulardata}.

\textit{Second}, transaction tables are often interaction-driven, imbalanced, and institution-specific. Risk, fraud, conversion, or creditworthiness usually depends on combinations of user behavior, merchant characteristics, transaction context, and temporal patterns rather than on individual fields alone~\citep{huang2020tabtransformertabulardatamodeling,Zhang_2023,10737241}. \textit{Third}, many important categorical variables are sparse and high-cardinality, which makes naive one-hot encoding inefficient and limits generalization to unseen or rare entities~\citep{gorishniy2023revisitingdeeplearningmodels}. At the same time, transaction data are commonly affected by extreme class imbalance and scarcity~\citep{chen2025yearoveryeardevelopmentsfinancialfraud}, especially in fraud detection and anti-money laundering scenarios~\citep{10737241}, where suspicious events constitute only a small proportion of all observations or are severely underreported~\citep{Hafez2025ASR}. Payment transaction data are also sensitive, regulated, and institution-specific, which restricts benchmark availability and complicates reproducibility across studies.
These characteristics motivate field- and type-aware representations for tabular transaction data, where column identity, data type, sparse entity identifiers, contextual financial meaning, and numerical--categorical differences all affect how records should be encoded. Table structure can also support reconstruction~\citep{shenkar2022anomaly}, contrastive learning across entity histories~\citep{bazarova2025learningtransactionsrepresentationsinformation}, or metadata-aware representation learning~\citep{somepalli2021saintimprovedneuralnetworks}. Since tabular records often compress temporal and relational information into structured features, they may be complemented by sequential or graph-based modules when explicit behavioral dynamics or entity dependencies are important.

\textbf{Compressed temporal and relational signals.}
In conventional supervised pipelines, transaction tables are often cast into a row-wise prediction format, where each transaction, application, or account snapshot is treated as one training instance. However, this formulation should not be confused with an assumption that transactions are inherently independent. Instead, temporal, behavioral, and relational dependencies are often compressed into engineered columns such as rolling counts, velocity indicators, customer profiles, merchant-level statistics, or cross-entity aggregations~\citep{lucas2019datasetshiftquantificationcredit}.
For foundation models, this row-wise formulation is insufficient because reusable representations must capture not only within-row feature interactions, but also cross-row, temporal, and entity-level regularities.

Recent tabular foundation model research suggests several ways to learn transferable representations from structured fields, including attention-based feature interaction modeling~\citep{huang2020tabtransformertabulardatamodeling}, masked or contrastive learning, row-column attention~\citep{somepalli2021saintimprovedneuralnetworks}, transfer learning~\citep{gorishniy2023revisitingdeeplearningmodels}, and in-context tabular prediction~\citep{hollmann2025accurate}. Extensions further scale in-context tabular prediction to larger and broader structured-data settings, including many-class classification, probabilistic prediction, relational data, tabular-text data, and time-series data~\citep{grinsztajn2026tabpfn3technicalreport}. For transaction data, these methods are relevant because they reduce reliance on manual feature engineering while modeling interactions among heterogeneous fields. At the same time, transaction tables have distinctive structure: entity behavior, temporal drift, class imbalance, privacy constraints, and historical aggregation often shape the meaning of individual records~\citep{zhu2021tatqaquestionansweringbenchmark}. They should therefore be viewed not simply as independent feature vectors, but as compressed representations of complex financial interactions, motivating field-aware~\citep{dou2026transactiongpt}, entity-aware~\citep{yeh2026treasurevisapaymentfoundation}, temporal, behavior-conditioned~\citep{Skalski_2023}, and hybrid tabular-sequential or tabular-graph designs. Representative applications include transaction categorization~\citep{fadeev2025lattelearningalignedtransactions}, fraud and risk scoring, credit assessment, churn prediction, customer lifetime value estimation~\citep{bazarova2025learningtransactionsrepresentationsinformation}, and merchant profiling~\citep{Fan_2025}.

In summary, tabular transaction data provide the most direct structured representation of financial events, but their modeling difficulty lies in the fact that much of their meaning is implicit. A transaction table compresses entity relationships, temporal behavior, contextual signals, and historical statistics into a fixed set of columns. Understanding this compressed structure is essential for designing foundation models that go beyond generic tabular learning and are better aligned with the needs of payment transaction intelligence.

\subsection{Sequential Data}
\label{subsec:sequential_transaction_data}

\textbf{Temporal behavioral histories.}
Sequential transaction data reorganize event-level transaction records into temporally ordered behavioral histories. Compared with tabular transaction data, which describe individual events as structured feature vectors, sequential representations preserve the order in which transactions occur for a given entity~\citep{Skalski_2023}, such as a customer, account, card~\citep{Branco_2020}, merchant, wallet address, or device~\citep{mollaev2025multimodalbankingdatasetunderstanding}. A sequence is typically constructed by grouping transactions according to an entity identifier~\citep{shestov2025llm4eslearninguserembeddings} and sorting them by timestamp~\citep{Zhang_2023,wen2023transformerstimeseriessurvey}. Depending on the application domain, the resulting sequence may consist of purchases, payments~\citep{braithwaite2026spendingneedsattentionmodeling}, transfers, refunds, failed attempts, or account activities~\citep{mollaev2025multimodalbankingdatasetunderstanding}.

\textbf{Structured events as sequence elements.}
A distinctive property of sequential transaction data is that each sequence element is itself a structured event rather than a simple discrete token. A transaction may contain amount, merchant, timestamp, category, channel, location, device, and authorization information. In practice, transaction-sequence models may jointly encode numerical, categorical, and textual attributes within each event, allowing heterogeneous transaction information to be preserved before modeling the temporal history~\citep{braithwaite2026spendingneedsattentionmodeling}. Thus, sequential transaction data combine intra-event heterogeneity with inter-event ordering. This makes them different from conventional language sequences, where tokens are relatively homogeneous, and from standard time series, where observations are often defined on a fixed temporal grid. Recent payment foundation models therefore explicitly convert structured transaction records into sequence representations that preserve both field semantics~\citep{dou2026transactiongpt} and temporal order~\citep{yeh2026treasurevisapaymentfoundation}.

\textbf{Sequence granularity and temporal dynamics.}
The construction of transaction sequences can vary in granularity. At the event level, each transaction is preserved as an individual step~\citep{Skalski_2023}, which retains fine-grained ordering and timing information~\citep{aminian2025fraudtransformertimeawaregpttransaction}. At the window level, transactions are aggregated into daily, weekly, monthly, or session-level summaries, reducing sequence length but losing some event-level details. Some studies further adopt hierarchical constructions, where raw transactions are grouped into sessions, billing cycles, or account periods~\citep{10.1145/3746252.3761504,mollaev2025multimodalbankingdatasetunderstanding}. These choices determine the temporal resolution~\citep{Zhang_2023}, behavioral context, and sequence length available for representation learning~\citep{10.1145/3336191.3371786}.

Another important feature of transaction sequences is variable length. Different users, accounts, or merchants may have substantially different activity levels~\citep{mollaev2025multimodalbankingdatasetunderstanding,shestov2025llm4eslearninguserembeddings}. Some entities have dense transaction histories, while others have sparse or newly observed records. This creates a cold-start and sparsity problem for sequential modeling. Long histories provide rich behavioral context but introduce computational challenges~\citep{10.1145/3746252.3761504}, while short histories limit the amount of information available for representation learning~\citep{feng2023constantmemoryattentionblock}. Therefore, models for sequential transaction data must balance the need for long-range context with constraints on memory, context length~\citep{wen2023transformerstimeseriessurvey}, and inference latency~\citep{li2025panthergenerativepretraininglanguage}.

Sequential transaction data also introduce strong non-stationarity. Consumer behavior, merchant activity, fraud strategies, payment infrastructure, and macroeconomic conditions may all change over time. As a result, historical transaction patterns may not remain stable across different periods~\citep{lucas2019datasetshiftquantificationcredit}. In risk-sensitive applications, this issue becomes even more pronounced because adversarial actors may actively adapt to detection systems~\citep{aminian2025fraudtransformertimeawaregpttransaction,10.1145/3641857}. Therefore, sequential transaction modeling must account for temporal drift, changing behavioral distributions, and evolving decision boundaries. This motivates the use of time-aware representation learning~\citep{Zhang_2023}, continual adaptation, and pretraining objectives that capture both stable behavioral regularities~\citep{10.1145/3627673.3680078} and recent deviations~\citep{butvinik2026temporal}.

Similarly, timestamps, transaction intervals~\citep{dou2026transactiongpt,Zhang_2023}, account age, time since last activity, and rolling-window statistics provide a partial view of behavioral dynamics even when the data are not explicitly modeled as sequences~\citep{jiang2025representationlearningtabulardata}. This is especially important in fraud detection and risk modeling, where behavior is non-stationary and adversarial patterns evolve over time.
Prior work on credit card fraud detection has explicitly studied dataset shift and concept drift, showing that purchase behavior and fraud strategies change over time~\citep{lucas2019datasetshiftquantificationcredit}.
The Bank Account Fraud dataset suite also highlights temporal dynamics, significant class imbalance, and dataset bias as realistic challenges for tabular financial fraud detection~\citep{NEURIPS2022_d9696563}.
In practice, many transaction tables combine raw event attributes with derived behavioral statistics, such as recent transaction counts, velocity indicators, spending deviation, merchant-level risk profiles, or failure frequency over multiple time windows. Thus, each row describes an individual event, but many columns encode historical, temporal, or relational information compressed into structured features~\citep{arik2020tabnetattentiveinterpretabletabular,popov2019neuralobliviousdecisionensembles,abutbul2020dnfnetneuralarchitecturetabular,Fan_2025}.

\textbf{Sequence-aware foundation modeling.}
The combination of structured event attributes, temporal ordering, varying sequence granularity and history length, and non-stationary behavior has direct implications for foundation model design. Sequential transaction models must decide whether to encode each transaction as a compact event-level token or decompose it into multiple field-level tokens. Event-level tokenization is more scalable for long histories, while field-level tokenization better preserves intra-transaction structure at the cost of longer sequences. Time information also requires explicit encoding, because transaction intervals are irregular and cannot be fully captured by ordinary positional embeddings. As a result, recent transaction foundation models incorporate transaction-specific tokenization~\citep{li2025panthergenerativepretraininglanguage}, metadata encoding~\citep{dou2026transactiongpt}, temporal embeddings~\citep{ostroukhov2026pragmarevolutfoundationmodel}, payment-system signals~\citep{yeh2026treasurevisapaymentfoundation}, or time-aware objectives to align Transformer backbones with the structure of payment histories.

Sequential transaction data support classification, behavioral modeling, and future prediction tasks, including payment fraud detection~\citep{Branco_2020,aminian2025fraudtransformertimeawaregpttransaction}, anti-money laundering~\citep{10.1145/3627673.3680078}, churn prediction, default prediction~\citep{bazarova2025learningtransactionsrepresentationsinformation}, and behavioral risk assessment~\citep{10.1145/3746252.3761504}, customer representation learning~\citep{bazarova2025learningtransactionsrepresentationsinformation} and anomaly-aware behavioral modeling~\citep{dou2026transactiongpt,10.1145/3627673.3680078}, future-transaction forecasting~\citep{Skalski_2023,bazarova2025learningtransactionsrepresentationsinformation,yeh2026treasurevisapaymentfoundation,mollaev2025multimodalbankingdatasetunderstanding,yeh2020multifuturemerchanttransactionprediction}, and personalized recommendation~\citep{braithwaite2026spendingneedsattentionmodeling,yeh2026treasurevisapaymentfoundation}.

In summary, sequential transaction data transform payment transaction event records into temporal behavioral trajectories. Their modeling difficulty arises from the coexistence of structured event fields, irregular time intervals, variable-length histories, long-range dependencies, and non-stationary behavior. Understanding these properties is essential for designing transaction foundation models that can learn from large-scale payment histories.

\subsection{Textual and Semantic Data}
\label{subsec:textual_semantic_transaction_data}
\textbf{Semantic meaning layer.}
Textual and semantic transaction data provide a complementary representation of payment activities by attaching human-readable
meanings to otherwise structured transaction records. While tabular and sequential transaction data primarily describe payment events through identifiers, numerical values, timestamps, and categorical fields, textual and semantic data expose the descriptive~\citep{fadeev2025lattelearningalignedtransactions}, contextual~\citep{sakhno2026financialtransactionretrievalcontextual}, and institutional information associated with a transaction~\citep{Fan_2025}. Such information may appear in merchant names, payment memos, remittance messages, invoices, receipts, customer service records, dispute descriptions, product descriptions, merchant webpages, regulatory reports, or transaction metadata. Compared with structured transaction fields, these sources are often more semantic and less standardized~\citep{li2024largelanguagemodelsfinance}: they may appear as short text snippets, free-form notes, semi-structured documents, or unstructured external descriptions~\citep{nie2024surveylargelanguagemodels}. As a result, they provide richer contextual meaning but also introduce greater variability in format, vocabulary, and granularity~\citep{tatarinov2025languagemodelingfuturefinance}.

\textbf{Transaction text and document evidence.}
A common source of textual transaction data is merchant- and payment-related descriptions. Merchant names, merchant category descriptions, payment references, transaction notes, and remittance messages often provide semantic clues that are not fully captured by numerical or categorical fields. For example, two merchants may share similar transaction statistics but belong to different business purposes, while a payment memo may reveal whether a transfer corresponds to rent, payroll, reimbursement, online shopping, or suspicious repeated activity. Such textual fields can support tasks such as merchant classification, transaction categorization~\citep{fadeev2025lattelearningalignedtransactions}, semantic enrichment, payment memo normalization, and counterparty understanding~\citep{Fan_2025}.

Another important source is document-style transaction evidence, including receipts, invoices, bills, contracts, forms, and statements. These documents contain both textual content and layout structure, such as item names, prices, tax information, merchant addresses, dates, totals, and payment terms. Unlike plain text, payment documents are semi-structured or unstructured: the meaning of a token often depends on its position, neighboring fields, and document layout. Document understanding models such as LayoutLM-style architectures~\citep{xu2022layoutlmv2multimodalpretrainingvisuallyrich} and OCR-free document models~\citep{kim2022ocrfreedocumentunderstandingtransformer} have shown the importance of jointly modeling text, layout, and visual structure for form and receipt understanding. Public datasets such as SROIE~\citep{Huang_2019} and CORD~\citep{Park2019CORDAC} further illustrate the need to extract structured information from receipts and invoices, which is highly relevant for transaction verification, expense management, merchant understanding, and transaction categorization.

\textbf{External semantic enrichment.}
Textual and semantic transaction data can also be constructed by enriching structured records with external knowledge. For instance, merchant identifiers can be linked to merchant descriptions, business categories, websites, geolocation information, product taxonomies, or industry classification systems. Account or transaction codes can be mapped to institutional descriptions, regulatory categories, or accounting semantics.
These enriched representations help reduce the ambiguity of opaque identifiers and enable models to reason over transaction intent, business context, counterparty type, and entity role.
Recent financial language models~\citep{araci2019finbertfinancialsentimentanalysis} and domain-adapted LLMs~\citep{wu2023bloomberggptlargelanguagemodel,yang2025fingptopensourcefinanciallarge}
demonstrate the value of financial payment text pretraining for learning domain-specific semantic representations.

Another line of work incorporates textual information into transaction modeling. Some studies convert structured transaction attributes into natural-language representations~\citep{tan2026understandingstructuredfinancialdata}, while others generate textual descriptions from transaction sequences~\citep{shestov2025llm4eslearninguserembeddings} or aggregated behavioral information~\citep{fadeev2025lattelearningalignedtransactions}. Related approaches further align transaction representations with textual descriptions~\citep{Fan_2025} or combine transaction embeddings with language-based inputs~\citep{raman2024scalablerepresentationlearningmultimodal}.

\textbf{Noisy and contextual semantics.}
Compared with tabular and sequential transaction data, textual and semantic data introduce distinct modeling challenges. First, textual fields are often noisy, sparse, and weakly standardized~\citep{tatarinov2025languagemodelingfuturefinance}. Merchant names may contain abbreviations, aliases, legal suffixes, spelling variations, or processor-specific formatting~\citep{Fan_2025}. Payment memos may be incomplete, informal, or intentionally obfuscated, and many transactions may contain little or no useful text beyond a short merchant descriptor~\citep{fadeev2025lattelearningalignedtransactions}. Second, transaction-related text is highly contextual~\citep{sakhno2026financialtransactionretrievalcontextual}: a phrase may be ambiguous without associated amount, timestamp, counterparty, merchant category, channel, or historical behavior~\citep{fadeev2025lattelearningalignedtransactions,Fan_2025}. Third, document-style transaction evidence introduces layout~\citep{Xu_2020} and visual dependencies~\citep{xu2022layoutlmv2multimodalpretrainingvisuallyrich} that cannot be represented by plain token sequences alone~\citep{kim2022ocrfreedocumentunderstandingtransformer}. Finally, semantic enrichment may rely on external knowledge bases~\citep{lewis2021retrievalaugmentedgenerationknowledgeintensivenlp}, merchant databases, or entity resolution pipelines~\citep{sakhno2026financialtransactionretrievalcontextual}, which can introduce coverage gaps, linkage errors, and privacy concerns~\citep{nie2024surveylargelanguagemodels}.

Textual and semantic transaction data complement structured records by adding a meaning layer about counterparty identity, business activity, payment purpose, and supporting evidence. Earlier approaches often relied on rule-based methods, lexical features, word embeddings, or recurrent encoders~\citep{DU2025102755}, while recent methods increasingly use pretrained language, document, retrieval, or multimodal representations to handle richer semantic evidence~\citep{li2024largelanguagemodelsfinance}. Such data may come from short transaction text, merchant or product metadata, receipts, invoices, and external knowledge, but these sources are often noisy, sparse, ambiguous, domain-specific, and tightly coupled with structured attributes~\citep{fadeev2025lattelearningalignedtransactions,Fan_2025}. This makes it important to align textual information with structured transaction fields, document layout or visual evidence~\citep{xu2022layoutlmv2multimodalpretrainingvisuallyrich}, and external contextual knowledge~\citep{sakhno2026financialtransactionretrievalcontextual}. Learning signals commonly recover, align, or contextualize transaction meaning through masked language modeling~\citep{wu2023bloomberggptlargelanguagemodel}, sequence-to-sequence normalization, contrastive text--structure alignment~\citep{fadeev2025lattelearningalignedtransactions}, document-level reconstruction, or retrieval-based association~\citep{lewis2021retrievalaugmentedgenerationknowledgeintensivenlp}. Representative tasks include merchant classification, transaction categorization~\citep{fadeev2025lattelearningalignedtransactions}, semantic enrichment~\citep{sakhno2026financialtransactionretrievalcontextual}, receipt and invoice understanding~\citep{xu2022layoutlmv2multimodalpretrainingvisuallyrich}, and payment memo normalization.

In summary, textual and semantic transaction data help interpret what a transaction refers to, who the counterparty is, what business activity is involved, and how the transaction should be categorized, enriched, or verified. Their main difficulty lies in the coexistence of semantic richness, unstructured formats, contextual ambiguity, noisy text, sparse descriptions, and domain-specific terminology. Understanding these characteristics is essential for designing foundation models that can integrate structured transaction records with language-based, document-based, and knowledge-enriched evidence.

\subsection{Graph Data}
\label{subsec:graph_transaction_data}
\textbf{Relational transaction structures.}
Graph transaction data represent payment activities as relational structures among entities. While tabular data describe transactions as event-level records and sequential data organize them into temporal histories, graph data explicitly model the interactions among users, accounts, merchants~\citep{wang2022reviewgraphneuralnetwork}, devices, cards, locations, wallets, and transactions~\citep{kurshan2021financialcrimefraud,Cheng_2025}. In this representation, entities are represented as nodes, and financial payment or behavioral relationships are represented as edges. A graph may be constructed from purchase interactions, account transfers~\citep{egressy2024provablypowerfulgraphneural}, shared devices, common IP addresses, merchant-customer relations, card usage, address co-occurrence~\citep{kurshan2021financialcrimefraud}, or blockchain token flows~\citep{Hu_2023}. As a result, graph transaction data expose relational dependencies that are often compressed or hidden in tabular features and sequential histories.

\textbf{Graph construction schemas.}
From a construction perspective, graph transaction data can be represented at different levels of granularity and with different entity schemas. Entity-level graphs connect users, accounts, merchants, devices, cards, wallets, or addresses through observed financial payment and behavioral interactions, whereas transaction-level graphs treat individual transactions as nodes and connect them when they share entities, occur within nearby time windows, involve common locations, or exhibit similar behavioral patterns. Depending on the entities and relations retained, these graphs may be bipartite, multipartite, heterogeneous, or projected into simpler homogeneous networks.

A common construction is the user--merchant bipartite graph, where users and merchants are represented as two types of nodes and purchase events form edges between them~\citep{dai2023pdt}. This structure is useful for modeling customer--merchant interactions, merchant profiling, transaction recommendation~\citep{wang2022reviewgraphneuralnetwork}, and abnormal merchant behavior~\citep{Cheng_2025}. Another construction is the account-transfer graph, where nodes represent bank accounts, wallets, or addresses, and directed edges represent money transfers. Such graphs are common in anti-money laundering~\citep{egressy2024provablypowerfulgraphneural}, financial payment crime detection~\citep{kurshan2021financialcrimefraud}, and blockchain analytics~\citep{Hu_2023}, where the direction, amount, frequency, and timing of transfers are essential for understanding fund flows. More complex settings use heterogeneous transaction graphs, which include multiple node types such as users, accounts, merchants, devices, cards, IP addresses, phone numbers, and locations~\citep{Cheng_2025}, as well as multiple edge types such as payment, login, ownership, device sharing, co-location, and transfer relations~\citep{WANG2024486}. These heterogeneous graphs are particularly important in fraud detection~\citep{kurshan2021financialcrimefraud}, where suspicious behavior may emerge from combinations of weak signals across different entity types~\citep{WANG2024486}.

Knowledge graphs offer a semantically enriched form of heterogeneous transaction graph by representing facts as typed subject--relation--object triples~\citep{10.1145/3447772} under a schema or ontology~\citep{9416312}. In transaction settings, payments can be linked to payers, payees, accounts, cards, merchants, devices, IPs, locations, timestamps, currencies, and categories, while also incorporating contextual knowledge such as ownership, merchant types, corporate hierarchies, sanctions status, and relations extracted from documents~\citep{9416312}. This semantic layer makes relation types explicit and supports multi-relational and multi-hop reasoning across transaction and contextual data. Such representations are useful for fraud detection, anti-money laundering, customer identity verification~\citep{kurshan2021financialcrimefraud}, entity resolution, credit-risk analysis, and regulatory compliance~\citep{wang2022reviewgraphneuralnetwork}, where evidence often spans multiple sources and relation types. They can be constructed by mapping structured records to a domain schema, resolving duplicate entities, extracting entities and relations from text, and adding time-stamped transaction facts. Models such as R-GCNs, knowledge-graph embeddings, relation prediction~\citep{10.1145/3447772}, entity alignment, and path- or rule-based reasoning can further recover missing links and provide interpretable evidence chains~\citep{9416312}.

\textbf{Relational dependency and temporal evolution.}
The defining characteristic of graph transaction data is relational dependency. A transaction or entity may appear normal in isolation but suspicious when considered together with its neighbors, counterparties, or shared infrastructure. For example, multiple accounts connected to the same device~\citep{kurshan2021financialcrimefraud}, several merchants associated with overlapping customer groups, or repeated transfers through intermediate accounts may indicate coordinated behavior~\citep{Cheng_2025}.
Graph representations make such higher-order patterns explicit by allowing models to become topology-aware: they can aggregate information from local neighborhoods, paths, communities, and subgraphs, and therefore capture dependencies that arise from network position rather than from node attributes alone~\citep{kipf2017semisupervisedclassificationgraphconvolutional,hamilton2018inductiverepresentationlearninglarge,veličković2018graphattentionnetworks}.
This is especially important for detecting fraud rings, mule networks, collusive merchants, and other coordinated payment activities that cannot be fully captured by independent transaction records.

Graph transaction data are often heterogeneous, sparse, and highly skewed. Different node and edge types carry different semantics~\citep{wang2022reviewgraphneuralnetwork}, and their degree distributions are usually long-tailed: a small number of merchants, accounts, devices, or addresses may have very high connectivity, while most entities have few observed interactions~\citep{Cheng_2025}. Edge attributes such as amount, timestamp, transaction type, channel, or risk status further enrich the graph but also make modeling more complex. In addition, payment graphs are usually dynamic~\citep{kazemi2020representationlearningdynamicgraphs}. New transactions continuously create edges~\citep{rossi2020temporalgraphnetworksdeep}, new entities enter the system, and existing relationships evolve over time~\citep{kazemi2020representationlearningdynamicgraphs}.
Dynamic modeling is particularly important in fraud and risk applications because suspicious relationships, coordinated groups, and adversarial strategies may develop gradually~\citep{WANG2024486} or change rapidly over time~\citep{10.1145/3641857}. Models such as dynamic heterogeneous graph encoders and graph-stream anomaly detectors consequently combine structural information with timestamps, evolving neighborhoods, and recent behavioral signals.

Graph transaction data can be static or dynamic. In static settings, transactions are accumulated into a graph over a fixed observation window. In dynamic settings, new transactions continuously update the graph topology, creating temporal edges, evolving neighborhoods~\citep{WANG2024486}, or graph snapshots~\citep{10.1145/3641857}.

\textbf{Graph-aware foundation modeling.}
These properties make graph transaction data the relational layer of payment intelligence. At the data level, the central question is how entities, edges, timestamps, relation types, and graph construction rules expose dependencies that are not visible from isolated transaction records or single-entity histories. Such dependencies support representative tasks including fraud detection~\citep{WANG2024486}, anti-money laundering~\citep{egressy2024provablypowerfulgraphneural}, fraud-ring detection~\citep{Cheng_2025}, entity resolution, merchant risk assessment, customer--merchant relation modeling~\citep{wang2022reviewgraphneuralnetwork}, and blockchain analytics such as address classification, illicit activity detection~\citep{Hu_2023}, and the analysis of fund-flow relationships among transactions and addresses~\citep{elmougy2023demystifying}. Knowledge-graph variants further emphasize relation semantics, entity types~\citep{10.1145/3447772}, temporal qualifiers, provenance, and traceable multi-hop evidence, especially when transaction facts are linked with external or unstructured sources~\citep{9416312}. These properties also determine what graph representations need to preserve: heterogeneous relations, temporal evolution, local and long-range structure, and reusable node-, edge-, or subgraph-level signals.

Despite their advantages, graph transaction data also introduce several challenges. Graph construction is often domain-dependent~\citep{wang2022reviewgraphneuralnetwork}, and different choices of nodes, edges, time windows, and projection rules can lead to substantially different model behavior~\citep{Cheng_2025}. Financial payment graphs are also sensitive and privacy-constrained because edges may reveal relationships among customers, merchants, devices, or accounts. Large-scale transaction graphs can contain millions or billions of edges, making full-graph training expensive and motivating sampling, mini-batching, or distributed graph learning~\citep{xu2024genai}. Moreover, the continuous arrival of transactions further increases the cost of maintaining up-to-date representations in large dynamic and heterogeneous graphs~\citep{WANG2024486}. Finally, graph models may propagate noisy or biased signals through neighborhoods, which is particularly risky in fraud or compliance settings where false positives can have operational consequences~\citep{Cheng_2025}.
Knowledge graphs add further challenges: entity-resolution errors can merge distinct customers or fragment one actor across several identities; schemas and ontologies may differ across institutions~\citep{10.1145/3447772}; inferred relations may be uncertain or become stale; and combining internal transactions with external sources raises provenance, access-control, and regulatory concerns~\citep{9416312}. Systems should therefore distinguish observed, externally sourced, and model-inferred facts and retain timestamps and provenance for auditability.

In summary, graph transaction data make explicit the dependencies among financial payment entities, shared infrastructure, and money flows that are difficult to observe from tabular or sequential data alone. Knowledge graphs further add typed relations, domain semantics, external knowledge, and traceable multi-hop evidence. Their modeling difficulty arises from heterogeneous node and edge types, sparse and skewed connectivity, dynamic evolution, edge attributes, privacy constraints, and the need for multi-hop reasoning. Understanding these characteristics is essential for designing graph-based transaction foundation models that can learn reusable relational representations for fraud detection, anti-money laundering, entity resolution, merchant understanding, and transaction risk analysis.

\section{Modeling Approaches and Downstream Tasks}
\label{sec:experiments}

After discussing transaction data from a data-centric perspective, we now shift the focus to model design. In payment transaction intelligence, foundation model design is not independent of the underlying data structure \citep{bommasani2022opportunitiesrisksfoundationmodels,Chen_2026}. Different transaction data representations impose different inductive biases on the model: tabular records require field-wise interaction modeling, temporal payment histories require sequential dependency modeling, transaction graphs require relational reasoning, and textual or semantic transaction information requires token-level semantic understanding \citep{jiang2025representationlearningtabulardata,wen2023transformerstimeseriessurvey,kazemi2020representationlearningdynamicgraphs,li2024largelanguagemodelsfinance}. Therefore, the design of PTFMs can be viewed as the process of aligning model architecture with data structure and pretraining objective.

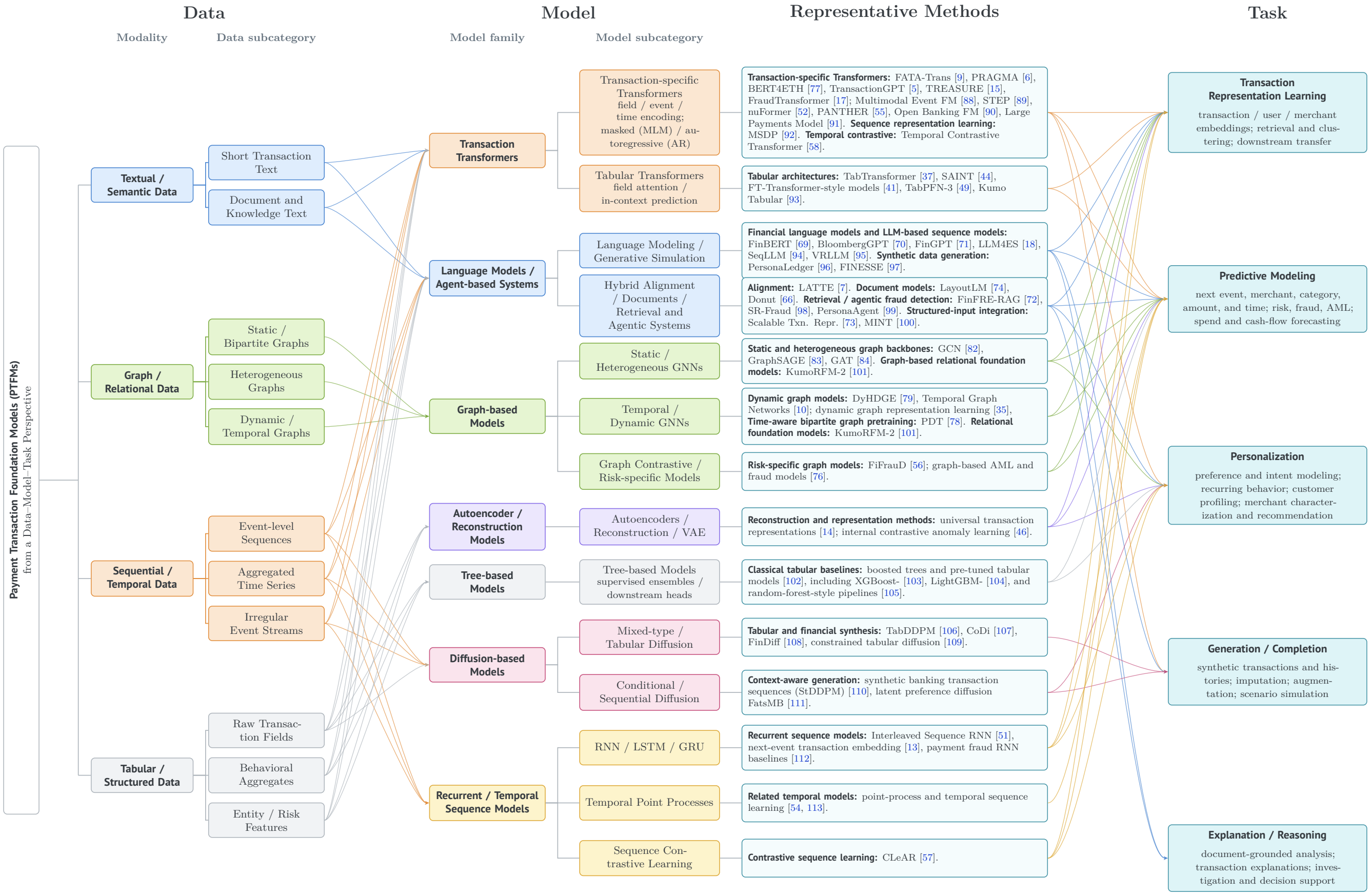
\begin{figure*}[!t]
\centering
\begingroup
\definecolor{txInk}{HTML}{353A3F}
\definecolor{txMuted}{HTML}{64717D}
\definecolor{txRule}{HTML}{CDD5DC}
\definecolor{txGray}{HTML}{F1F3F5}
\definecolor{txPurple}{HTML}{ECE7FD}
\definecolor{txYellow}{HTML}{FDF4CC}
\definecolor{txGreen}{HTML}{E6F5D2}
\definecolor{txOrange}{HTML}{FBE7D2}
\definecolor{txBlue}{HTML}{DFEDFD}
\definecolor{txPink}{HTML}{FAE4ED}
\definecolor{txCyan}{HTML}{DEF4F7}
\definecolor{txPurpleEdge}{HTML}{876DE8}
\definecolor{txYellowEdge}{HTML}{DEAA3A}
\definecolor{txGreenEdge}{HTML}{7DAC44}
\definecolor{txOrangeEdge}{HTML}{E28F3F}
\definecolor{txBlueEdge}{HTML}{4884D0}
\definecolor{txPinkEdge}{HTML}{C6507D}
\definecolor{txCyanEdge}{HTML}{4695A7}
\definecolor{txGrayEdge}{HTML}{AEB5BC}

\resizebox{\textwidth}{!}{%
\begin{tikzpicture}[
 font=\small,text=txInk,
 box/.style={rounded corners=3pt,inner sep=5pt,line width=.65pt,align=center},
 data/.style={box,text width=2.6cm,minimum height=1cm,fill=txGreen,draw=txGreenEdge},
 datasub/.style={box,text width=3cm,minimum height=1cm,fill=txGreen,draw=txGreenEdge},
 model/.style={box,text width=3cm,minimum height=1cm},
 modelsub/.style={box,text width=3.7cm,minimum height=1cm},
 detail/.style={box,text width=8.5cm,minimum height=1.10cm,align=left,
   font=\footnotesize,fill=txCyan!30!white,draw=txCyanEdge,
   execute at begin node=\raggedright},
 task/.style={box,text width=5.4cm,minimum height=1.6cm,fill=txCyan,draw=txCyanEdge},
 branch/.style={draw=txGrayEdge,line width=.7pt},
 map/.style={-{Stealth[length=3.5pt,width=3pt]},line width=.55pt,opacity=.7},
 heading/.style={font=\bfseries\Large},
 subheading/.style={font=\bfseries\small,text=txMuted}
]
\node[heading] at (1.8,2.9) {Data};
\node[heading] at (12.35,2.9) {Model};
\node[heading] at (21.8,2.9) {Representative Methods};
\node[heading] at (32.6,2.9) {Task};
\node[subheading] at (0,2.15) {Modality};
\node[subheading] at (3.6,2.15) {Data subcategory};
\node[subheading] at (10.0,2.15) {Model family};
\node[subheading] at (14.7,2.15) {Model subcategory};

\node[data,fill=txBlue,draw=txBlueEdge] (text) at (0,-2.1) {\textbf{Textual /\\Semantic Data}};
\node[data,fill=txGreen,draw=txGreenEdge] (graph) at (0,-7.8) {\textbf{Graph /\\Relational Data}};
\node[data,fill=txOrange,draw=txOrangeEdge] (seq) at (0,-13.5) {\textbf{Sequential /\\Temporal Data}};
\node[data,fill=txGray,draw=txGrayEdge] (tab) at (0,-19.2) {\textbf{Tabular /\\Structured Data}};

\node[datasub,fill=txBlue,draw=txBlueEdge] (text1) at (3.6,-1.45) {Short Transaction\\Text};
\node[datasub,fill=txBlue,draw=txBlueEdge] (text2) at (3.6,-2.75) {Document and Knowledge Text};
\node[datasub,fill=txGreen,draw=txGreenEdge] (graph1) at (3.6,-6.5) {Static /\\Bipartite Graphs};
\node[datasub,fill=txGreen,draw=txGreenEdge] (graph2) at (3.6,-7.8) {Heterogeneous Graphs};
\node[datasub,fill=txGreen,draw=txGreenEdge] (graph3) at (3.6,-9.1) {Dynamic /\\Temporal Graphs};
\node[datasub,fill=txOrange,draw=txOrangeEdge] (seq1) at (3.6,-12.2) {Event-level Sequences};
\node[datasub,fill=txOrange,draw=txOrangeEdge] (seq2) at (3.6,-13.5) {Aggregated Time Series};
\node[datasub,fill=txOrange,draw=txOrangeEdge] (seq3) at (3.6,-14.8) {Irregular Event Streams};
\node[datasub,fill=txGray,draw=txGrayEdge] (tab1) at (3.6,-17.9) {Raw Transaction Fields};
\node[datasub,fill=txGray,draw=txGrayEdge] (tab2) at (3.6,-19.2) {Behavioral Aggregates};
\node[datasub,fill=txGray,draw=txGrayEdge] (tab3) at (3.6,-20.5) {Entity / Risk Features};

\node[box,draw=txGrayEdge,fill=white,rotate=90,
 text width=19cm,minimum height=.72cm] (root) at (-3.5,-10.65)
 {\textbf{Payment Transaction Foundation Models (PTFMs)}\\
 from a Data--Model--Task Perspective};
\coordinate (spine) at (-1.85,-10.65);
\draw[branch] (root.south)--(spine);
\draw[branch] (spine |- text.west)--(spine |- tab.west);
\foreach \d in {text,graph,seq,tab}{
 \draw[branch] (spine |- \d.west)--(\d.west);
}
\foreach \a/\b in {text/text1,text/text2}{
 \draw[branch,draw=txBlueEdge] (\a.east)--++(.35,0)|-(\b.west);
}
\foreach \a/\b in {graph/graph1,graph/graph2,graph/graph3}{
 \draw[branch,draw=txGreenEdge] (\a.east)--++(.35,0)|-(\b.west);
}
\foreach \a/\b in {seq/seq1,seq/seq2,seq/seq3}{
 \draw[branch,draw=txOrangeEdge] (\a.east)--++(.35,0)|-(\b.west);
}
\foreach \a/\b in {tab/tab1,tab/tab2,tab/tab3}{
 \draw[branch,draw=txGrayEdge] (\a.east)--++(.35,0)|-(\b.west);
}

\node[model,fill=txOrange,draw=txOrangeEdge] (tf) at (10.0,-1.1) {\textbf{Transaction\\Transformers}};
\node[model,fill=txBlue,draw=txBlueEdge] (llm) at (10.0,-4.8) {
\textbf{Language Models /\\Agent-based Systems}
};
\node[model,fill=txGreen,draw=txGreenEdge] (gnn) at (10.0,-8.8) {\textbf{Graph-based\\Models}};
\node[model,fill=txPurple,draw=txPurpleEdge] (ae) at (10.0,-12) {\textbf{Autoencoder /\\Reconstruction Models}};
\node[model,fill=txGray,draw=txGrayEdge] (tree) at (10.0,-13.6) {\textbf{Tree-based\\Models}};
\node[model,fill=txPink,draw=txPinkEdge] (diff) at (10.0,-16) {\textbf{Diffusion-based\\Models}};
\node[model,fill=txYellow,draw=txYellowEdge] (rnn) at (10.0,-20) {\textbf{Recurrent / Temporal\\Sequence Models}};

\node[modelsub,fill=txOrange,draw=txOrangeEdge] (s0) at (14.7,0) {Transaction-specific\\Transformers\\\footnotesize field / event / time encoding;\\masked (MLM) / autoregressive (AR)};
\node[detail] (e0) at (21.8,0) {
\textbf{Transaction-specific Transformers:} FATA-Trans~\citep{Zhang_2023}, PRAGMA~\citep{ostroukhov2026pragmarevolutfoundationmodel}, BERT4ETH~\citep{Hu_2023}, TransactionGPT~\citep{dou2026transactiongpt}, TREASURE~\citep{yeh2026treasurevisapaymentfoundation}, FraudTransformer~\citep{aminian2025fraudtransformertimeawaregpttransaction};
Multimodal Event FM~\citep{Rusakov_2026},
STEP~\citep{stein2024simple},
nuFormer~\citep{braithwaite2026spendingneedsattentionmodeling},
PANTHER~\citep{li2025panthergenerativepretraininglanguage},
Open Banking FM~\citep{polleti2025open},
Large Payments Model~\citep{raman2026large}.
\textbf{Sequence representation learning:}
MSDP~\citep{10.1145/3583780.3614714}.
\textbf{Temporal contrastive:} Temporal Contrastive Transformer~\citep{butvinik2026temporal}.
};
\draw[branch] (tf.east)--++(.35,0)|-(s0.west);
\draw[branch] (s0.east)--(e0.west);

\node[modelsub,fill=txOrange,draw=txOrangeEdge] (s1) at (14.7,-2.2) {Tabular Transformers\\\footnotesize field attention /\\in-context prediction};
\node[detail] (e1) at (21.8,-2.2) {
\textbf{Tabular architectures:} TabTransformer~\citep{huang2020tabtransformertabulardatamodeling}, SAINT~\citep{somepalli2021saintimprovedneuralnetworks}, FT-Transformer-style models~\citep{gorishniy2023revisitingdeeplearningmodels}, TabPFN-3~\citep{grinsztajn2026tabpfn3technicalreport}, Kumo Tabular~\citep{qu2026nvidiakumotabularpushing}.
};
\draw[branch] (tf.east)--++(.35,0)|-(s1.west);
\draw[branch] (s1.east)--(e1.west);

\node[modelsub,fill=txBlue,draw=txBlueEdge] (s2) at (14.7,-4) {
Language Modeling /\\Generative Simulation
};
\node[detail] (e2) at (21.8,-4) {
\textbf{Financial language models and LLM-based sequence models:}
FinBERT~\citep{araci2019finbertfinancialsentimentanalysis},
BloombergGPT~\citep{wu2023bloomberggptlargelanguagemodel},
FinGPT~\citep{yang2025fingptopensourcefinanciallarge},
LLM4ES~\citep{shestov2025llm4eslearninguserembeddings},
SeqLLM~\citep{li2026seqllmaugmentingllmsbehavioralsequence},
VRLLM~\citep{dou2026vrllmturningllmspowerful}.
\textbf{Synthetic data generation:}
PersonaLedger~\citep{yuan2026personaledgergeneratingrealisticfinancial},
FINESSE~\citep{farnan2026finesseagentbasedsimulatorbenchmark}.
};
\draw[branch] (llm.east)--++(.35,0)|-(s2.west);
\draw[branch] (s2.east)--(e2.west);

\node[modelsub,fill=txBlue,draw=txBlueEdge] (s3) at (14.7,-5.6) {
Hybrid Alignment / Documents /\\Retrieval and Agentic Systems
};
\node[detail] (e3) at (21.8,-5.6) {
\textbf{Alignment:} LATTE~\citep{fadeev2025lattelearningalignedtransactions}.
\textbf{Document models:} LayoutLM~\citep{Xu_2020}, Donut~\citep{kim2022ocrfreedocumentunderstandingtransformer}.
\textbf{Retrieval / agentic fraud detection:} FinFRE-RAG~\citep{tan2026understandingstructuredfinancialdata}, SR-Fraud~\citep{tan2026srfraudoutcomesupervisedreflectivellm}, PersonaAgent~\citep{fang2026personaagent}.
\textbf{Structured-input integration:}
Scalable Txn. Repr.~\citep{raman2024scalablerepresentationlearningmultimodal},
MINT~\citep{kamalaruban2026mint}.
};
\draw[branch] (llm.east)--++(.35,0)|-(s3.west);
\draw[branch] (s3.east)--(e3.west);

\node[modelsub,fill=txGreen,draw=txGreenEdge] (s4) at (14.7,-7.2) {Static /\\Heterogeneous GNNs};
\node[detail] (e4) at (21.8,-7.2) {
\textbf{Static and heterogeneous graph backbones:} GCN~\citep{kipf2017semisupervisedclassificationgraphconvolutional}, GraphSAGE~\citep{hamilton2018inductiverepresentationlearninglarge}, GAT~\citep{veličković2018graphattentionnetworks}.
\textbf{Graph-based relational foundation models:}
KumoRFM-2~\citep{hudovernik2026kumorfm2scalingfoundationmodels}.
};
\draw[branch] (gnn.east)--++(.35,0)|-(s4.west);
\draw[branch] (s4.east)--(e4.west);

\node[modelsub,fill=txGreen,draw=txGreenEdge] (s5) at (14.7,-8.8) {Temporal /\\Dynamic GNNs};
\node[detail] (e5) at (21.8,-8.8) {
\textbf{Dynamic graph models:} DyHDGE~\citep{WANG2024486}, Temporal Graph Networks~\citep{rossi2020temporalgraphnetworksdeep}; dynamic graph representation learning~\citep{kazemi2020representationlearningdynamicgraphs},
\textbf{Time-aware bipartite graph pretraining:}
PDT~\citep{dai2023pdt}.
\textbf{Relational foundation models:}
KumoRFM-2~\citep{hudovernik2026kumorfm2scalingfoundationmodels}.
};
\draw[branch] (gnn.east)--++(.35,0)|-(s5.west);
\draw[branch] (s5.east)--(e5.west);

\node[modelsub,fill=txGreen,draw=txGreenEdge] (s6) at (14.7,-10.4) {Graph Contrastive /\\Risk-specific Models};
\node[detail] (e6) at (21.8,-10.4) {
\textbf{Risk-specific graph models:} FiFrauD~\citep{10.1145/3641857}; graph-based AML and fraud models~\citep{egressy2024provablypowerfulgraphneural}.
};
\draw[branch] (gnn.east)--++(.35,0)|-(s6.west);
\draw[branch] (s6.east)--(e6.west);

\node[modelsub,fill=txPurple,draw=txPurpleEdge] (s7) at (14.7,-12) {Autoencoders /\\Reconstruction / VAE};
\node[detail] (e7) at (21.8,-12) {
\textbf{Reconstruction and representation methods:} universal transaction representations~\citep{bazarova2025learningtransactionsrepresentationsinformation}; internal contrastive anomaly learning~\citep{shenkar2022anomaly}.
};
\draw[branch] (ae.east)--++(.35,0)|-(s7.west);
\draw[branch] (s7.east)--(e7.west);

\node[modelsub,fill=txGray,draw=txGrayEdge] (s8) at (14.7,-13.6) {Tree-based Models\\\footnotesize supervised ensembles /\\downstream heads};
\node[detail] (e8) at (21.8,-13.6) {
\textbf{Classical tabular baselines:} boosted trees and pre-tuned tabular models~\citep{holzmuller2024better}, including XGBoost-~\citep{Chen_2016}, LightGBM-~\citep{3294996.3295074}, and random-forest-style pipelines~\citep{breiman2001random}.
};
\draw[branch] (tree.east)--++(.35,0)|-(s8.west);
\draw[branch] (s8.east)--(e8.west);

\node[modelsub,fill=txPink,draw=txPinkEdge] (s9) at (14.7,-15.2) {Mixed-type /\\Tabular Diffusion};
\node[detail] (e9) at (21.8,-15.2) {
\textbf{Tabular and financial synthesis:} TabDDPM~\citep{3618408.3619133}, CoDi~\citep{lee2023codicoevolvingcontrastivediffusion}, FinDiff~\citep{sattarov2023findiffdiffusionmodelsfinancial}, constrained tabular diffusion~\citep{cardei2025constrained}.
};
\draw[branch] (diff.east)--++(.35,0)|-(s9.west);
\draw[branch] (s9.east)--(e9.west);

\node[modelsub,fill=txPink,draw=txPinkEdge] (s10) at (14.7,-16.8) {Conditional /\\Sequential Diffusion};
\node[detail] (e10) at (21.8,-16.8) {
\textbf{Context-aware generation:} synthetic banking transaction sequences (StDDPM)~\citep{tarkhaneh2025stddpm}, latent preference diffusion FatsMB~\citep{yang2026agnostic}.
};
\draw[branch] (diff.east)--++(.35,0)|-(s10.west);
\draw[branch] (s10.east)--(e10.west);

\node[modelsub,fill=txYellow,draw=txYellowEdge] (s11) at (14.7,-18.4) {RNN / LSTM / GRU};
\node[detail] (e11) at (21.8,-18.4) {
\textbf{Recurrent sequence models:} Interleaved Sequence RNN~\citep{Branco_2020}, next-event transaction embedding~\citep{Skalski_2023}, payment fraud RNN baselines~\citep{10341223}.
};
\draw[branch] (rnn.east)--++(.35,0)|-(s11.west);
\draw[branch] (s11.east)--(e11.west);

\node[modelsub,fill=txYellow,draw=txYellowEdge] (s12) at (14.7,-20) {Temporal Point Processes};
\node[detail] (e12) at (21.8,-20) {
\textbf{Related temporal models:} point-process and temporal sequence learning~\citep{feng2023constantmemoryattentionblock,hajimoradlou2022selfsupervised}.
};
\draw[branch] (rnn.east)--++(.35,0)|-(s12.west);
\draw[branch] (s12.east)--(e12.west);

\node[modelsub,fill=txYellow,draw=txYellowEdge] (s13) at (14.7,-21.6) {Sequence Contrastive Learning};
\node[detail] (e13) at (21.8,-21.6) {
\textbf{Contrastive sequence learning:} CLeAR~\citep{10.1145/3627673.3680078}.
};
\draw[branch] (rnn.east)--++(.35,0)|-(s13.west);
\draw[branch] (s13.east)--(e13.west);

\node[task] (R) at (32.6,0) {\textbf{Transaction\\Representation Learning}\\[4pt]
 \footnotesize transaction / user / merchant embeddings; retrieval and clustering; downstream transfer};
\node[task] (P) at (32.6,-5.4) {\textbf{Predictive Modeling}\\[4pt]
 \footnotesize next event, merchant, category, amount, and time; risk, fraud, AML; spend and cash-flow forecasting};
\node[task] (U) at (32.6,-10.8) {\textbf{Personalization}\\[4pt]
 \footnotesize preference and intent modeling; recurring behavior; customer profiling; merchant characterization and recommendation};
\node[task] (G) at (32.6,-16.2) {\textbf{Generation / Completion}\\[4pt]
 \footnotesize synthetic transactions and histories; imputation; augmentation; scenario simulation};
\node[task] (E) at (32.6,-21.6) {\textbf{Explanation / Reasoning}\\[4pt]
 \footnotesize document-grounded analysis; transaction explanations; investigation and decision support};


\foreach \a/\b in {text1/llm,text2/llm,text1/tf,text2/tf}{
 \draw[map,draw=txBlueEdge] (\a.east)
 to[out=0,in=180,out distance=.55cm,in distance=.55cm] (\b.west);
}

\foreach \a/\b in {graph1/gnn,graph2/gnn,graph3/gnn}{
 \draw[map,draw=txGreenEdge] (\a.east)
 to[out=0,in=180,out distance=.55cm,in distance=.55cm] (\b.west);
}

\foreach \a/\b in {seq1/tf,seq2/tf,seq3/tf,seq1/rnn,seq2/rnn,seq3/rnn,seq1/llm,seq2/llm,seq3/llm,seq1/diff,seq2/diff,seq3/diff}{
 \draw[map,draw=txOrangeEdge] (\a.east)
 to[out=0,in=180,out distance=.55cm,in distance=.55cm] (\b.west);
}

\foreach \a/\b in {tab1/tf,tab2/tf,tab3/tf,tab1/llm,tab2/llm,tab3/llm,tab1/ae,tab2/ae,tab3/ae,tab1/tree,tab2/tree,tab3/tree,tab1/diff}{
 \draw[map,draw=txGrayEdge] (\a.east)
 to[out=0,in=180,out distance=.55cm,in distance=.55cm] (\b.west);
}

\foreach \t in {R,P,U,G}{
 \draw[map,draw=txOrangeEdge] (e0.east)
 to[out=0,in=180,out distance=1.1cm,in distance=1.1cm] (\t.west);
}
\foreach \t in {R,P}{
 \draw[map,draw=txOrangeEdge] (e1.east)
 to[out=0,in=180,out distance=1.1cm,in distance=1.1cm] (\t.west);
}
\foreach \t in {R,P,E,G}{
 \draw[map,draw=txBlueEdge] (e2.east)
 to[out=0,in=180,out distance=1.1cm,in distance=1.1cm] (\t.west);
}
\foreach \t in {R,P,U,E}{
 \draw[map,draw=txBlueEdge] (e3.east)
 to[out=0,in=180,out distance=1.1cm,in distance=1.1cm] (\t.west);
}
\foreach \t in {R,P,U}{
 \draw[map,draw=txGreenEdge] (e4.east)
 to[out=0,in=180,out distance=1.1cm,in distance=1.1cm] (\t.west);
}
\foreach \t in {R,P}{
 \draw[map,draw=txGreenEdge] (e5.east)
 to[out=0,in=180,out distance=1.1cm,in distance=1.1cm] (\t.west);
}
\foreach \t in {R,P}{
 \draw[map,draw=txGreenEdge] (e6.east)
 to[out=0,in=180,out distance=1.1cm,in distance=1.1cm] (\t.west);
}
\foreach \t in {R,P,U}{
 \draw[map,draw=txPurpleEdge] (e7.east)
 to[out=0,in=180,out distance=1.1cm,in distance=1.1cm] (\t.west);
}
\foreach \t in {P,U}{
 \draw[map,draw=txGrayEdge] (e8.east)
 to[out=0,in=180,out distance=1.1cm,in distance=1.1cm] (\t.west);
}
\foreach \t in {G}{
 \draw[map,draw=txPinkEdge] (e9.east)
 to[out=0,in=180,out distance=1.1cm,in distance=1.1cm] (\t.west);
}
\foreach \t in {G,U}{
 \draw[map,draw=txPinkEdge] (e10.east)
 to[out=0,in=180,out distance=1.1cm,in distance=1.1cm] (\t.west);
}
\foreach \t in {R,P,U}{
 \draw[map,draw=txYellowEdge] (e11.east)
 to[out=0,in=180,out distance=1.1cm,in distance=1.1cm] (\t.west);
}
\foreach \t in {P}{
 \draw[map,draw=txYellowEdge] (e12.east)
 to[out=0,in=180,out distance=1.1cm,in distance=1.1cm] (\t.west);
}
\foreach \t in {R,P,U}{
 \draw[map,draw=txYellowEdge] (e13.east)
 to[out=0,in=180,out distance=1.1cm,in distance=1.1cm] (\t.west);
}

\end{tikzpicture}%
}
\endgroup
\caption[Data--Model--Task Taxonomy for Payment Transaction Modeling]{An expanded Data--Model--Task taxonomy of payment transaction modeling.
Data modalities and model families are decomposed into subcategories,
with arrows indicating selected many-to-many relationships among data,
models, representative methods, and tasks. Masked and autoregressive
objectives are grouped with transaction Transformers; temporal and
contrastive sequence learning can span multiple backbones.
Task links are illustrative rather than exhaustive. Tree ensembles and
other task-specific methods are included as complementary components
or baselines, rather than necessarily as foundation models.}
\label{fig:data_model_task_taxonomy_expanded}
\end{figure*}

As shown in Figure~\ref{fig:data_model_task_taxonomy_expanded}, pretraining plays a central role in connecting raw transaction data with reusable financial representations. Unlike conventional supervised learning, where models are trained directly for a specific prediction target, foundation-style transaction models first learn general-purpose representations from large-scale unlabeled or weakly labeled transaction data \citep{bommasani2022opportunitiesrisksfoundationmodels,Skalski_2023,yeh2026treasurevisapaymentfoundation,dou2026transactiongpt}. These representations are then adapted or reused in different financial settings \citep{Chen_2026,bazarova2025learningtransactionsrepresentationsinformation}. 
The key question from the model design perspective is therefore not only which backbone is used, but also how the backbone defines its input signals, how it incorporates temporal, relational, or semantic structure, and what pretraining signals are used to capture reusable behavioral patterns.

Different model families define transaction modeling units in different ways.
Tabular foundation models such as TabPFN-3 learn reusable predictors for structured data through synthetic pretraining and in-context tabular prediction~\citep{grinsztajn2026tabpfn3technicalreport}.
Other tabular Transformer architectures additionally employ field-wise attention,
masked feature modeling, or column reconstruction
\citep{huang2020tabtransformertabulardatamodeling,somepalli2021saintimprovedneuralnetworks}.
Temporal transaction Transformers
organize payment records into behavioral sequences, representing each
transaction as a composite event embedding or a set of field-level embeddings~\citep{Zhang_2023, yeh2026treasurevisapaymentfoundation}.
Their pretraining tasks commonly include masked transaction modeling, next-event prediction, time-aware sequence modeling, ranking objectives, and contrastive learning over account histories \citep{aminian2025fraudtransformertimeawaregpttransaction,butvinik2026temporal,bazarova2025learningtransactionsrepresentationsinformation}.
Graph foundation models instead define nodes, edges, paths, or subgraphs as the modeling units, and typically rely on node masking, edge prediction, subgraph reconstruction, temporal link prediction, or contrastive graph learning~\citep{kazemi2020representationlearningdynamicgraphs,rossi2020temporalgraphnetworksdeep,WANG2024486,Cheng_2025}. For semantic or multimodal transaction models, pretraining may involve text reconstruction, transaction description modeling, cross-modal alignment, or metadata-aware representation learning \citep{fadeev2025lattelearningalignedtransactions,Fan_2025,mollaev2025multimodalbankingdatasetunderstanding,shestov2025llm4eslearninguserembeddings}.

These design choices lead to different model trade-offs.
Event-level tokenization is efficient and suitable for long transaction histories, but may compress away fine-grained field interactions \citep{Skalski_2023,yeh2026treasurevisapaymentfoundation}. Field-level tokenization better preserves the internal structure of each transaction, but increases sequence length and computational cost \citep{Zhang_2023,padhi2021tabulartransformersmodelingmultivariate}. Graph-based formulations provide stronger relational inductive bias, but depend heavily on how entities and edges are constructed \citep{kurshan2021financialcrimefraud,wang2022reviewgraphneuralnetwork,Cheng_2025}. Language-style serialization enables the reuse of pretrained language models for transaction understanding and synthetic transaction generation, but requires careful schema design to avoid losing numerical, categorical, and temporal information \citep{shestov2025llm4eslearninguserembeddings,li2024largelanguagemodelsfinance,li2026seqllmaugmentingllmsbehavioralsequence,dou2026vrllmturningllmspowerful}. Thus, model design in PTFMs is fundamentally a trade-off among expressiveness, scalability, inductive bias, and pretraining efficiency.

In the following subsections, we review representative transaction foundation model families from a model-design perspective.
For each family, we examine not only the choice of backbone, but also the structural differences among models within the same category. We also compare the resulting design trade-offs between different model families.
Finally, we review the current landscape of transaction foundation models, examining architectural trade-offs, downstream adaptation in representative industrial systems, and the scope and limitations of model generality.

\subsection{Transformer}
\label{sec:transformer_transaction_models}

\begin{figure}[!htbp]
    \centering
    \includegraphics[
    width=\linewidth,
    height=0.9\textheight,
    keepaspectratio
]{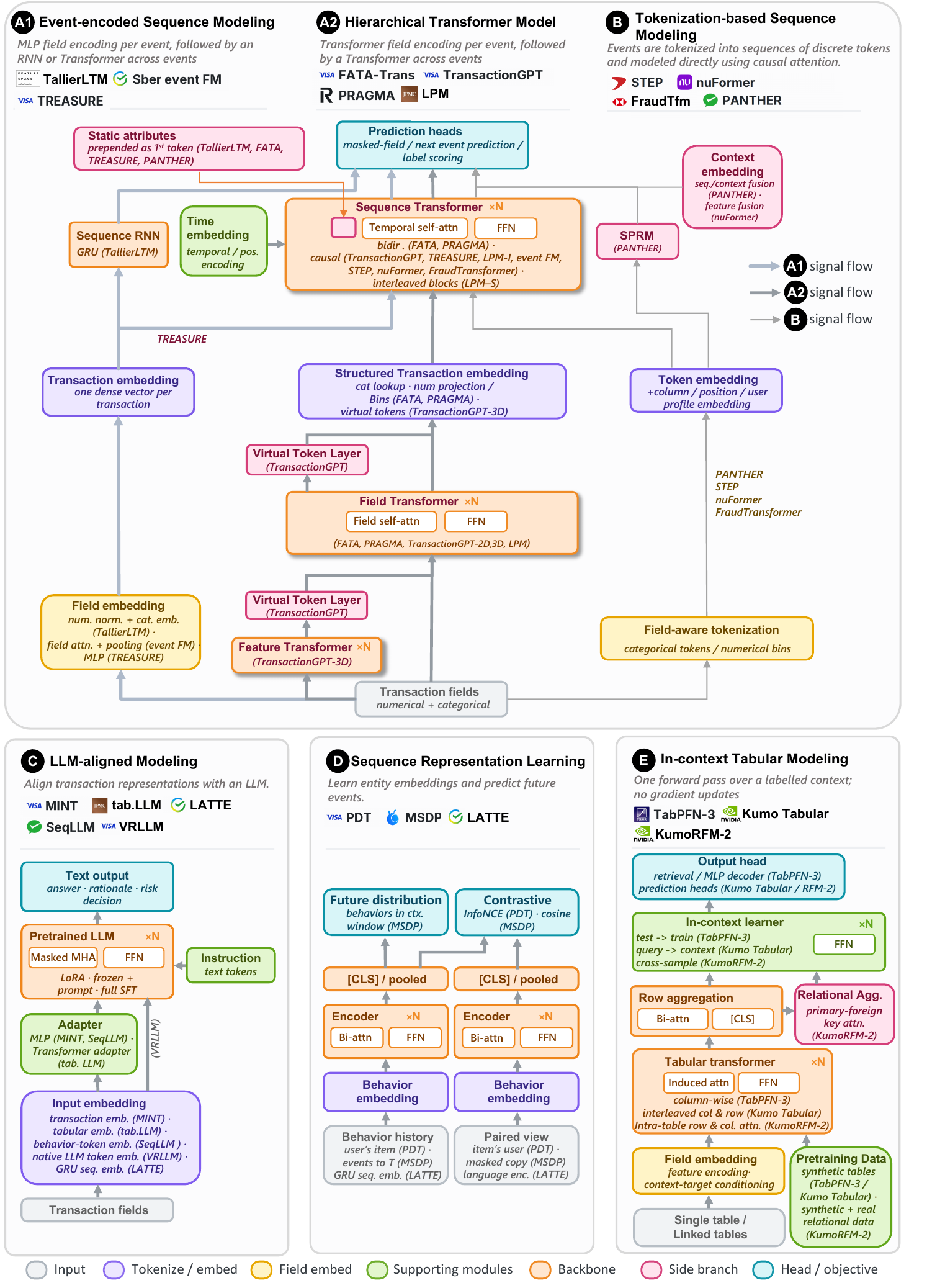}
    \caption[Transaction Foundation Model Archetypes]{Transaction foundation model archetypes. Models are grouped into six architectural archetypes according to how transaction, behavior, or tabular inputs are represented and modeled, highlighting differences in field encoding, sequence modeling, LLM alignment, representation learning, and in-context tabular prediction. Model and method abbreviations are mapped to their corresponding publications in Appendix Table~\ref{tab:archetype-references}.}
    \label{fig:archetypes}
\end{figure}

We distinguish transaction-native Transformers (\S~\ref{subsec:transaction_transformers}), which learn representations directly from structured transaction data, from large language model (LLM)-based approaches (\S~\ref{subsec:language_llms}), which apply language-pretrained backbones to transaction tasks. This distinction concerns the backbone and its pre-training domain, independently of tokenization or the use of masked or autoregressive objectives.
Figure~\ref{fig:archetypes} summarizes representative architectural
archetypes, highlighting differences in input representation,
field encoding, sequence modeling, and integration with LLMs.

\subsubsection{Transaction-Native Transformers}
\label{subsec:transaction_transformers}

\textbf{Model design.}
Transaction-native Transformers can be pre-trained on large-scale transaction histories and adapted to downstream tasks. We organize their designs along six complementary dimensions: structural hierarchy, field awareness, temporal awareness, discrete and continuous representations, contrastive learning, and multimodal integration. Individual models may combine several of these dimensions.
We cover both reusable pre-trained models and supporting architectures and techniques, distinguishing the latter from transaction foundation models.

\textbf{(1) Structural and hierarchical designs.}

Structural designs organize information at the field, transaction, and behavioral-history levels.
At the individual-transaction level, models such as
\textbf{TREASURE}~\citep{yeh2026treasurevisapaymentfoundation}
combine transaction fields into a single event embedding,
whereas \textbf{FATA-Trans}~\citep{Zhang_2023} and
\textbf{PRAGMA}~\citep{ostroukhov2026pragmarevolutfoundationmodel}
explicitly model interactions among field embeddings through
self-attention before constructing a transaction-level representation.
Event-level representations produce compact sequences and are more efficient for modeling long transaction histories, whereas field-level representations preserve fine-grained interactions among transaction attributes at the cost of increasing the effective sequence length. Some models use hierarchical attention to capture both
within-transaction interactions and cross-transaction dependencies.
Lloyds' \textbf{Atum}~\citep{lloyds2026atum} follows a
field-to-event-to-history organization, using bidirectional event
and history encoders to produce reusable customer embeddings.
\textbf{TransactionGPT}~\citep{dou2026transactiongpt} extends this
principle through separate metadata, feature, and temporal
Transformers; its 3D-FMT variant sequentially encodes task-specific
features, transaction metadata, and transaction histories, using
virtual tokens to connect the stages.

At the behavioral-history level, transactions and other activities can be organized into unified chronological event sequences. Sber's \textbf{multimodal event-sequence model}~\citep{Rusakov_2026} unifies heterogeneous events into chronological sequences and learns reusable representations through next-event prediction. Beyond payment-specific models, \textbf{BehaviorGPT} treats purchase and transaction histories as a language of actions, an approach later generalized into the Large Behavioral Model paradigm for chronological human behavior \citep{unbox2025behaviorgpt,unbox2026lbm}.

Organizing long histories further requires choices about temporal granularity and attention scope. Transaction histories may contain thousands of events and exhibit behavioral patterns at multiple time scales. A flat Transformer with full self-attention incurs quadratic cost in the sequence length and does not explicitly separate local activity from longer-term behavioral evolution. Temporally hierarchical models address these limitations by grouping transactions into sessions, days, weeks, or other temporal segments: a lower-level Transformer models interactions among events within each segment, while a higher-level Transformer captures relationships among segment-level representations. SSH-T3~\citep{10.1145/3746252.3761504}, for example, aggregates transaction behavior into day-level representations and applies a hierarchical two-tower Transformer to capture dependencies within and across payment scenarios. Its masked pre-training objective reconstructs day-level transaction-amount distributions, combining long-sequence compression with self-supervised representation learning. Temporal event-to-segment hierarchies can complement the field-to-event organization described above. However, their performance may depend on the segmentation rule, and aggregation may discard fine-grained dependencies across segment boundaries. Efficient or sparse-attention variants offer an alternative by limiting the attention scope without explicitly defining temporal segments. \textbf{TransactionGPT}~\citep{dou2026transactiongpt}, for example, restricts each transaction to a fixed context window through local attention, improving scalability for long transaction sequences.

\textbf{(2) Field-aware modeling.}

Transaction models distinguish heterogeneous fields through
field-specific embeddings and numerical transformations, but
differ in how they model interactions among these fields.
A useful distinction is whether field interactions are learned
implicitly through joint encoding or explicitly through
attention among separate field representations.

\emph{Without explicit field interaction modeling.}
Models in this group combine transaction fields into a single
event embedding without a dedicated field-level attention module.
For example, \textbf{TREASURE}~\citep{yeh2026treasurevisapaymentfoundation}
uses an MLP to encode transaction fields before sequence modeling.
Field dependencies can therefore be learned implicitly through
joint encoding, while the subsequent sequence model captures
dependencies across transactions.

\emph{With explicit field interaction modeling.}
Models in this group retain separate field representations
and use attention to capture dependencies among heterogeneous
attributes.
\textbf{FATA-Trans}~\citep{Zhang_2023} combines within-transaction
field interaction modeling with time-aware modeling across
transactions.
\textbf{PRAGMA}~\citep{ostroukhov2026pragmarevolutfoundationmodel}
models heterogeneous banking events using a structured
key--value--time representation, with reconstruction objectives
covering masked tokens, entire events, and semantic field types.
At the individual-record level, \textbf{Large Payments Model}
applies BERT-style masking across heterogeneous payment
fields~\citep{raman2026large}, while Razorpay's
\textbf{Vulcan}~\citep{razorpay2026vulcan} uses a Set Transformer
with masked-field prediction.
Related tabular architectures, including
TabTransformer~\citep{huang2020tabtransformertabulardatamodeling},
SAINT~\citep{somepalli2021saintimprovedneuralnetworks},
and Tabular Transformers~\citep{padhi2021tabulartransformersmodelingmultivariate},
similarly use attention to capture dependencies among attributes.
Such explicit interactions support modeling risk patterns
associated with combinations of transaction amount, merchant
category, location, payment channel, and account state.

\textbf{(3) Time-aware modeling.}

Payment transactions form irregular event sequences.
Within the event sequences associated with an account, card, merchant, or user, the interval between consecutive events may range from seconds to months and carry important behavioral information. Standard positional encodings represent event order but do not directly capture elapsed time. Temporal-aware modeling therefore needs to account for both event order and irregular timing.

Time-aware Transformers encode irregular timing through absolute timestamps, calendar features, relative intervals, periodic representations, recency functions, or time-dependent attention biases. \textbf{FraudTransformer}~\citep{aminian2025fraudtransformertimeawaregpttransaction} and Temporal Contrastive Transformer~\citep{butvinik2026temporal} illustrate the use of temporal information in transaction-sequence learning.
Depending on the architecture, temporal information may be encoded as
input features or added to event embeddings~\citep{Zhang_2023,aminian2025fraudtransformertimeawaregpttransaction,dou2026transactiongpt}.
Such inputs include log-transformed inter-transaction
intervals~\citep{yeh2026treasurevisapaymentfoundation},
date and time components~\citep{raman2026large},
and periodic calendar embeddings~\citep{ostroukhov2026pragmarevolutfoundationmodel}.
Temporal information may also be incorporated into attention through
time-dependent biases~\citep{cheng2020spatio}
or time-based rotary encodings~\citep{ostroukhov2026pragmarevolutfoundationmodel}.
Temporal attributes may also serve as prediction targets in auxiliary
pre-training objectives~\citep{zhao2023generativepretrainingscaletransformerbased}. These mechanisms differ in temporal resolution and computational cost~\citep{wen2023transformerstimeseriessurvey,Zhang_2023}. Additive timestamp embeddings are simple to implement, but their temporal resolution depends on the discretization or preprocessing scheme used to represent timestamps~\citep{aminian2025fraudtransformertimeawaregpttransaction,Zhang_2023}. Relative-time attention, as used in
TiSASRec~\citep{10.1145/3336191.3371786} and
\textbf{FATA-Trans}~\citep{Zhang_2023}, more directly represents temporal
distances between events, but introduces pairwise temporal terms
and additional computational and memory overhead. Continuous-time encodings preserve fine-grained intervals, although they generally require additional parameterization and careful scaling of temporal values~\citep{rossi2020temporalgraphnetworksdeep,wen2023transformerstimeseriessurvey}.

Beyond encoding time as an input, models can learn temporal structure through their training objectives. Some introduce time-gap prediction or temporal point-process objectives, allowing the Transformer to learn not only what event is likely to occur next but also when it is likely to occur~\citep{zuo2021transformerhawkesprocess}. Temporal objectives can supplement masked or autoregressive learning through predicting the order of events, estimating the interval between transactions, identifying temporally inconsistent events, or distinguishing adjacent behavioral windows from unrelated ones.
These objectives encourage the model to capture recency, periodicity, and temporal evolution. Prediction targets can also extend from individual events to future behavioral distributions. \textbf{MSDP} learns user behavioral representations by predicting behavior distributions over future time windows, using window size as a prompt to support multiple temporal scales~\citep{10.1145/3583780.3614714}.
A related approach is FinLangNet~\citep{lei2026unified}, which combines DeepFM-based \citep{guo2017deepfmfactorizationmachinebasedneural} static feature modeling with Transformer-based sequential representation learning. Its dual-granularity prompting captures feature-level temporal patterns and aggregates them into user representations for multi-horizon credit-risk prediction.

At the system level, temporal modeling supports reusable representations of heterogeneous event histories. RBC Borealis's \textbf{ATOM} learns reusable representations from asynchronous financial event sequences for transaction prediction and personalization~\citep{rbcborealis_atom}. Industry-oriented systems such as \textbf{NeoLDM} similarly learn representations directly from heterogeneous enterprise event data~\citep{neospace_neoldm}. Related work extends structured-record modeling to temporal prediction:
UniTTab~\citep{luetto2025one} jointly processes static and temporal
variables, while \textbf{STEP}~\citep{stein2024simple} autoregressively models
event attributes in heterogeneous tabular sequences. These methods demonstrate that Transformer architectures can incorporate temporal dependencies without converting structured records into natural-language form.

\textbf{(4) Discrete tokenization and continuous-value encoding.}

Transaction attributes can be represented through discrete vocabularies,
continuous-value encodings, or a combination of both. Categorical
attributes, such as merchant category, transaction type, and payment
channel, commonly use trainable lookup
embeddings~\citep{huang2020tabtransformertabulardatamodeling}.
Numerical attributes, such as amount and balance, can instead be
discretized into vocabulary entries or mapped directly into vectors
through learned functions. Both approaches ultimately produce dense
embeddings; the distinction concerns whether numerical values are
first converted into discrete identities.

\emph{Discrete tokenization.}
Discrete approaches map categorical values and discretized numerical
attributes to dedicated tokens. \textbf{STEP} quantizes numerical columns into
quantile-based bins and assigns separate vocabularies to different
columns, preserving field identity even when their values
coincide~\citep{stein2024simple}.
\textbf{FraudTransformer} similarly treats each category or numerical
bucket as a token and adds column embeddings to distinguish
fields~\citep{aminian2025fraudtransformertimeawaregpttransaction}.
Sardine's \textbf{Foundation Risk Model} combines quantile-binned
numerical values with tokens for merchant and other transaction
attributes, supporting next-token pretraining over cardholder
histories~\citep{sardine2026foundationrisk}.
These approaches provide a discrete interface for heterogeneous
transaction attributes without requiring their conversion into
natural-language descriptions.

Discrete representations differ in their tokenization granularity
and treatment of text. \textbf{PANTHER} constructs whole-event tokens
from combinations of payment channel, discretized amount, merchant
category, and risk level. It retains frequent combinations in a
compressed vocabulary and maps infrequent combinations to an
unknown token~\citep{li2025panthergenerativepretraininglanguage}.
In contrast, \textbf{nuFormer} represents amount using bins,
encodes transaction direction and calendar components as special
tokens, and combines them with subword-tokenized transaction
descriptions~\citep{braithwaite2026spendingneedsattentionmodeling}.
Trustly's \textbf{Open Banking Foundational Model} also combines
discretized amounts and transaction direction with tokenized
descriptions, organizing transactions as sentences within an
account-history document for masked language
modeling~\citep{araci2019finbertfinancialsentimentanalysis}.
Thus, discrete transaction representations can encompass both
structured attribute tokens and unstructured text tokens.

\emph{Continuous-value and hybrid encoding.}
Continuous encoders map numerical values directly into a vector
space without first assigning them to bins.
FT-Transformer uses a feature-specific affine transformation
for each numerical input, while SAINT applies a separate
fully connected layer
to each continuous
feature before attention~\citep{gorishniy2023revisitingdeeplearningmodels,
somepalli2021saintimprovedneuralnetworks}.
These tabular architectures provide representative mechanisms
for preserving numerical inputs during embedding construction.
They combine numerical projections with categorical lookup
embeddings, illustrating a hybrid design.
Hybridization can also occur across transaction attributes:
\textbf{FraudTransformer}, for example, supplements discretized
field tokens with dedicated encodings of absolute timestamps
or inter-event intervals~\citep{aminian2025fraudtransformertimeawaregpttransaction}.

\emph{Trade-offs.}
Discrete tokenization provides explicit value ranges and supports
categorical reconstruction or next-token prediction. However,
binning discards within-bin differences and introduces boundaries
between nearby values, while unconstrained lookup embeddings do
not inherently preserve numerical order or distance. Finer bins
increase resolution but enlarge the vocabulary and reduce the
observations available for each token.
Tokenization granularity creates another trade-off: whole-event
tokens shorten sequences but face combinatorial vocabulary growth
and limited coverage of rare attribute combinations; field-level
tokens share attributes across events but increase sequence length.
Including subword-tokenized descriptions preserves semantic
information while consuming additional context.

Continuous encodings avoid explicit quantization and can distinguish
values that would otherwise occupy the same bin. Their effectiveness
nevertheless depends on numerical scaling, preprocessing, and
encoder capacity, particularly for skewed distributions and extreme
values. They do not automatically guarantee meaningful numerical
distances or reliable extrapolation. Computational efficiency also
depends on vocabulary size, tokens per transaction, and subsequent
aggregation, rather than on discretization alone. The representation
should therefore balance numerical precision, vocabulary coverage,
semantic information, and the computational budget for transaction
histories.

\textbf{(5) Contrastive representation learning.}

Contrastive learning supports representation learning for payment
transactions, users, and merchants by aligning related views or
contexts and, when negative samples are used, separating mismatched
instances.
CLeAR~\citep{10.1145/3627673.3680078} and Temporal Contrastive Transformer~\citep{butvinik2026temporal} apply contrastive objectives to transaction-sequence representation learning, while \textbf{TREASURE}~\citep{yeh2026treasurevisapaymentfoundation} extends this approach to merchant representations.
\textbf{PDT}~\citep{dai2023pdt} extends contrastive pretraining
to complementary user-side and content-side interaction histories.
Its dual Transformers encode each user's interacted items and each
item's interacting users, respectively, while InfoNCE~\citep{oord2019representationlearningcontrastivepredictive} objectives
align each entity embedding with its corresponding history
representation.
\textbf{MSDP}~\citep{10.1145/3583780.3614714} combines multi-scale
future behavior-distribution prediction with an auxiliary
contrastive regularizer. By maximizing cosine similarity between
representations of an original sequence and a partially masked
view, it encourages representation consistency without explicit
negative samples.
Plaid’s \textbf{transaction foundation model}~\citep{plaid2026transactionfm,chetlapalli2026sequential} uses contrastive learning to bring transactions with equivalent financial meanings closer together, while separating hard negatives that appear similar but describe different economic events.
Depending on the method, positive pairs may comprise augmented views of the same sequence, adjacent behavioral windows, or different modalities describing the same financial behavior, while negatives may be drawn from other users or behavioral segments. These objectives can produce reusable embeddings, but their effectiveness depends on augmentation and sampling: perturbing financially meaningful attributes may create invalid positive pairs, while false negatives may incorrectly separate behaviorally similar instances.

A related approach is contrastive predictive learning, which encourages higher compatibility scores between historical context and observed future representations than between that context and sampled negatives, without reconstructing every detail of future observations \citep{oord2019representationlearningcontrastivepredictive}. In transaction modeling, TREASURE uses an InfoNCE objective to predict high-cardinality categorical attributes, including merchant identity \citep{yeh2026treasurevisapaymentfoundation}.

\textbf{(6) Multimodal integration and semantic alignment.}

This section considers semantic enrichment of transaction representations using text and documents; systems that use an LLM as the principal prediction or reasoning component are discussed in \S~\ref{subsec:language_llms}.
Hybrid language--structure systems combine transaction-specific encoders with language-derived representations. \textbf{LATTE}~\citep{fadeev2025lattelearningalignedtransactions} aligns transaction-derived representations with textual embeddings for bank clients, while LLM-based sentence embeddings have also been used to enrich transaction foundation models with semantic information~\citep{Fan_2025, dou2026transactiongpt}.
Trustly's \textbf{Open Banking Foundational Model}~\citep{polleti2025open}
combines structured transaction attributes with textual descriptions
and adapts masked language modeling to transaction sequences,
learning representations for data-scarce Open Banking settings.
The transaction encoder models structured attributes and behavioral histories, while the language encoder supplies complementary textual semantics. Depending on the design, the two representations can be aligned through a contrastive objective, concatenated, or projected into a shared representation space; textual embeddings may also be introduced as additional tokens or used as supervision during pre-training.

Financial text and document encoders offer potential sources of such semantic enrichment. FinBERT~\citep{araci2019finbertfinancialsentimentanalysis} adapts BERT to financial text. LayoutLM~\citep{Xu_2020} incorporates document layout into text representations, while LayoutLMv2~\citep{xu2022layoutlmv2multimodalpretrainingvisuallyrich} further integrates visual features through multimodal pre-training. Donut~\citep{kim2022ocrfreedocumentunderstandingtransformer} supports OCR-free document understanding through an end-to-end encoder--decoder architecture. Although these models do not directly model transaction sequences, their outputs can potentially supply document-derived information for incorporation into transaction representations.

\textbf{Design trade-offs and deployment considerations.}
The design choices discussed above involve trade-offs among representational detail, computational efficiency, and task-specific inductive biases. Temporal hierarchies group transactions into sessions, days, or other temporal segments, producing more compact sequences through aggregation while potentially losing fine-grained dependencies across segment boundaries. Field-aware mechanisms explicitly encode attribute identities and types and model interactions among heterogeneous fields, although field-level tokenization can increase sequence length. Continuous-value encodings retain finer numerical distinctions, while discretization enables categorical prediction over value ranges at the cost of within-bin resolution. Time-aware mechanisms represent timestamps and irregular intervals, while contrastive objectives shape the embedding space through selected positive and negative pairs. Their effectiveness depends on the task, data characteristics, and implementation.

Multimodal alignment can enrich transaction representations with external semantic information, but introduces dependencies on the quality and availability of auxiliary data. Models trained solely on transaction records provide less direct support for natural-language interaction and may require additional language components. Model selection should therefore consider both the information required by the downstream task and deployment constraints, including data scale and corpus quality, inference throughput and latency, and the costs of training, inference, and maintenance.

\textbf{From pre-training to downstream applications.}
Transaction-native Transformers generally follow a pipeline consisting
of input construction, self-supervised pre-training, downstream
adaptation, and task-specific deployment.
We first introduce input construction and pre-training objectives
for encoder-style and decoder-style Transformers, then discuss
downstream adaptation and deployment.

\emph{Bidirectional Transformers.}
Encoder-style models represent observed transaction histories as
field-level tokens or event embeddings and contextualize them using
bidirectional attention. Their pre-training commonly follows the
BERT-style masked reconstruction paradigm: selected event identifiers,
attribute values, entire events, or semantic field types are hidden
and recovered from the surrounding context.
Masking entire events emphasizes dependencies across the transaction
history, whereas masking individual fields also encourages the model
to exploit relationships among attributes within a transaction.
BERT4ETH~\citep{Hu_2023}, for example, uses masked address prediction
to learn account representations from Ethereum transaction sequences.
\textbf{PRAGMA} combines token-, event-, and semantic-type-level
masking over heterogeneous banking
histories~\citep{ostroukhov2026pragmarevolutfoundationmodel},
while \textbf{Large Payments Model} applies BERT-style masked
reconstruction to heterogeneous fields within individual payment
records~\citep{raman2026large}.
Sber AI Lab and Skoltech investigate a Transformer-based masked
modeling approach that reconstructs transaction attributes to learn
universal transaction representations for downstream banking
tasks~\citep{bazarova2025learningtransactionsrepresentationsinformation}.

\emph{Causal Transformers.}
Decoder-style models process chronologically ordered transaction
representations under causal attention and commonly use GPT-style
autoregressive objectives. They predict the next transaction or
selected attributes, and can generate multiple future transactions
by repeatedly applying next-event prediction.
Depending on the representation, targets may include merchant
categories, discretized amount ranges, inter-event intervals,
or combinations of these attributes.
\textbf{TransactionGPT}~\citep{dou2026transactiongpt} and
\textbf{TREASURE}~\citep{yeh2026treasurevisapaymentfoundation} exemplify this approach,
while \textbf{EWE-1} learns wallet representations from Ethereum
transaction histories using a multivariate causal
Transformer~\citep{sistemalabs2026ewe}.
\textbf{PANTHER} learns transferable user representations through
next-behavior prediction over structured transaction tokens,
incorporating a sequence pattern recognition module to capture
recurring behavioral
patterns~\citep{li2025panthergenerativepretraininglanguage}.
Mastercard's \textbf{Large Tabular Model} also learns from structured
payment data through transaction prediction, with applications
envisioned in cybersecurity, personalization, and other payment
services~\citep{mastercard2026ltm}.
These models apply autoregressive learning to structured transaction
attributes without necessarily representing transactions as
natural-language text.

Bidirectional encoders contextualize an observed historical window,
whereas causal models restrict each position to preceding events.
Multi-objective pre-training can combine masked-field reconstruction,
next-event prediction, temporal prediction, and sequence-level
contrastive loss to support transfer across tasks, although balancing
these objectives introduces additional optimization complexity.

Downstream adaptation supports predictions at the transaction and entity levels, as well as future-oriented modeling. Transaction-level applications include fraud classification~\citep{raman2026large,li2025panthergenerativepretraininglanguage}, anomaly scoring~\citep{yeh2026treasurevisapaymentfoundation}, transaction categorization, and merchant classification~\citep{dou2026transactiongpt}, typically using contextual transaction embeddings with task-specific prediction heads. User- or account-level applications aggregate behavioral histories for anti-money laundering detection, account takeover detection, financial crime detection, account-risk assessment, customer segmentation, recommendation~\citep{yeh2026treasurevisapaymentfoundation}, credit-risk modeling~\citep{ostroukhov2026pragmarevolutfoundationmodel}, and personalized financial services. These applications may benefit from time-aware mechanisms, temporal hierarchies, or contrastive pre-training. \textbf{nuFormer}~\citep{braithwaite2026spendingneedsattentionmodeling}, for example, learns user representations from payment transaction sequences for large-scale recommendation and personalization. Beyond classification and profiling, causal Transformers support future-transaction prediction~\citep{dou2026transactiongpt,yeh2026treasurevisapaymentfoundation}, cash-flow forecasting, financial event forecasting, and behavioral simulation, with prediction targets ranging from individual attributes and complete events to aggregate behavior over future time windows.

The adaptation strategy depends on label availability and deployment constraints. Full fine-tuning updates the entire pre-trained Transformer and permits extensive task specialization, but requires greater computational resources and may overfit when labeled data are limited~\citep{braithwaite2026spendingneedsattentionmodeling,hu2021loralowrankadaptationlarge}. Frozen-encoder adaptation trains only a task-specific prediction head, reducing optimization costs and allowing precomputed embeddings to be reused~\citep{ostroukhov2026pragmarevolutfoundationmodel,raman2026large}. Parameter-efficient fine-tuning updates a small subset of parameters or introduces lightweight adaptation modules, offering an intermediate strategy between full fine-tuning and frozen-encoder adaptation~\citep{hu2021loralowrankadaptationlarge,ostroukhov2026pragmarevolutfoundationmodel,raman2026large}.

Industry applications include financial risk and fraud detection, as illustrated by Feedzai’s \textbf{RiskFM}~\citep{feedzai2026riskfm} and Stripe’s \textbf{Payments Foundation Model}~\citep{stripe2025foundationmodel}. For latency-sensitive applications, pretrained embeddings can be computed offline and reused by lightweight online prediction models. \textbf{PANTHER}~\citep{li2025panthergenerativepretraininglanguage} illustrates this design by caching pretrained user embeddings offline and combining them with current transaction context, recent behavioral patterns, and prediction-deviation features for online fraud scoring. Knowledge distillation offers a complementary deployment strategy by transferring a larger teacher model’s predictive behavior to a compact student model~\citep{raman2026large}.

\subsubsection{LLM-Based Transaction Models}
\label{subsec:language_llms}

\textbf{Model design.} LLM-based models support transaction analysis that requires textual
context, document understanding, explanation, or multi-step reasoning,
or benefits from world knowledge acquired during language pre-training.
Such knowledge can provide semantic context about merchants and
economic activities, helping interpret transaction descriptions
and infer plausible payment purposes.
We group these approaches into direct adaptation, structured-input
integration, and retrieval-augmented reasoning.

\textbf{(1) Direct adaptation to transaction data.}

Direct adaptation uses LLMs to learn representations or make predictions
from structured transaction records and event sequences.
\textbf{LLM4ES}~\citep{shestov2025llm4eslearninguserembeddings}, for example, learns
user representations from event sequences through LLMs.
Beyond representation learning, direct adaptation can also support structured classification.
Stripe fine-tunes an open-weight 4B-parameter LLM using serialized account features as input and fraud review labels as target outputs, then derives continuous risk scores at inference by
normalizing the probabilities of the fraud and non-fraud label tokens~\citep{guo2026riskfinetuning}.
Similarly, \textbf{VRLLM}~\citep{dou2026vrllmturningllmspowerful} adapts Llama~3.2~1B
to large-scale transaction classification through LoRA fine-tuning on
serialized payment records. It retains the pretrained tokenizer and
language-modeling head, predicting class-label tokens and deriving
continuous scores from their renormalized probabilities.
Beyond classification, direct adaptation also supports merchant
identification by fine-tuning Llama~3~8B and Flan-T5 to generate
standardized merchant names from noisy transaction descriptions
for subsequent database matching~\citep{ding2025betterlesssmallproprietary}.

Broader model families provide context for these transaction-oriented
applications. Financial LLMs such as
BloombergGPT~\citep{wu2023bloomberggptlargelanguagemodel},
FinGPT~\citep{yang2025fingptopensourcefinanciallarge}, and
Fino1~\citep{qian2025fino1transferabilityreasoningenhancedllms}
explore domain adaptation and reasoning across financial tasks.
General-purpose LLMs, including GPT-4~\citep{openai2024gpt4technicalreport},
Claude~\citep{TheC3},
Qwen3~\citep{yang2025qwen3}, and
DeepSeek~\citep{Guo_2025}, may serve as
backbones for task adaptation, reasoning components, or evaluation baselines.

\textbf{(2) Transaction projection and alignment with LLM vocabularies.}

Structured-input interfaces allow LLMs to consume transaction attributes or behavioral events without serializing every field as ordinary text. \textbf{SeqLLM}~\citep{li2026seqllmaugmentingllmsbehavioralsequence} illustrates token-based integration of behavioral sequences with LLMs, allowing structured and textual inputs to interact within the Transformer. 
\textbf{MINT}~\citep{kamalaruban2026mint} connects a pretrained transaction
sequence encoder to a decoder-only LLM through lightweight embedding
injection, transaction--language alignment, and instruction tuning
for predictive question answering.
Raman et al.~\citep{raman2024scalablerepresentationlearningmultimodal}
connect \textbf{structured transaction representations} with LLMs through
parameter-efficient adapter layers that interleave transaction
and text modalities for instruction tuning.
A related approach, LMIndexer~\citep{jin2024languagemodelssemanticindexers}, learns discrete semantic identifiers for entities, connecting this direction to the broader Semantic-ID paradigm. These interfaces complement representation alignment: alignment makes transaction and textual representations compatible, whereas the interface determines how structured information enters the LLM. The two mechanisms can therefore be combined.

\textbf{(3) Retrieval-augmented reasoning and decision support.}

Retrieval-augmented transaction reasoning supplies an LLM with relevant
transaction records or contextual evidence rather than relying solely
on information encoded in model
parameters~\citep{sakhno2026financialtransactionretrievalcontextual}.
Retrieval may operate over structured transaction embeddings, supporting
evidence-based explanations, summaries, and case investigation.
Existing systems differ in the evidence they retrieve and its role in
prediction or explanation. \textbf{FinFRE-RAG}~\citep{tan2026understandingstructuredfinancialdata}
combines importance-guided feature reduction with retrieval-augmented
in-context learning over label-aware transaction examples.
The Trust Triangle framework~\citep{ai7030114} combines multi-method
feature attribution, statistical validation, and RAG-grounded generation
to produce auditable explanations for credit-card fraud predictions.
In a related fraud-detection setting, Singh et al.~\citep{singh2025advanced}
retrieve continuously updated policies to analyze phone conversations,
allowing policy updates without retraining the underlying model.
Retrieval can also augment transaction scoring without online
language generation. \textbf{PersonaAgent}~\citep{fang2026personaagent}
uses LLM agents offline to design a protocol for constructing
refreshable multi-entity behavioral memory. At inference time,
deterministic key-based retrieval supplies numerical persona records
to a lightweight adapter, which combines them with a frozen
detector's score without invoking an LLM or updating detector
parameters.

Beyond transaction records, retrieval can incorporate financial documents
containing both narrative and structured evidence.
Mixture-of-RAG~\citep{Zhang_2026} jointly retrieves and reasons over textual
and hierarchical tabular evidence, extending retrieval-augmented reasoning
to heterogeneous financial documents. Deployment also introduces
operational requirements: an industry case study describing Mastercard's
RAG adoption highlights access controls, scalable infrastructure,
security safeguards, and responsible-AI
governance~\citep{zenml2024responsible}.

Complementary to evidence retrieval, structured-output interfaces constrain
the form of model decisions. Examples include TypeSafe's Jev, OpenAI's
Decisions API, and Perplexity's decision models, which expose interfaces
for classification, selection, or scoring with constrained answer
types~\citep{typesafe2026jev,openai2026decisions,perplexity2026decisions}.
Such interfaces could support transaction classification and scoring,
subject to validation of accuracy, calibration, and deployment suitability.

\textbf{From pre-training to downstream applications.}
LLM-based transaction systems begin with the construction of inputs that
connect structured records with language-model interfaces.
Financial records
may be converted into textual templates, serialized records, or event
descriptions~\citep{shestov2025llm4eslearninguserembeddings,tan2026understandingstructuredfinancialdata},
or integrated with text through structured-input interfaces such as behavioral
tokens~\citep{li2026seqllmaugmentingllmsbehavioralsequence}.
Transaction descriptions, merchant metadata, and customer profiles can supply
textual context~\citep{fadeev2025lattelearningalignedtransactions,Fan_2025},
while document-processing components can extract information from receipts,
invoices, statements, and other financial payment
documents~\citep{Xu_2020,xu2022layoutlmv2multimodalpretrainingvisuallyrich,kim2022ocrfreedocumentunderstandingtransformer}.

The adaptation strategy depends on the intended role of the LLM and the
available supervision. Domain-specific or continued pre-training adapts
the model to payment transaction data~\citep{wu2023bloomberggptlargelanguagemodel,yang2025fingptopensourcefinanciallarge},
while supervised fine-tuning and instruction tuning target task-specific
predictions, response formats, or
workflows~\citep{yang2025fingptopensourcefinanciallarge,qian2025fino1transferabilityreasoningenhancedllms,li2026seqllmaugmentingllmsbehavioralsequence,dou2026vrllmturningllmspowerful}.
Parameter-efficient methods reduce the number of trainable parameters when
full model updates are impractical~\citep{hu2021loralowrankadaptationlarge,dou2026vrllmturningllmspowerful}.
Alternatively, frozen-LLM approaches keep the language model's parameters
fixed and specify tasks through prompts, optionally supplemented with
retrieved evidence or outputs from external transaction encoders~\citep{wang2026understanding}.
Retrieval augmentation can complement either frozen or fine-tuned models
by supplying relevant records, policies, or examples at inference
time~\citep{sakhno2026financialtransactionretrievalcontextual,tan2026understandingstructuredfinancialdata,fang2026personaagent}.
Reasoning-oriented adaptation may additionally use chain-of-thought-style
supervision, preference optimization, or reinforcement learning from
feedback~\citep{qian2025fino1transferabilityreasoningenhancedllms,lin2026reinforcement}.

Adapted LLMs can serve as semantic encoders, task-specific predictors, or
evidence-processing components. Semantic encoding enriches transaction
representations with information from text, including merchant descriptions
and customer profiles~\citep{fadeev2025lattelearningalignedtransactions,Fan_2025}.
Supervised adaptation can also produce structured predictions, as illustrated
by Stripe's account-risk scoring model~\citep{guo2026riskfinetuning}.
Investigation-oriented applications include transaction analysis and fraud
investigation~\citep{tan2026understandingstructuredfinancialdata},
AML case triage~\citep{torres2026explainableamltriagellms}, and retrieval-grounded
summarization or analyst question
answering~\citep{sakhno2026financialtransactionretrievalcontextual}.
Related payment reasoning benchmarks examine evidence-based question answering over payment and transaction data~\citep{islam2023financebench,chen2022finqadatasetnumericalreasoning, wang2026understanding}.

Deployment depends on whether the application requires online scoring or
interactive analysis. Under strict latency constraints, semantic encoding
and other expensive processing can be performed offline, with smaller
transaction models handling online predictions. Knowledge distillation
offers a complementary way to transfer LLM behavior into compact student
models~\citep{gu2026minillmonpolicydistillationlarge}.
Investigation-oriented workflows can instead use LLMs interactively with
retrieved and structured evidence, placing greater emphasis on grounding,
auditability, and explanation faithfulness than on scoring
throughput~\citep{torres2026explainableamltriagellms}.
LLM-based and agent-based simulation can expand synthetic transaction
resources for model development and evaluation.
PersonaLedger combines persona-conditioned LLM generation with
rule-grounded feedback to produce behaviorally diverse transaction
sequences while enforcing accounting constraints~\citep{yuan2026personaledgergeneratingrealisticfinancial},
whereas FINESSE simulates interdependent financial event streams
to support forecasting, fraud detection, and payment prediction
benchmarks~\citep{farnan2026finesseagentbasedsimulatorbenchmark}.
Evaluation of PersonaLedger with differentially private input profiles
further shows that useful fraud-detection signals can coexist with
distributional drift, as LLM priors can override supplied temporal
and demographic statistics~\citep{bouzid2026evaluatingllmsimulatorsdifferentially}.

\textbf{Design trade-offs and deployment considerations.}
LLM-based transaction models can draw on semantic knowledge, including commonsense and background knowledge about everyday economic activities, learned through broad text pre-training. Such knowledge can help interpret transaction descriptions, infer plausible payment purposes, and relate observed transactions to broader consumer or business contexts. Depending on the backbone and adaptation procedure, these models can also support instruction following, generation, and reasoning. These capabilities help connect transaction evidence with external textual knowledge and enable natural-language interaction. However, serializing
structured records as text can increase sequence length and obscure field
identities, numerical relationships, and temporal intervals. Numerical
tokenization does not inherently preserve magnitude, while long histories
can exceed context limits or become expensive to process. Large
autoregressive models may also be difficult to serve under strict latency
and throughput constraints.

Hybrid systems can combine transaction-specific encoders with language
components, but introduce dependencies on the interface between them and,
where applicable, representation alignment, retrieval quality, prompt
construction, and evidence formatting. Generated rationales also require evaluation to establish whether they faithfully reflect the model's decision process and provide interpretable explanations. Hallucination and inconsistent reasoning remain
concerns in payment applications~\citep{repec:bis:bisblt:83}, alongside
privacy, auditability, and regulatory requirements. Model selection should
therefore consider whether semantic understanding, document grounding,
or natural-language interaction justifies the additional complexity.
Suitability for latency-sensitive structured prediction depends on the backbone, input representation, adaptation strategy, and serving design. Transaction-native encoders and offline processing can improve serving efficiency, while teacher–student distillation transfers knowledge from a larger teacher model to a compact student for lower-cost, low-latency inference~\citep{hinton2015distillingknowledgeneuralnetwork}.

\subsection{Graph-based Transaction Models}
\label{subsec:gnn_transaction_models}

\begin{figure}[!htbp]
    \centering
    \includegraphics[width=\linewidth]{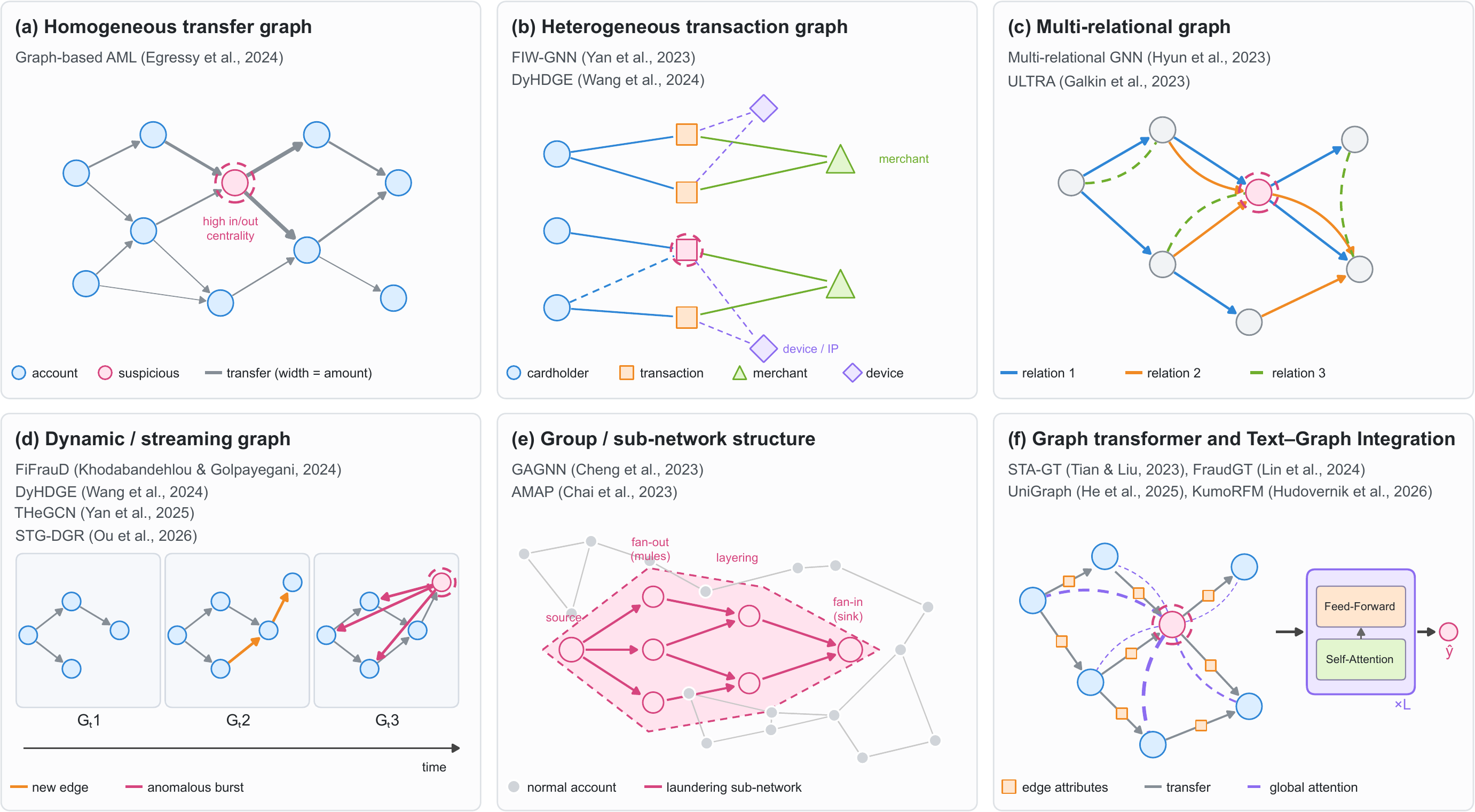}
    \caption[Graph Modeling Archetypes for Payment Transactions]{Representative graph modeling archetypes for payment transaction analysis, covering homogeneous, heterogeneous, multi-relational, dynamic, sub-network, and graph-Transformer formulations. Model and method abbreviations are
mapped to their corresponding publications in Appendix Table~\ref{tab:graph-method-references}.}
    \label{fig:graph_archetypes}
\end{figure}

\textbf{Representative graph models.}
Payment systems can be represented as graphs connecting users, accounts, merchants, devices, addresses, and transactions. General GNN architectures such as GCN, GraphSAGE, and GAT provide basic mechanisms for neighborhood aggregation, inductive learning, and attention-based message passing~\citep{kipf2017semisupervisedclassificationgraphconvolutional,hamilton2018inductiverepresentationlearninglarge,veličković2018graphattentionnetworks}. Payment-oriented graph models extend these mechanisms to capture the multi-entity, multi-relational, and continuously evolving nature of transaction networks.
Figure~\ref{fig:graph_archetypes} summarizes representative graph modeling archetypes for payment transaction analysis, covering homogeneous, heterogeneous, multi-relational, dynamic, sub-network, and graph-Transformer formulations.

Existing payment graph models demonstrate several capabilities relevant to transaction representation learning. Heterogeneous transaction models such as
\textbf{FIW-GNN}~\citep{10302538}
and \textbf{DyHDGE}~\citep{WANG2024486},
along with \textbf{multi-relational GNNs}~\citep{hyun2023anti},
preserve the distinct semantics of transfers, purchases, ownership
relations, device associations, and other interactions within
transaction ecosystems.
A complementary example is M4~\citep{10.1145/3770854.3783924},
which integrates multimodal merchant information with
meta-path-based relational graphs.
The graph structure captures merchant affinities through
shared customers and suppliers, while multi-marginal
optimal transport aligns representations across modalities, illustrating how
heterogeneous relational structures can serve as the
backbone for multimodal transaction representation learning.
General graph foundation models further explore transfer across
multi-relational graphs.
\textbf{ULTRA}~\citep{galkin2024foundationmodelsknowledgegraph} learns transferable relation
representations conditioned on interactions among relation types,
enabling link prediction on unseen knowledge graphs with new
entity and relation vocabularies.
Dynamic graph models, including
\textbf{FiFrauD}~\citep{10.1145/3641857}
and \textbf{DyHDGE}~\citep{WANG2024486},
update entity representations as new transactions arrive and
interaction patterns evolve~\citep{cao2019titantonlinerealtimetransaction,Wang_2021}.
Subgraph- and flow-oriented models, such as
\textbf{GAGNN}~\citep{10114503}
and \textbf{AMAP}~\citep{chai2023towards},
represent transaction paths, account communities, and collective
financial payment structures that cannot be reduced to isolated
entities or events. Although these methods are commonly evaluated on fraud detection or anti-money-laundering tasks, the underlying modeling capabilities are more general: they enable representations of entities, interactions, and transaction structures at multiple levels of granularity.

\textit{Graph Transformers} further combine graph topology with Transformer-style attention. Unlike conventional message-passing GNNs, which usually aggregate information within fixed local neighborhoods, Graph Transformers can use attention to compare entities or transactions beyond immediate neighbors, while structural and positional encodings preserve graph topology~\citep{ying2021transformersreallyperformbad,rampášek2023recipegeneralpowerfulscalable}. At the same time, unlike sequence-only Transformers, graph-aware
architectures such as
\textbf{STA-GT}~\citep{tian2023transactionfrauddetectionspatialtemporalaware}
and \textbf{FraudGT}~\citep{10.1145/3677052.3698648}
incorporate structural, positional, edge, or relation encodings so
that attention is informed by the transaction graph besides
temporal order. This makes them particularly suitable for payment networks where useful signals may depend on both local interactions, such as a user--merchant or account--device link, and longer-range dependencies, such as multi-hop fund flows or shared behavioral neighborhoods.
Graph Transformers provide a possible architecture for fusing sequential transaction histories with graph-structured interaction context. Transaction attributes, timestamps, entity identifiers, edge types, and neighborhood structures can be represented as tokens or graph-aware embeddings, while attention layers integrate information across both temporal and relational contexts~\citep{dai2023pdt,tian2023transactionfrauddetectionspatialtemporalaware,10.1145/3677052.3698648}. In practice, this points to hybrid graph-sequence encoders that use sequential modules for temporal behavior and graph-aware attention for entity relations, fund-flow structures, and broader payment-network context.
\textbf{PDT}~\citep{dai2023pdt} models time-aware user--content bipartite
graphs using dual Transformers to encode interaction histories
from both sides, with contrastive pre-training linking entity
representations to their historical contexts.
Text--graph integration provides another route toward reusable
graph representations.
\textbf{UniGraph}~\citep{he2025unigraphlearningunifiedcrossdomain} combines language models
and GNNs in a cascaded architecture, using textual attributes
to unify node representations across domains.
Its masked graph modeling objective supports self-supervised
pre-training and transfer to unseen graphs and tasks.
Relational foundation models extend this direction to
multi-table databases.
\textbf{KumoRFM-2}~\citep{hudovernik2026kumorfm2scalingfoundationmodels}
represents database records and primary--foreign key links
as a temporal heterogeneous graph. It combines within-table
attention with cross-table graph attention and cross-sample
attention, supporting in-context prediction and fine-tuning
on unseen databases and tasks.

Overall, payment-oriented graph models show how transaction data can be represented beyond isolated event sequences. By modeling relation types, evolving interaction patterns, transaction flows, and graph-aware attention, they provide complementary relational signals to sequence-based transaction models. These capabilities are especially relevant for transaction foundation models, where a unified representation may need to capture both temporal behavior and the broader network context among users, accounts, merchants, devices, and transactions.

\textbf{Applications in finance and payment.}
Graph-based models can capture relational signals in payment and transaction tasks by modeling interactions among users, accounts, merchants, devices, addresses, and transactions. In transaction fraud and payment-risk modeling, graphs can capture shared devices, repeated merchant interactions, abnormal neighborhoods, and coordinated transaction patterns~\citep{10302538,WANG2024486,10.1145/3641857}. These relational signals can complement transaction-level attributes such as amount, time, merchant category, and location, and help identify suspicious patterns that may be difficult to detect from individual transactions alone.
Merchant category identification is another application of
graph-based transaction modeling.
M4~\citep{10.1145/3770854.3783924}
integrates multimodal merchant features and relational graph
context to identify merchants' actual business categories.

Anti-money-laundering and illicit transaction detection are another major application area. In this setting, graph models can represent fund flows, transaction chains, account groups, and multi-hop connections across payment entities. \textbf{Multi-relational GNNs} have been applied to cryptocurrency
AML networks~\citep{hyun2023anti},
while group-aware and subnetwork-oriented methods, including
\textbf{GAGNN}~\citep{10114503}
and \textbf{AMAP}~\citep{chai2023towards},
model laundering behavior as coordinated activity across groups
or transaction subnetworks.
Related blockchain payment applications, including
\textbf{graph-based AML}~\citep{egressy2024provablypowerfulgraphneural},
use graph structure to capture address interactions, transaction
provenance, and flow patterns in decentralized transaction
systems~\citep{pranto2022blockchain}.
Synthetic transaction graphs also support model development and evaluation when real payment data are difficult to access. Simulators have generated payment networks with fraudulent and money-laundering patterns~\citep{altman2024realisticsyntheticfinancialtransactions}. Generative approaches further combine graph and sequence models
to synthesize account interactions and transaction
histories~\citep{11416062},
or generate transaction subgraphs for replay in streaming fraud
detection, as in \textbf{STG-DGR}~\citep{10.1145/3774904.3792195}.

Beyond risk and compliance, graph-based transaction representations can also support payment personalization and merchant recommendation. Graph-based collaborative filtering captures collaborative signals from user--item interactions and higher-order graph connectivity~\citep{he2020lightgcn}. In payment settings, this approach could be adapted to user--merchant graphs to model merchant preferences and support personalized merchant recommendations. User--device--merchant relations can also support account recovery, customer support routing, identity understanding, and user or merchant segmentation. At the transaction level, graph representations can provide contextual embeddings for payment authorization, dispute triage, transaction enrichment, and downstream analytics. For example, connections among users, merchants, devices, locations, and transaction contexts can reveal repeated preferences, similar spending patterns, and merchant affinity~\citep{Cheng_2025}.
From this perspective, payment graphs capture information at several
levels: entity-level representations that encode temporal and structural
relationships~\citep{WANG2024486}; transaction-level representations
informed by heterogeneous graph context~\citep{10302538};
community-level information about coordinated
groups~\citep{10114503}; and subgraph-level patterns associated with
money laundering~\citep{chai2023towards} or coordinated financial
fraud~\citep{10.1145/3641857}.
These modeling capabilities support a range of tasks, including
transaction fraud detection~\citep{WANG2024486},
fraud detection in dynamic graph streams~\citep{10.1145/3641857},
money laundering detection and sub-network
discovery~\citep{chai2023towards},
and recommendation based on time-aware user--content
interactions~\citep{dai2023pdt}.

\textbf{Potential role in transaction foundation models.}
Graph models provide a complementary design direction for transaction foundation models. Sequential Transformers mainly model transactions from a behavioral-history view, where each user's or account's activities are represented as an ordered sequence over time. In contrast, GNNs model transactions from a connectivity and interaction view, where users, accounts, merchants, devices, addresses, and transactions are linked through observed relations. This distinction is important because many transaction signals are relational: two accounts may be connected through shared devices, a merchant may interact with many related users, and suspicious activity may appear only through multi-hop fund flows or coordinated transaction groups. GNNs naturally encode this type of connectivity by propagating information over transaction networks, making them useful for learning representations that include both individual behavior and broader payment-ecosystem context.

The main advantage of graph-based designs is their ability to represent payment entities and interactions at multiple granularities. A transaction foundation model could use graph encoders to learn reusable embeddings for accounts, merchants, devices, addresses, and transactions, and then adapt these embeddings to downstream tasks such as transaction fraud detection, AML, merchant recommendation, or payment behavior modeling. Graph structure can also help cold-start and sparse-data settings, since information from related entities can provide context when an individual user, merchant, or account has limited history.

Graph foundation models developed in other domains offer a further direction. For example, One for All (OFA) uses text-attributed graphs and language-model embeddings to unify graph attributes across domains and support multiple graph classification tasks~\citep{liu2024alltraininggraphmodel}. In payment settings, a similar approach could combine account–merchant–device connectivity with merchant descriptions, payment memos, and business profiles, supporting reusable representations for merchant classification, transaction enrichment, and fraud or AML analysis.

These advantages come with design trade-offs. The usefulness of a GNN depends strongly on how the transaction graph is constructed, including which entities are represented as nodes, which interactions are treated as edges, how far information is propagated, and how temporal neighborhoods are defined~\citep{dai2023pdt,10302538,WANG2024486}. Incorporating more entity and relation types can capture additional
relational context, but also increases memory cost, update complexity, and the risk of noisy or incorrect links. Deeper propagation can reveal multi-hop fund flows, but it may also mix unrelated behavioral patterns or amplify graph noise~\citep{chai2023towards,10114503}. In real-time payment systems, these trade-offs are further constrained by latency, privacy, and leakage-free temporal construction~\citep{cao2019titantonlinerealtimetransaction,Wang_2021,10.1145/3641857}.

Graph Transformers offer one possible bridge between these directions. By combining graph-aware structural encodings with attention-based modeling, they can incorporate local neighborhoods, long-range dependencies, edge attributes, relation types, and temporal signals within a flexible architecture~\citep{tian2023transactionfrauddetectionspatialtemporalaware,10.1145/3677052.3698648}. A practical transaction foundation model may therefore adopt a hybrid graph-sequence design: sequential modules model temporal transaction histories, graph modules encode entity relations and fund-flow structures, and attention layers fuse transaction attributes with broader network context. Such designs could make foundation models more suitable for payment domains where behavior is shaped not only by what a user does over time, but also by how that user is connected to other entities in the transaction ecosystem.

\subsection{Other Modeling Techniques for Transaction Data}
\subsubsection{Autoencoder-based Transaction Models}
\label{subsec:autoencoder_transaction_models}

\textbf{Representative models.}
Autoencoder-based models learn compact transaction representations by reconstructing tabular records from latent codes~\citep{hinton2006reducing,shenkar2022anomaly}. Denoising autoencoders recover clean inputs from corrupted records, making the objective useful for incomplete or noisy transaction fields~\citep{Vincent2008ExtractingAC}. Variational autoencoders learn a probabilistic latent space, which supports both representation learning and synthetic tabular data generation~\citep{NAZABAL2020107501}.

For heterogeneous transaction data, autoencoder models need to handle both numerical and categorical fields. Numerical attributes such as amount, account age, or frequency statistics can be reconstructed with regression losses, while categorical attributes such as merchant category, payment channel, or device type can be represented through embeddings and reconstructed with classification losses \citep{NAZABAL2020107501}. Recent tabular and anomaly-detection studies also combine reconstruction with representation-level objectives, such as contrastive learning, to obtain more robust latent representations from unlabeled structured data~\citep{shenkar2022anomaly,ren2025foundationmodelsanomalydetection}. Beyond anomaly detection, VAEs and related generative autoencoder models are also used for synthetic tabular data generation, where the model learns a latent distribution that can be sampled to produce realistic structured records~\citep{bazarova2025learningtransactionsrepresentationsinformation}.

\textbf{Applications in finance and payment.}
Autoencoder-based models are useful in payment and transaction settings where labels are limited, delayed, noisy, or expensive to obtain. Reconstruction error can be used as an anomaly signal for unusual payments, account activities, or merchant behaviors, while latent embeddings can be transferred to supervised downstream models for transaction fraud detection, account-risk assessment, behavioral profiling, and customer segmentation~\citep{shenkar2022anomaly,ren2025foundationmodelsanomalydetection}. Because autoencoders can be trained on large amounts of unlabeled transaction data, they are especially relevant when positive fraud or AML labels cover only a small portion of suspicious behavior.

Their generative capability also broadens their role beyond risk detection. VAEs and related generative models can support synthetic tabular transaction generation, which may be useful for data augmentation, privacy-preserving experimentation, stress testing, and benchmarking under rare-event conditions. In payment systems, synthetic transaction records can help simulate sparse user segments, uncommon merchant categories, or unusual transaction combinations without relying entirely on sensitive real records. The learned latent space can also provide compact transaction embeddings for downstream analytics, personalization, and behavior modeling.

\textbf{Potential role in transaction foundation models.}
Autoencoder-based models provide a natural pretraining mechanism for transaction foundation models because they learn from raw or partially corrupted transaction records without requiring dense task labels. A transaction foundation model could use reconstruction, denoising, masked-field recovery, or variational generation as self-supervised objectives to learn reusable representations of payment events, users, merchants, devices, and accounts. These representations can then be adapted to downstream tasks through lightweight classifiers, fine-tuning, retrieval, or feature fusion with other transaction encoders.

The main advantage of autoencoder-based designs is their ability to exploit unlabeled transaction data and learn compact latent representations. They can also support synthetic tabular data generation, which is a foundation-oriented capability because it enables data augmentation, simulation, privacy-aware sharing, and model evaluation beyond a single downstream label. 
The same latent representations can support fraud detection, payment authorization, AML, merchant recommendation, customer segmentation, spending behavior modeling, dispute triage, and transaction enrichment.
However, reconstruction quality does not always align with task relevance, high-capacity models may learn to reconstruct rare or undesirable patterns, and latent representations may miss temporal or relational dependencies unless sequence or graph context is incorporated. For this reason, combining autoencoder-based transaction foundation models with temporal encoders, graph encoders, or supervised adaptation layers represents one possible direction for further exploration.

\subsubsection{Tree-based Transaction Models}
\label{subsec:tree_based_transaction_models}

\textbf{Representative models.}
Tree-based transaction models learn supervised decision functions from fixed-dimensional transaction features. A single decision tree recursively partitions the feature space according to attributes such as transaction amount, merchant category, payment channel, device information, location, account age, and historical activity statistics. Ensemble methods improve this basic structure by combining many trees. Bagging-based models aggregate predictions from trees trained on different samples or feature subsets, while boosting-based models construct trees sequentially so that later trees focus on errors made by earlier ones.

Boosted tree models remain strong reference models for structured transaction data because they capture nonlinear feature interactions, require relatively little feature scaling, and are efficient at inference time. Research papers and benchmarks on tabular learning continue to show that tree ensembles are difficult baselines for neural tabular models to outperform on many structured prediction tasks~\citep{jiang2025representationlearningtabulardata,gorishniy2023revisitingdeeplearningmodels,holzmuller2024better}. In transaction systems, their effectiveness depends heavily on the quality of the input representation: temporal behavior, merchant history, device reuse, geographic change, and graph-derived signals usually need to be summarized into 
engineered features before training, a process that requires substantial human effort,
domain knowledge, and practical experience.
Designing and maintaining these features requires substantial domain expertise and engineering effort, often repeated across tasks and institutions. Transaction foundation models could reduce this burden by learning reusable temporal and relational representations through pretraining, allowing downstream tree models to use learned embeddings with less task-specific feature engineering.

\textbf{Applications in finance and payment.}
Tree-based models have been widely used in payment and transaction applications because they are accurate, interpretable, and easy to deploy in high-throughput scoring systems. They can support transaction fraud classification, account-risk scoring, merchant-risk assessment, payment-default prediction, and online authorization decisions when labeled outcomes and reliable engineered features are available~\citep{10341223,10737241,Hafez2025ASR}. Their low inference latency and compatibility with existing feature stores make them practical for production payment-risk pipelines.

Tree-based models can complement neural representation learning by combining tabular features with learned signals. For example, BGNN jointly trains gradient-boosted decision trees and graph neural networks to capture both tabular attributes and relational structure~\citep{ivanov2021boostconvolvegradientboosting}. In transaction foundation modeling, a complementary design would use pretrained encoders to produce transaction embeddings or risk scores, which could be combined with raw transaction attributes and behavioral aggregates as inputs to a downstream tree ensemble. This would allow tree-based models to serve as task-specific predictors over reusable transaction representations.

\textbf{Potential role in transaction foundation models.}
Tree-based models are not usually foundation models themselves, because they are primarily trained for fixed supervised objectives over engineered features. Their role in transaction foundation modeling is therefore more likely to be complementary. First, they provide strong tabular baselines for evaluating whether learned transaction representations improve over carefully engineered features. Second, they can support downstream prediction using engineered
transaction features, optionally augmented with outputs from
pretrained sequence, graph, or autoencoder-based models. Third, feature importance and rule-based explanations from tree ensembles can help interpret which transaction attributes or learned representations contribute to a downstream decision.

The main advantage of tree-based designs is their efficiency, robustness on structured data, and compatibility with existing payment infrastructure. Their main limitation is that they do not natively maintain temporal or relational state. Long-term transaction order, multi-hop entity connections, and evolving user or merchant behavior must be compressed into fixed features before training. Therefore, tree-based models may not provide foundation-modeling capability by themselves, but they remain useful as online scoring models or downstream adaptation heads.
For transaction foundation models, this suggests a practical hybrid design: foundation encoders can learn reusable temporal, graph, or reconstruction-based representations, while tree ensembles provide fast and interpretable adaptation for a wider range of payment tasks, including authorization, risk review, personalization, merchant recommendation, customer segmentation, dispute triage, and behavioral analytics.

\subsubsection{Diffusion-based Transaction Models}

\textbf{Representative models.}
Diffusion-based models learn data distributions through a gradual noising and denoising process. Early diffusion and score-based models formulate generation as reversing a corruption process, where a neural network learns to recover clean samples from noisy inputs~\citep{pmlr-v37-sohl-dickstein15,ho2020denoisingdiffusionprobabilisticmodels,song2021scorebasedgenerativemodelingstochastic}. For transaction modeling, key design choices include how diffusion
handles numerical and categorical fields, incorporates contextual
conditions and domain constraints, and operates over individual
records, transaction sequences, or learned behavioral representations.

The representative models differ primarily in their diffusion spaces,
mechanisms for modeling feature dependencies, and generation targets.
For mixed-type records, TabDDPM applies Gaussian diffusion to numerical
features and multinomial diffusion to categorical features.
A shared MLP denoiser predicts numerical noise and categorical
distributions, learning feature dependencies from the jointly corrupted
record~\citep{3618408.3619133}.
CoDi also distinguishes continuous and discrete variables, but uses two
mutually conditioned diffusion models. Its additional contrastive objective distinguishes matched
continuous--discrete combinations from mismatched ones, explicitly
reinforcing dependencies between the two feature
groups~\citep{lee2023codicoevolvingcontrastivediffusion}.
More generally, D3PM makes the discrete corruption kernel a design
choice, supporting structured transition matrices beyond uniform
categorical corruption, including embedding-based and absorbing-state
transitions~\citep{austin2023structureddenoisingdiffusionmodels}.

FinDiff takes a different approach to mixed-type modeling: categorical
fields are mapped to continuous embeddings and concatenated with
normalized numerical features, allowing Gaussian diffusion to operate
over the combined representation. Generated categorical embeddings are
subsequently mapped back to categories through nearest-neighbor
lookup~\citep{sattarov2023findiffdiffusionmodelsfinancial}.
Thus, its distinction from TabDDPM lies in continuous diffusion over
categorical embeddings versus discrete diffusion over categorical
states. Beyond feature representation, Constrained Tabular Diffusion
for Finance introduces sampling-time feasibility operations into
mixed-type tabular diffusion, addressing explicit validity constraints
in addition to statistical fidelity~\citep{cardei2025constrained}.

A further distinction concerns record-level versus sequence-level
generation. StDDPM incorporates temporal dependencies into the
denoising process to generate multivariate banking transaction
sequences~\citep{tarkhaneh2025stddpm}.
The noise distribution introduces heavier-tailed perturbations, whereas
the recurrent denoiser models temporal dependencies across transactions.
These choices address different aspects of sequence synthesis and
should be distinguished from the treatment of mixed-type fields in
record-level generators.

Diffusion can also operate over learned behavioral representations.
In multi-behavior sequential recommendation, FatsMB first constructs
a latent preference space using a multi-behavior autoencoder.
It then denoises preference representations conditioned on
behavior-agnostic user preferences and the target behavior, using
multi-condition guided layer normalization and classifier-free
guidance~\citep{yang2026agnostic}.
Unlike transaction-history generators, its output is a behavior-specific
preference representation decoded for next-item prediction.
Taken together, these studies illustrate distinct roles for diffusion
in mixed-type record synthesis, constrained generation, temporal
sequence synthesis, and conditional representation learning.
They provide potential components for transaction foundation models,
although these capabilities alone do not establish broad transfer
across transaction tasks.

\textbf{Applications in payment and transaction tasks.}
Diffusion-based models have been applied to synthetic financial
record generation. FinDiff evaluates this capability on several
financial datasets, including payment records, assessing statistical
fidelity and the predictive utility of the generated
data~\citep{sattarov2023findiffdiffusionmodelsfinancial}.
Synthetic payment records can support model development and
evaluation when access to real transaction data is restricted.

Beyond individual records, StDDPM generates multivariate banking
transaction sequences and evaluates their similarity to real account
histories in terms of transaction amounts, cash flows, transaction
types, and temporal
patterns~\citep{tarkhaneh2025stddpm}.
This extends diffusion-based synthesis to dependencies across
transactions within an account.

\textbf{Potential role in transaction foundation models.}
Diffusion models provide a foundation-oriented capability because they learn to model the full transaction data distribution beyond individual downstream
prediction ~\citep{3618408.3619133,sattarov2023findiffdiffusionmodelsfinancial,cardei2025constrained}. A transaction foundation model could use denoising, masked-field recovery, conditional generation, or sequence completion as pretraining objectives over large-scale payment records~\citep{3618408.3619133,lee2023codicoevolvingcontrastivediffusion}. The resulting model could then be adapted to multiple downstream tasks, including authorization, fraud detection, AML, personalization, merchant recommendation, customer segmentation, synthetic data generation, and behavioral analytics.

The main advantage of diffusion-based designs is their strong generative capability. They can support realistic synthetic tabular data, missing-field reconstruction,
and controlled scenario generation~\citep{sattarov2023findiffdiffusionmodelsfinancial,cardei2025constrained}. Their main limitations are computational cost, sampling latency, and the difficulty of modeling heterogeneous transaction fields with both numerical and categorical attributes~\citep{3618408.3619133,lee2023codicoevolvingcontrastivediffusion}.
In practical transaction foundation models, diffusion modules may therefore be combined with Transformer, graph, or autoencoder-based encoders: the encoder learns reusable transaction representations, while the diffusion component supports generation, augmentation, and imputation.

\subsubsection{Recurrent Neural Networks}
\label{subsec:rnn_transaction_models}

\textbf{Representative models.}
Before the recent shift toward Transformer and foundation-model-based architectures, recurrent neural networks (RNNs), long short-term memory networks (LSTMs), and gated recurrent units (GRUs) were widely used to model transaction sequences~\citep{cho2014learningphraserepresentationsusing,Branco_2020,10341223,zhang2021transaction}. These models process events in chronological order and maintain a hidden state that summarizes previously observed activity. In payment settings, each event can include transaction amount, merchant category, payment channel, timestamp, device information, location, and other contextual attributes. The recurrent hidden state then serves as a compact behavioral representation of a user, account, card, or merchant.

Most recurrent transaction models represent each entity's activity as a single chronological sequence. This design is simple and naturally supports online updates, since a new transaction can be incorporated by updating the current hidden state. LSTMs and GRUs use gating mechanisms to control how much past information is retained or forgotten, which helps preserve useful signals over longer histories. Interleaved Sequence RNNs further extend this design by modeling multiple related event streams, allowing transactions associated with different cards, merchants, devices, or activity types to jointly inform the learned representation~\citep{Branco_2020}. 
\textbf{TallierLTM}~\citep{Skalski_2023} combines
next-event prediction with past reconstruction to pretrain a GRU-based
encoder on transaction histories and learn reusable purchasing
representations.

\textbf{Applications in finance and payment.}
RNN-based transaction representations have been used in payment fraud detection, transaction-risk scoring, anomaly detection, and account-level behavior modeling~\citep{Branco_2020,10341223}. Their main benefit is that the decision for a current transaction can depend on recent behavioral context alongside static transaction attributes. This is useful when risk signals appear as changes in spending frequency, merchant transitions, location shifts, payment-channel changes, or deviations from an account's usual temporal pattern.

Beyond risk-related tasks, recurrent representations can also support broader payment applications. A hidden state summarizing a user's recent transaction history can be used for spending behavior modeling, merchant or category preference prediction, personalized offers, customer segmentation, and next-transaction or next-merchant prediction \citep{zhuang2020multi,katariya2025fintrec,braithwaite2026spendingneedsattentionmodeling}. Merchant-side sequences can similarly represent changes in merchant activity, seasonal patterns, and customer mix. These use cases make RNNs relevant not only as fraud models, but also as sequence encoders for payment behavior understanding.

\textbf{Potential role in transaction foundation models.}
RNNs provide an early design pattern for transaction representation learning: maintain a compact state that evolves as new events arrive. This state-based formulation is attractive for online payment systems because the model does not need to repeatedly reprocess the full transaction history at inference time. A transaction foundation model could use recurrent objectives such as next-event prediction, next-attribute prediction, masked-event recovery, or sequence autoencoding to pretrain behavioral representations on unlabeled transaction histories~\citep{Skalski_2023}. These representations could then be adapted to downstream tasks such as authorization, fraud detection, AML, merchant recommendation, personalization, customer segmentation, and behavioral analytics.

Compared with Transformers, RNNs offer efficient incremental state updates but weaker parallelization and long-range modeling. During training, recurrent computation is sequential, whereas Transformers can process many positions in parallel through self-attention.
During inference, RNNs maintain a fixed-size hidden state, while Transformers use a growing or truncated key-value (KV) cache to retain richer token-level context at the cost of higher memory usage and more careful context-window management. The RNN state is cheaper and easier to update, but it can become an information bottleneck because the entire history must be compressed into one vector. Relatedly, linear-attention mechanisms resemble recurrent architectures because they replace full pairwise attention with an updateable state or kernelized summary, suggesting another way in which RNN-style state tracking can contribute to foundation-model architecture design. As a result, RNN-based designs may remain useful for lightweight online transaction modeling, while Transformer or hybrid recurrent-attention models are better suited for foundation-model-scale pretraining and transfer.

\begin{table*}[!htbp]
\centering
\caption[Representative Components for Payment Transaction Modeling]{Representative components for payment transaction modeling.
Models are grouped by component function.
Examples include transaction foundation models, general-purpose
architectures, and complementary methods.}
\label{tab:model_components}
\begingroup
\footnotesize
\setlength{\tabcolsep}{4pt}
\renewcommand{\arraystretch}{1.03}
\begin{tabularx}{\textwidth}{
    @{}
    >{\raggedright\arraybackslash}p{0.23\textwidth}
    >{\raggedright\arraybackslash}X
    >{\raggedright\arraybackslash}p{0.41\textwidth}
    @{}
}
\toprule
\textbf{Model component}
& \textbf{Function}
& \textbf{Representative models and sources} \\
\midrule

\multicolumn{3}{@{}l}{\textbf{Input representation}} \\
\addlinespace[1pt]
\multicolumn{3}{@{}l}{\hspace*{1em}\textbf{Raw transaction encoding}} \\
\addlinespace[1pt]

Transaction tokenization
& Map transaction attributes and text into discrete token sequences.
& PANTHER~\citep{li2025panthergenerativepretraininglanguage},
  nuFormer~\citep{braithwaite2026spendingneedsattentionmodeling} \\
\addlinespace[1.5pt]

Field-level attention
& Model interactions among transaction fields.
& FATA-Trans~\citep{Zhang_2023},
  PRAGMA~\citep{ostroukhov2026pragmarevolutfoundationmodel},
  TransactionGPT-2D/3D~\citep{dou2026transactiongpt},
  Large Payments Model~\citep{raman2026large},
  TabTransformer~\citep{huang2020tabtransformertabulardatamodeling},
  SAINT~\citep{somepalli2021saintimprovedneuralnetworks} \\
\addlinespace[1.5pt]

Event-level MLP
& Combine structured fields into an event embedding.
& TransactionGPT-1D~\citep{dou2026transactiongpt},
  TREASURE~\citep{yeh2026treasurevisapaymentfoundation} \\
\addlinespace[1.5pt]

Temporal encoding
& Encode timestamps, intervals, and temporal context.
& FATA-Trans~\citep{Zhang_2023},
  TransactionGPT~\citep{dou2026transactiongpt},
  FraudTransformer~\citep{aminian2025fraudtransformertimeawaregpttransaction},
  Temporal Contrastive Transformer~\citep{butvinik2026temporal},
  PRAGMA~\citep{ostroukhov2026pragmarevolutfoundationmodel},
  LPM~\citep{raman2026large}\\

\multicolumn{3}{@{}l}{\hspace*{1em}\textbf{Semantic and multimodal integration}} \\
\addlinespace[1pt]

LLM serialization or adapter
& Align transaction data with an LLM.
& VRLLM~\citep{dou2026vrllmturningllmspowerful},
LATTE~\citep{fadeev2025lattelearningalignedtransactions},
MINT~\citep{kamalaruban2026mint},
  tab.LLM~\citep{raman2024scalablerepresentationlearningmultimodal},
  SeqLLM~\citep{li2026seqllmaugmentingllmsbehavioralsequence} \\
\addlinespace[1.5pt]

Document encoder
& Encode document text, layout, or visual content.
& LayoutLM~\citep{Xu_2020},
  LayoutLMv2~\citep{xu2022layoutlmv2multimodalpretrainingvisuallyrich},
  Donut~\citep{kim2022ocrfreedocumentunderstandingtransformer} \\

\midrule
\multicolumn{3}{@{}l}{\textbf{Sequence modeling}} \\
\addlinespace[1pt]

Bidirectional encoder
& Contextualize events using both directions within an observed history.
& BERT4ETH~\citep{Hu_2023},
  FATA-Trans~\citep{Zhang_2023},
  PRAGMA~\citep{ostroukhov2026pragmarevolutfoundationmodel},
  PDT~\citep{dai2023pdt} \\
\addlinespace[1.5pt]

Causal decoder
& Model each event using only preceding events.
& TransactionGPT~\citep{dou2026transactiongpt},
  TREASURE~\citep{yeh2026treasurevisapaymentfoundation},
  FraudTransformer~\citep{aminian2025fraudtransformertimeawaregpttransaction},
  LPM~\citep{raman2026large}\\
\addlinespace[1.5pt]

Hierarchical temporal encoder
& Aggregate events and model dependencies across temporal groups.
& SSH-T3~\citep{10.1145/3746252.3761504} \\
\addlinespace[1.5pt]

Recurrent encoder
& Update behavioral representations as events arrive.
& Interleaved Sequence RNNs~\citep{Branco_2020},
  TallierLTM~\citep{Skalski_2023} \\

\midrule
\multicolumn{3}{@{}l}{\textbf{Relational modeling}} \\
\addlinespace[1pt]

Homogeneous graph modeling
& Provably Powerful Graph Neural Networks for Directed Multigraphs.
& Graph-based AML~\citep{egressy2024provablypowerfulgraphneural}\\
\addlinespace[1.5pt]

Heterogeneous graph encoder
& Integrate information across different entity and transaction types.
& FIW-GNN~\citep{10302538},
  DyHDGE~\citep{WANG2024486} \\
\addlinespace[1.5pt]

Multi-relational graph encoder
& Model relation-specific interactions and transaction edge characteristics.
& Multi-relational GNN~\citep{hyun2023anti} \\
\addlinespace[1.5pt]

Dynamic or streaming graph modeling
& Model evolving graph structures and temporal interaction patterns.
& FiFrauD~\citep{10.1145/3641857},
  DyHDGE~\citep{WANG2024486},
  STG-DGR~\citep{10.1145/3774904.3792195},
  THeGCN~\citep{yan2025thegcntemporalheterophilicgraph} \\
\addlinespace[1.5pt]

Group or subgraph modeling
& Capture coordinated behavior and suspicious transaction sub-networks.
& GAGNN~\citep{10114503},
  AMAP~\citep{chai2023towards} \\
\addlinespace[1.5pt]

Graph transformer
& Model transaction dependencies through graph-aware attention.
& STA-GT~\citep{tian2023transactionfrauddetectionspatialtemporalaware},
  FraudGT~\citep{10.1145/3677052.3698648} \\

\midrule
\multicolumn{3}{@{}l}{\textbf{Evidence retrieval}} \\
\addlinespace[1pt]

Context retriever
& Retrieve examples or documents for contextual reasoning.
& FinFRE-RAG~\citep{tan2026understandingstructuredfinancialdata},
    SR-Fraud~\citep{tan2026srfraudoutcomesupervisedreflectivellm},
  Mixture-of-RAG~\citep{Zhang_2026} \\

\addlinespace[1.5pt]
Entity memory retriever
& Retrieve refreshed entity behavior representations to augment anomaly scoring.
& PersonaAgent~\citep{fang2026personaagent} \\

\midrule
\multicolumn{3}{@{}l}{\textbf{Prediction and generation}} \\
\addlinespace[1pt]

Behavior distribution predictor
& Predict future behavior distributions over multiple time horizons.
& MSDP~\citep{10.1145/3583780.3614714} \\
\addlinespace[1.5pt]

Tabular in-context learner
& Predict from labeled context without parameter updates.
& TabPFN-3~\citep{grinsztajn2026tabpfn3technicalreport},
  Kumo Tabular~\citep{qu2026nvidiakumotabularpushing} \\
\addlinespace[1.5pt]

Diffusion denoiser
& Generate records or sequences through iterative denoising.
& TabDDPM~\citep{3618408.3619133},
  CoDi~\citep{lee2023codicoevolvingcontrastivediffusion},
  FinDiff~\citep{sattarov2023findiffdiffusionmodelsfinancial},
  StDDPM~\citep{tarkhaneh2025stddpm} \\
\addlinespace[1.5pt]

Tree-based predictor
& Predict from structured features or learned embeddings.
& XGBoost~\citep{Chen_2016},
  LightGBM~\citep{3294996.3295074},
  Random Forests~\citep{breiman2001random} \\

\bottomrule
\end{tabularx}
\endgroup
\end{table*}

\subsection{Current Landscape of Transaction Foundation Models}

The developments summarized in Figure~\ref{fig:evo_tree} indicate a growing effort to establish shared modeling foundations for payment transactions. Across industry-associated research and public reports, a central objective is to reuse knowledge learned from large transaction corpora across multiple payment and banking applications. The architectural archetypes in Figure~\ref{fig:archetypes} provide complementary routes toward this objective. This section first summarizes their capabilities and trade-offs, then examines how existing industrial systems incorporate these capabilities and what their evaluations demonstrate about reuse and generality.

\subsubsection{Architectural Trade-offs}

Different model families offer complementary trade-offs for transaction foundation modeling.
Table~\ref{tab:model_components} summarizes representative components across input representation, sequence modeling, relational modeling, evidence retrieval, and prediction and generation. This component-level view highlights how different model families contribute complementary functions that can be combined within a transaction modeling system.
Transformer-based models are strong general-purpose backbones because self-attention captures long-range dependencies and event-level interactions across transaction histories, while parallel training makes them more scalable than recurrent models for large-scale pretraining. Masked or autoregressive objectives can exploit large unlabeled payment logs, and flexible tokenization allows numerical, categorical, temporal, and contextual fields to be represented in a shared sequence format. These properties make Transformers useful for broad downstream adaptation, sequence-level transaction understanding, and transaction-sequence simulation.

LLM-based and hybrid language--structure models extend transaction modeling by connecting structured records with textual descriptions, merchant information, product categories, policies, dispute narratives, external documents, and analyst workflows. They can support semantic enrichment, retrieval-augmented risk or compliance reasoning, explanation generation, case summarization, weak supervision, synthetic scenario construction, and cross-modal alignment. Their main limitation is that language models are not naturally optimized for transaction-specific numerical, categorical, temporal, and relational structure, so they usually require transaction tokenization, structured serialization, retrieval modules, or alignment objectives.

Graph-based models can capture payment signals arising from interactions among users, accounts, merchants, devices, addresses, and transactions. By modeling heterogeneous entities and multi-relational edges, they can capture relational, multi-hop, and group-level transaction patterns for risk assessment, compliance, and recommendation, while also supporting reusable graph representations and synthetic payment graph generation. Their main challenges are graph construction, temporal updating, and scalable sampling for real-time payment systems.

\subsubsection{Established Industrial Transaction Foundation Models}

Existing industrial systems combine structured-field modeling, temporal
modeling, and contextual information according to their data sources
and target applications. Their reusable components include transaction
representations, user-history embeddings, and pretrained backbones,
which are accessed through prediction heads, embedding extraction,
parameter-efficient adaptation, or language-integrated interfaces.
The following examples illustrate these different combinations in
industry-associated research and reported deployments.

Training objectives provide another distinction among these systems.
Some models learn through masked reconstruction of transaction fields
or banking events, whereas others predict future transactions or
behavior tokens autoregressively. Several systems additionally
incorporate payment-network outcomes, contrastive representation
learning, or downstream task supervision. These choices shape both
the information encoded during training and the interfaces through
which the resulting representations are reused.

\textbf{TransactionGPT.}
Visa's TransactionGPT combines structured-field modeling, temporal
sequence modeling, and modality fusion in a transaction foundation
model~\citep{dou2026transactiongpt}. Its 3D-Transformer architecture
uses specialized metadata, feature, and temporal Transformers to
process transaction metadata, downstream features, and transaction
histories. In the 3D-FMT variant, virtual tokens compress information
and connect these components before temporal modeling.
Its self-supervised objective predicts four properties of the next
transaction: the time gap, amount, merchant identity, and merchant
category code. Numerical targets are learned with squared error
after a logarithmic transformation, while categorical targets use
cross-entropy. The framework also supports joint optimization with
downstream supervised losses, together with regularization of the
virtual-token projections.
Trained on billions of transactions, TransactionGPT is evaluated on
transaction generation, anomaly detection, and merchant-category
prediction. Its comparison with a production anomaly detector
illustrates how future-transaction modeling and task-specific
supervision can be combined within a shared architecture.

\textbf{TREASURE.}
Visa's TREASURE uses a decoder-only Transformer with causal
self-attention to jointly model consumer behavior and payment-network
signals~\citep{yeh2026treasurevisapaymentfoundation}.
Dedicated input modules encode static card-associated attributes
and dynamic transaction attributes before temporal modeling.
At each sequence position, the model predicts both the attributes
of the next transaction and network signals associated with the
current transaction, including response codes and system flags.
These outcome signals are prediction targets rather than input
attributes.
Its training objective combines attribute-specific losses:
Gaussian negative log-likelihood for log-transformed numerical
targets, cross-entropy for low-cardinality categorical targets,
and an InfoNCE objective with sampled negatives for high-cardinality
targets. This design supports prediction over large entity
vocabularies without computing full-vocabulary logits at every
training step.
TREASURE is evaluated both as a standalone abnormal-behavior
detector and as a provider of user and merchant embeddings for
recommendation. Its shared representations therefore encode
behavioral progression alongside transaction-processing outcomes.

\textbf{PRAGMA.}
Revolut's PRAGMA learns representations from heterogeneous banking
event histories and contextual profile
information~\citep{ostroukhov2026pragmarevolutfoundationmodel}.
It represents fields through semantic keys, values, and temporal
coordinates. Separate bidirectional encoders process individual
events and profile state, after which a History Encoder
contextualizes their aggregated representations.
Pretraining uses masked reconstruction with three complementary
corruption strategies: individual-token masking, whole-event
masking, and semantic-type masking that hides values associated
with selected keys. The reconstruction head combines local
within-event context, contextualized event representations, and
user-level context, and is trained with cross-entropy and label
smoothing.
Downstream adaptation uses either linear probes on frozen
record-level embeddings or low-rank adaptation of the pretrained
backbone. Evaluations include credit scoring, fraud detection,
product recommendation, and customer lifetime value prediction.
PRAGMA thus extends transaction representation learning to
multi-source banking histories, while retaining distinct
representations of event content, temporal context, and profile
state.

\textbf{PANTHER.}
PANTHER combines generative behavioral pretraining with lightweight
discriminative modeling for real-time payment applications, with
deployment reported at WeChat
Pay~\citep{li2025panthergenerativepretraininglanguage}.
Its structured tokenizer assigns behavioral tokens to combinations
of payment channel, discretized amount, merchant category, and
risk level. The resulting combinatorial vocabulary contains
approximately 2 million possible tokens. To reduce sparsity,
overfitting, and computational costs, PANTHER retains the 60,000
most frequent combinations, covering over 96\% of historical
transactions, and maps the remaining combinations to a shared
\texttt{[UNK]} token.
An autoregressive Transformer
is augmented with a Sequence Pattern Recognition Module that
combines multi-scale convolutions and cross-attention to capture
recurring behavioral patterns.
Pretraining learns to predict subsequent behavioral tokens from
historical sequences. A user-profile representation incorporates
static attributes and dynamic transaction histories, while an
additional contrastive objective encourages users with similar
payment behaviors to have nearby representations.
For downstream fraud detection, a lightweight discriminative
model combines cached profile embeddings with current transaction
context, recent behavioral patterns, and deviations from predicted
behavior. Computing the pretrained representations offline
reduces the amount of sequence processing required during online
scoring. PANTHER illustrates how generative sequence learning and
contrastive personalization can supply complementary signals to
an operational fraud-detection pipeline.

\textbf{nuFormer.}
Nubank's nuFormer uses a GPT-like, decoder-only Transformer to
learn user representations from transaction
histories~\citep{braithwaite2026spendingneedsattentionmodeling}.
Each transaction is encoded as a compact sequence combining
special tokens for structured attributes, such as amounts and
timestamps, with tokenized textual descriptions.
The backbone is pretrained using autoregressive next-token
prediction over concatenated transaction histories, learning
dependencies both within individual transactions and across
successive events.
For downstream prediction, the final non-padding token state
serves as the user representation. The Joint Fusion framework
combines this representation with existing tabular features
through a neural tabular branch, allowing the sequence and
tabular components to be optimized together under task
supervision. For binary classification, adaptation uses
cross-entropy, with LoRA reducing the memory cost of updating
the Transformer.
The reported evaluations cover credit default prediction,
lending, income prediction, and spending prediction, including
production deployments. These results illustrate how pretrained
transaction representations can complement established
features through joint supervised adaptation.

\textbf{SeqLLM.}
SeqLLM augments pretrained Qwen3 language-model backbones with
behavioral-sequence modeling for merchant risk assessment at
WeChat Pay~\citep{li2026seqllmaugmentingllmsbehavioralsequence}.
It introduces a dedicated field-level behavioral vocabulary and
a lightweight residual projector that maps behavioral embeddings
into the LLM's semantic space.
Training first aligns behavior tokens with language through
token-to-text translation and multi-event reasoning tasks.
Sequence capability is then learned through task-prefixed
supervised fine-tuning: an observed history forms the prompt,
and subsequent events form the response. The autoregressive
negative log-likelihood is computed only on the response tokens,
making future-event prediction an instruction-conditioned task.
The resulting model is further fine-tuned on labeled merchant
risk examples that combine textual profiles with behavioral
histories and generate risk-control decisions.
The reported deployments include merchant screening with the
joint model and reuse of its pretrained behavior-token
embeddings to initialize a downstream fraud detector.
SeqLLM therefore connects sequence pretraining with both
language-integrated assessment and embedding-based transaction
scoring.

\textbf{Large Payments Model.}
JPMorgan Chase's Large Payments Model (LPM) learns reusable payment
representations directly from structured transaction
records~\citep{raman2026large}.
Field-specific encoders handle numerical, categorical, and textual
inputs, including high-cardinality identifiers.
Its \emph{Independent} variant uses bidirectional attention within
each transaction and is pretrained through hybrid masking of
individual fields, related field groups, and lifecycle-dependent
outcomes. Reconstruction uses cross-entropy, mean-squared error,
or focal loss according to the target type and class imbalance.
Its \emph{Sequence} variant compresses transactions into latent
channels and interleaves within-transaction processing with causal
temporal attention. A weighted objective supplies dense supervision
for current-transaction outcomes and next-event attributes, while
withholding targets unavailable at the relevant decision point.
Pretrained on up to 400 billion tokens, LPM supports direct
prediction, reuse of transaction and field embeddings, and
lightweight adaptation. Evaluations cover fraud detection,
network responses, retry outcomes, and transfer to an eventual
retry-approval target absent from pretraining. The paper also
reports optional distillation and production serving, connecting
representation reuse with operational payment constraints.

\textbf{KumoRFM-2.}
Kumo's KumoRFM-2 learns reusable predictors over linked relational
tables without manual flattening~\citep{hudovernik2026kumorfm2scalingfoundationmodels}.
Database records form nodes in a temporal heterogeneous graph,
with primary--foreign key relationships defining edges.
Prediction uses time-consistent subgraphs containing only
records available at the corresponding prediction time.
Its hierarchical architecture first extracts row representations
through alternating column and row attention, then combines
foreign-key attention across tables with cross-sample attention
across labeled context examples. Context labels enter early,
conditioning feature extraction and relational processing on the
prediction task rather than only informing the final prediction.
Context selection combines the target entity's historical
examples, including lagged targets and prior subgraphs, with
recent global examples from other entities.
Pretraining progresses from single-table tasks to relational
structures, using synthetic tables and graphs generated through
structural causal models alongside real-world databases and
predictive queries.
The pretraining objective is to predict query targets conditioned
on labeled context examples and their time-consistent relational
subgraphs across diverse databases and tasks.
Downstream use supports in-context
classification and regression, with optional fine-tuning when
task-specific data exceeds context capacity.
Evaluated on 41 relational benchmark tasks, KumoRFM-2 also
supports billion-scale databases. For transaction modeling,
this design offers a way to integrate linked customer,
merchant, and payment records through task-conditioned
relational representations.

Across these systems, tokenization differs primarily in granularity
and parameter sharing. PANTHER assigns a discrete token to an
entire attribute combination, producing short sequences but a
combinatorially growing vocabulary~\citep{li2025panthergenerativepretraininglanguage}.
SeqLLM instead assigns tokens to individual field--value pairs,
allowing different events to share field tokens and represent
previously unseen combinations~\citep{li2026seqllmaugmentingllmsbehavioralsequence}.
PRAGMA separates semantic keys, type-specific value tokens, and
temporal coordinates, using numerical buckets, categorical tokens,
and subword-tokenized text~\citep{ostroukhov2026pragmarevolutfoundationmodel}.
nuFormer similarly combines specialized numerical and temporal
tokens with subword-tokenized transaction
descriptions~\citep{braithwaite2026spendingneedsattentionmodeling}.
These approaches share the goal of preserving transaction
structure without verbose text serialization, but trade vocabulary
size against sequence length and compositional generalization.
TransactionGPT \citep{dou2026transactiongpt}, TREASURE \citep{yeh2026treasurevisapaymentfoundation}, and LPM \citep{raman2026large} instead construct continuous
field or transaction representations, avoiding the need to assign
a discrete vocabulary entry to every complete transaction
configuration.

Merchant identity introduces a further scalability challenge.
TransactionGPT and TREASURE explicitly learn merchant-ID
embeddings, requiring them to handle large embedding tables and
expensive next-merchant prediction.
TransactionGPT addresses embedding storage through compositional
embeddings: multiple hashes map each merchant ID to shared
embedding entries whose vectors are aggregated~\citep{dou2026transactiongpt}.
TREASURE addresses prediction costs through an InfoNCE objective
with negatives shared across transactions and time
steps~\citep{yeh2026treasurevisapaymentfoundation}.
By comparison, PANTHER's tokenizer uses merchant categories,
while nuFormer's main formulation uses amounts, dates, and
descriptions rather than a dedicated merchant-ID embedding
table~\citep{li2025panthergenerativepretraininglanguage,
braithwaite2026spendingneedsattentionmodeling}.
Such category-level or textual representations differ from
learning embeddings for individual merchant identities.

TransactionGPT's compositional embeddings also suggest a
transferable principle for transaction tokenization: sharing
embedding parameters can retain a larger set of distinct token
IDs with fewer trainable parameters, complementing PANTHER-style
vocabulary pruning. Applying this principle to other tokenizers
remains a research direction, and embedding compression alone
does not eliminate the cost of full-vocabulary prediction.

\subsubsection{Boundaries of Current Generality}

Generality in transaction modeling has several dimensions. A pretrained model may support multiple tasks within one institution, transfer to new customer populations or future periods, accommodate unfamiliar schemas, or answer previously unseen predictive questions. Success along one dimension does not establish the others. For example, PRAGMA evaluates adaptation across multiple banking tasks, whereas MINT investigates predictive question answering across in-distribution and out-of-distribution questions~\citep{ostroukhov2026pragmarevolutfoundationmodel,kamalaruban2026mint}. These evaluations examine distinct forms of reuse and should not be treated as interchangeable evidence of universal transaction understanding.

Alongside transaction-native industrial models, TabPFN-3 provides a general-purpose approach to reusable structured prediction~\citep{grinsztajn2026tabpfn3technicalreport}. Pretrained across synthetic tabular datasets, it performs prediction by conditioning on labeled examples from a target table, without task-specific parameter updates in its standard inference procedure. This dataset-level reuse differs from adapting a transaction-history encoder or making zero-shot predictions over unfamiliar questions. Its general tabular capabilities provide a useful comparison, but do not alone establish deployment within payment systems or explicit modeling of transaction histories and entity relationships.

Taken together, the systems reviewed above distinguish existing transaction foundation models from complementary modeling components. Transaction-native pretrained systems such as TransactionGPT~\citep{dou2026transactiongpt}, TREASURE~\citep{yeh2026treasurevisapaymentfoundation}, and PRAGMA~\citep{ostroukhov2026pragmarevolutfoundationmodel} demonstrate reusable capabilities through multiple downstream tasks, while PANTHER~\citep{li2025panthergenerativepretraininglanguage}, SeqLLM~\citep{li2026seqllmaugmentingllmsbehavioralsequence}, and nuFormer~\citep{braithwaite2026spendingneedsattentionmodeling} illustrate how pretrained behavioral representations can be incorporated into deployed payment and banking pipelines. Other model families offer capabilities that may complement these foundations: graph-based components can introduce relational context, autoencoder and VAE-based modules can support compact representation learning, diffusion models can extend generative capabilities, and recurrent encoders and tree-based prediction heads can support efficient deployment. Their potential contribution lies in how they are pretrained, reused, or integrated into a broader system.

\section{Challenges and Future Directions}

The preceding sections
reviewed transaction data and its characteristics, the complementary capabilities of different model families for transaction modeling, and representative foundation models. The model families covered in this paper, including Transformers, language models, graph models, autoencoders, tree-based models, RNNs, and diffusion models, contribute complementary capabilities to transaction modeling. These approaches provide building blocks for learning temporal behavior, relational structure, tabular representations, synthetic data, efficient online prediction, and operational decision support. However, building transaction foundation models requires more than combining existing architectures. Some challenges become more pronounced at foundation-model scale, such as data heterogeneity, domain transfer, concept drift, privacy, and real-time serving. Others, including rich supervision, agentic governance, trustworthy explanation, and reliable auto-research environments, remain only partially addressed by prior work.

\subsection{Heterogeneous Transaction Data and Multimodal Representation}

\textbf{Challenge.}
Transaction data are highly heterogeneous and structurally complex. A transaction-intelligence system may need to jointly process numerical attributes, categorical variables, temporal sequences, textual descriptions, operational logs, and relationships among users, merchants, accounts, devices, and institutions. These sources correspond to multiple transaction modalities, including structured tabular fields, sequential behavioral histories, relational or graph-based entity interactions, unstructured text such as merchant descriptions and dispute narratives, and operational evidence such as logs, rules, alerts, and policy documents. High-cardinality categorical features, such as merchant identifiers, device fingerprints, account IDs, product categories, and location codes, further complicate representation learning because they are sparse, long-tailed, frequently changing, and difficult to share across platforms. Learning a unified representation that preserves transaction-level details, long-term behavioral patterns, and cross-entity dependencies therefore remains difficult.

\textbf{Current solutions.}
Existing models address this challenge through specialized encoders for different data types.
Tokenization-based sequence models also accommodate heterogeneous data by mapping numerical, categorical, and textual field values to tokens in a shared vocabulary, enabling mixed-type transaction records to be processed as unified token sequences~\citep{ostroukhov2026pragmarevolutfoundationmodel}.
Sequence and Transformer-based models encode behavioral histories, graph models capture entity interactions, tabular models handle structured numerical and categorical fields, and multimodal or LLM-based methods incorporate text, logs, policies, and dispute documents~\citep{Zhang_2023,yeh2026treasurevisapaymentfoundation,dou2026transactiongpt,fadeev2025lattelearningalignedtransactions,ostroukhov2026pragmarevolutfoundationmodel,raman2026large}. In this setting, multimodality is not limited to combining text with structured records; it also includes aligning transaction-level tabular attributes, event sequences, heterogeneous account--merchant--device graphs, and noisy operational or compliance artifacts. 
At the data level, the Multimodal Banking Dataset provides a large-scale public benchmark containing transactions, geolocations, and support dialogues from more than two million banking clients \citep{mollaev2025multimodalbankingdatasetunderstanding}.
Transaction foundation models also introduce designs for multimodal temporal-tabular data~\citep{dou2026transactiongpt}, high-cardinality categorical modeling~\citep{yeh2026treasurevisapaymentfoundation,raman2026large}, and field-level feature interactions~\citep{ostroukhov2026pragmarevolutfoundationmodel}.
The Open Banking Foundational Model provides an example of this direction by combining structured transaction attributes with unstructured textual descriptions under a masked-language-modeling objective, showing that multimodal transaction representations can support learning in data-scarce open-banking settings~\citep{polleti2025open}.

\textbf{Future direction.}
Future transaction foundation models should learn how to represent, align, and interact across heterogeneous modalities. 
A unified LLM-based approach could integrate modality-specific
representations and retrieved context to support instruction following
and reasoning across transaction tasks.
Potential directions include modality-specific encoders, shared embedding spaces, cross-attention modules, retrieval-augmented context, and instruction-based interfaces that connect structured transaction records with text, behavioral histories, operational evidence, and policy knowledge. A key goal is to build unified transaction representations that can handle heterogeneous, relational, noisy, and sparse signals while preserving modality-specific information needed for downstream reasoning.
Another direction is to design tokenization schemes and vocabularies tailored to the characteristics of transaction data, pretraining objectives, and downstream tasks.
One possible avenue is to explore graph foundation models that pretrain reusable relational representations on large-scale heterogeneous and temporal transaction graphs. Such models could complement existing task-specific approaches, although their potential depends on addressing challenges such as cross-schema alignment, inductive generalization to emerging entities and relations, and transfer across transaction domains.
Relational foundation models offer another direction for extending transaction sequence modeling. KumoRFM-2 jointly processes connected tables while preserving temporal consistency~\citep{hudovernik2026kumorfm2scalingfoundationmodels}. Future payment models could combine this relational approach with temporal sequence encoders to jointly capture behavioral histories and dependencies across user, account, merchant, and transaction tables.

\subsection{Domain Dependence and Task Heterogeneity}

\textbf{Challenge.}
Transaction semantics are strongly domain-dependent. The same behavior may have different meanings across financial institutions, payment channels, geographic markets, merchant categories, and customer segments. Existing transaction or tabular foundation-model efforts target different settings, including card payment and merchant processing systems~\citep{yeh2026treasurevisapaymentfoundation}, personal financial-habit modeling~\citep{braithwaite2026spendingneedsattentionmodeling}, general tabular prediction~\citep{grinsztajn2026tabpfn3technicalreport}, and zero-shot transaction prediction~\citep{kamalaruban2026mint}. These differences reflect distinct payment rails, data schemas, operational objectives, and decision contexts. They also lead to heterogeneous downstream tasks, including transaction classification, entity retrieval, evidence-based explanation, synthetic transaction generation, behavioral simulation, and operational decision support.

\textbf{Current solutions.}
Current approaches often specialize models for particular institutions, payment rails, or downstream objectives. For example, financial-habit models focus on personal spending behavior~\citep{braithwaite2026spendingneedsattentionmodeling}, payment foundation models target large-scale transaction understanding~\citep{yeh2026treasurevisapaymentfoundation,dou2026transactiongpt}, and tabular foundation models address broader structured prediction tasks~\citep{grinsztajn2026tabpfn3technicalreport}. These models demonstrate the value of large-scale pretraining, but their transferability across payment domains remains an open question.
Industry systems illustrate the trade-off between reusable representations and task-specific specialization. Plaid emphasizes cross-institution transaction enrichment and semantic normalization~\citep{plaid2026transactionfm,chetlapalli2026sequential}, Feedzai focuses on financial-crime workflows across multiple risk domains~\citep{feedzai2026riskfm}, and Razorpay adapts a shared payment backbone to several decision points within the payment journey~\citep{razorpay2026vulcan}.

\textbf{Future direction.}
Future systems need to balance generalization and specialization. A general transaction foundation model should capture broad behavioral regularities, while domain-specific adapters, task-specific heads, or downstream-task-specific fine-tuning can preserve local policies, operational constraints, and risk preferences. Deciding when to use a general model and when to rely on a specialized domain-specific model remains a central design challenge.
A related question is whether payment-specific capabilities require a specialized transaction foundation model or can be achieved through a general-purpose LLM equipped with a payment-specific harness comprising transaction retrieval, financial tools, behavioral memory, and policy-based validation. Future work should examine when such a harness can effectively combine an LLM’s semantic and commonsense knowledge with payment-specific evidence, when transaction-native pretraining provides additional benefits, and how the two approaches can be integrated. Comparisons should consider predictive quality, numerical and temporal fidelity, cross-domain transfer, update cost, and inference efficiency under matched data-access and deployment constraints.

\subsection{Scarce Supervision and Synthetic Data}

\textbf{Challenge.}
High-quality supervision for transaction data modeling is scarce and costly to obtain. Beyond standard class labels, transaction tasks involving reasoning and decision support may require richer supervision, such as expert explanations, investigation traces, reasoning chains, human feedback, reward signals, and evidence-grounded decisions. These signals are difficult to collect at scale because they often depend on manual review, regulatory expertise, delayed outcomes, or sensitive internal policies. As a result, models trained only on easily available labels may learn narrow task shortcuts rather than general transaction reasoning capabilities.

\textbf{Current solutions.}
Existing work partially addresses supervision scarcity through self-supervised pretraining, weak supervision, synthetic data generation, and simulation. Diffusion models~\citep{sattarov2023findiffdiffusionmodelsfinancial} and constrained tabular generative models~\citep{cardei2025constrained} can synthesize structured payment records, while multi-agent AML simulators can generate realistic laundering scenarios for controlled experimentation~\citep{huda2025amlnetknowledgebasedmultiagentframework}.
PersonaLedger combines persona-conditioned LLM generation with rule-grounded feedback to produce realistic transaction streams, while FINESSE uses agent-based simulation to generate multimodal financial event sequences for controlled benchmarking \citep{yuan2026personaledgergeneratingrealisticfinancial,farnan2026finesseagentbasedsimulatorbenchmark}.
Foundation purchasing and transaction models also use generative or self-supervised objectives to exploit unlabeled transaction histories~\citep{Skalski_2023,dou2026transactiongpt}.
In broader language-model research, reinforcement learning fine-tuning (RLFT) adapts pretrained models using reward signals learned from human preferences or computed through verifiable rules~\citep{ouyang2022traininglanguagemodelsfollow,Guo_2025}.

\textbf{Future direction.}
One direction is to develop validated synthetic data pipelines for transaction data modeling, including simulated transaction histories, synthetic AML scenarios, generated explanations,
reward annotations,
and counterfactual payment cases.
Beyond static dataset generation, interactive financial simulators could provide controllable environments for training and evaluating transaction agents or reinforcement-learning policies \citep{yuan2026personaledgergeneratingrealisticfinancial,farnan2026finesseagentbasedsimulatorbenchmark}.
These data can expand coverage of rare behaviors and support controlled evaluation, but they must be carefully audited to avoid unrealistic artifacts or synthetic reasoning traces that fail to transfer to real payment environments.

\subsection{Non-Stationarity, Delayed Feedback, and Continual Learning}

\textbf{Challenge.}
Payment environments are inherently non-stationary. Consumer behavior, products, regulations, merchant populations, and fraud strategies evolve continuously, creating persistent concept drift~\citep{Lu_2018}. Fraud and risk labels are often delayed because outcomes may only become available after disputes, chargebacks, or manual investigations. These labels are also affected by historical decision policies, since declined or blocked transactions do not reveal their true counterfactual outcomes. This non-stationarity directly affects data curation, model evaluation, and model retraining.

\textbf{Current solutions.}
Current systems use temporal validation, rolling-window features, online learning, streaming models, recalibration, and periodic retraining to reduce the impact of distribution shift~\citep{Lu_2018}. Sequence models, including time-aware transaction Transformers~\citep{aminian2025fraudtransformertimeawaregpttransaction}, and graph-based models~\citep{lu2022brightgraphneural} provide complementary building blocks for transaction modeling under evolving behavior.

\textbf{Future direction.}
Continual and streaming transaction foundation models should separate a slowly updated global backbone from lightweight online components that adapt to recent traffic. Parameter-efficient adapters, modular experts, 
drift-aware memory, incremental graph updates, and continuously recalibrated output layers could enable adaptation without repeatedly retraining the entire foundation model.

\subsection{Online Serving and Deployment Constraints}

\textbf{Challenge.}
Deployment in online streaming environments imposes strict systems constraints. Many payment, fraud, and risk decisions lie on the critical path of transaction processing and must be completed under stringent latency, throughput, availability, and cost requirements~\citep{lu2022brightgraphneural,Daksa2025ACS}. These constraints make it difficult to invoke computationally intensive Transformer, graph, multimodal, retrieval, or agentic models for every incoming transaction. Streaming inputs may also arrive late, out of order, or more than once, creating inconsistencies between event-time information and the state available for prediction~\citep{fragkoulis2023surveyevolutionstreamprocessing}.

\textbf{Current solutions.}
Existing online-serving solutions often separate expensive representation learning from lightweight real-time scoring. Sequence, graph, or multimodal encoders can precompute and cache user, merchant, account, or device embeddings, while online services combine these embeddings with fresh transaction features for low-latency prediction~\citep{lu2022brightgraphneural,Daksa2025ACS}.
PANTHER follows this design by caching pretrained user-profile embeddings offline and combining them with current transaction context, recent behavioral patterns, and prediction-deviation features through a lightweight online classifier~\citep{li2025panthergenerativepretraininglanguage}.
PersonaAgent keeps LLM-based persona-protocol design offline, while online scoring uses deterministic memory lookup and a lightweight adapter to augment frozen detectors. Its persona memory can be refreshed without updating detector parameters, allowing behavioral evidence to be updated independently of detector release cycles~\citep{fang2026personaagent}.
Streaming systems maintain rolling aggregates, velocity features, and incremental behavioral or graph states to avoid recomputing long histories or large neighborhoods for every transaction~\citep{fragkoulis2023surveyevolutionstreamprocessing,aminian2025fraudtransformertimeawaregpttransaction}. Systems may also use selective invocation, where costly foundation-model, retrieval, graph, or agentic components are called only for uncertain, high-value, or high-risk cases~\citep{lu2022brightgraphneural,Daksa2025ACS}.
Developer-oriented systems such as NVIDIA's transaction foundation model blueprint highlight the practical importance of GPU-accelerated tokenization, scalable pretraining, embedding extraction, and lightweight downstream scoring for fraud detection~\citep{nvidia2026transactionblueprint}.

\textbf{Future direction.}
Future work could explore how latency and throughput constraints can inform model architecture and training strategies for real-time deployment. Future transaction foundation models may rely on cascaded architectures, model distillation, quantization, speculative execution, asynchronous feature enrichment, cached entity representations, and incremental state updates. Reliable deployment must jointly consider predictive quality, tail latency, throughput, state freshness, fault tolerance, availability, scalability, and serving cost.
An emerging direction is to evaluate decision models and APIs, such as Jev~\citep{typesafe2026jev}, OpenAI's Decisions API \citep{openai2026decisions}, and Perplexity's decision models \citep{perplexity2026decisions}, as components for transaction scoring and routing.
Another direction is domain-specific modeling for payment risk,
including LLM fine-tuning in VRLLM~\citep{dou2026vrllmturningllmspowerful},
large-scale transaction pretraining in Stripe's Payments Foundation
Model~\citep{stripe2025foundationmodel},
retrieval-augmented in-context learning in
FinFRE-RAG~\citep{tan2026understandingstructuredfinancialdata},
and outcome-supervised rule adaptation in
SR-Fraud~\citep{tan2026srfraudoutcomesupervisedreflectivellm}.
Future work should compare these systems with transaction-native predictors under matched latency and cost budgets, while measuring probability calibration, robustness to distribution shift, and the utility of abstention or escalation to human review.

\subsection{Privacy, Security, and Trustworthy Decisioning}

\textbf{Challenge.}
Privacy, security, and trustworthiness requirements are unusually stringent. Transaction data contain sensitive payment and behavioral information, while cross-institutional collaboration is often limited by regulation and organizational boundaries. Foundation models may memorize rare records, expose sensitive information through embeddings or generated outputs, or propagate corrupted signals through graph and retrieval components. Because their outputs can directly affect payment approval, customer access, and financial loss, transaction foundation models must be calibrated, auditable, robust, and grounded in valid evidence. Explainability becomes more difficult when foundation models provide embeddings to downstream classifiers: attributing a prediction to embedding dimensions does not directly reveal which historical behaviors or entity relationships informed the decision.

\textbf{Current solutions.}
Federated learning, secure aggregation, differential privacy, and secure multi-party computation provide mechanisms for privacy-preserving collaboration among banks, merchants, processors, and payment networks without direct exchange of sensitive raw records. Privacy-preserving collaboration is needed across the full transaction-model lifecycle, including pretraining, fine-tuning, evaluation, and downstream adoption. Model interpretation and decision explanation are also increasingly important, especially for agentic transaction systems where tool calls, retrieved evidence, intermediate actions, and final decisions must be aligned and auditable~\citep{li2026agent,nian2026auditableagents}.
Existing approaches use feature attribution and graph-based explanations to highlight influential transaction attributes and entity relationships, supporting human review of fraud predictions~\citep{jethani2022fastshaprealtimeshapleyvalue,rao2020xfraud}.

\textbf{Future direction.}
Future transaction foundation models should combine privacy-preserving training with auditable inference and evidence-grounded explanation. Institution-specific adapters or federated fine-tuning mechanisms may preserve local policies and market characteristics while a shared backbone captures general transaction behavior. For agentic systems, safe tool use, complete audit trails, calibrated uncertainty, and faithful explanations will be necessary for trustworthy deployment. Interpretability research should further evaluate whether explanations faithfully reflect the signals driving model predictions and remain stable under changes in transaction context.

\subsection{Auto-Research and Self-Evolving Systems}

\textbf{Challenge.}
Auto-research and self-evolving systems offer a potential route to training and updating transaction foundation models. However, their application to payment systems introduces additional evaluation and governance risks. Auto-research systems may repeatedly overfit to fixed transaction benchmarks, introduce target leakage from future events or delayed payment outcomes, or select statistically spurious improvements when conducting large numbers of automated experiments~\citep{lu2024aiscientistfullyautomated}. Self-evolving systems may further optimize narrow reward signals, such as fraud detection accuracy or authorization rates, while degrading calibration, fairness, latency, privacy, or regulatory compliance~\citep{gao2026surveyselfevolvingagentswhat,zhang2026darwingodelmachineopenended}. These risks may be amplified by feedback loops because payment authorization and fraud intervention decisions influence which transaction outcomes are subsequently observed.

\textbf{Current solutions.}
Automated scientific discovery systems demonstrate pipelines for idea generation, experiment design, code execution, result analysis, and iterative refinement~\citep{lu2024aiscientistfullyautomated}. These capabilities suggest a possible direction for automating transaction foundation-model development, including the exploration of transaction representations, pretraining objectives, and model-update strategies. Their application to payment systems nevertheless requires evaluation that accounts for temporal dependencies, delayed transaction outcomes, and operational constraints.

\textbf{Future direction.}
Future research directions include building reliable environments for automated payment intelligence research, supported by well-curated golden datasets, leakage-free temporal splits, realistic payment tasks, and evaluation protocols that reflect deployment constraints. Transaction research sandboxes represent a potential direction for providing controlled access to transaction data and modeling tools, reproducible experiment states, and isolated evaluation procedures. DeepSeek Elastic Compute provides a relevant infrastructure example through its support for stateful sandbox execution, versioned environments, and fine-grained access control~\citep{huang2026deepseekelasticcomputedsec}. Automatically proposed model updates require independent validation on temporally separated transaction data under realistic payment constraints and explicit safety criteria. Versioning, auditability, reproducibility, rollback, and human approval support controlled deployment. Longer-term directions include scaling transaction foundation models and improving their transferability, adaptability, efficiency, privacy, and reliability.

\subsection{Agentic System and Agentic Payment}

\textbf{Challenge.}
Agentic transaction systems integrate foundation models, predictive models, memory, and tools into payment decision-making workflows, requiring reliable coordination under evolving transaction patterns and strict latency constraints. Further challenges arise when personal agents initiate payments on users' behalf. Agent intent may be ambiguous or misaligned with user instructions, and verifying agent identity alone does not establish authorization for a specific payment. Moreover, automated and evolving transaction patterns of personal agents may be poorly captured by models trained on human payment behavior, complicating the detection of unauthorized transactions or agent compromise.

\textbf{Current solutions.}
Existing work explores agentic systems for transaction decision-making, behavioral simulation, and commerce evaluation.
SR-Fraud combines a frozen LLM decision agent with offline reflection and deterministic verification, allowing validated fraud knowledge to adapt to changing payment streams~\citep{tan2026srfraudoutcomesupervisedreflectivellm}.
PersonaAgent integrates offline LLM agents with online anomaly classifiers: agents design a protocol for constructing refreshable multi-entity persona memory, while a lightweight online adapter retrieves behavioral evidence to augment frozen classifiers~\citep{fang2026personaagent}.
Together, these approaches illustrate how foundation-model reasoning and online prediction can be coordinated within agentic decision-making systems.

Agent-based simulation provides a complementary approach to generating transaction data. Capital One's FINESSE models interactions among customers, merchants, and banks to generate interdependent transaction, payment, account-state, and policy-event sequences. Its synthetic benchmark supports fraud detection, balance forecasting, missed-payment prediction, and next-event prediction~\citep{farnan2026finesseagentbasedsimulatorbenchmark}.

For agentic commerce, the Visa Agentic Commerce Benchmark evaluates shopping assistants through interactions with simulated customers in a controlled marketplace. It tests whether agents uncover customer requirements and reach an appropriate purchase or no-purchase decision~\citep{visa2026agenticcommercebenchmark}.
Visa's Trusted Agent Protocol provides infrastructure for merchants to verify trusted agents and distinguish browsing from payment requests through cryptographically signed messages~\citep{visa2025trustedagentprotocol}.

\textbf{Future direction.}
Future research directions include extending agent-based transaction simulations to complete payment workflows, covering authorization, execution, and post-payment outcomes. Promising approaches include developing structured intent representations that translate user instructions into verifiable payment constraints, such as budgets, permitted recipients, and approval requirements; integrating agent identity verification with delegated authority and revocable payment permissions for authorization-aware risk scoring; and jointly modeling users' and personal agents' evolving transaction behavior to detect agent compromise and deviations from authorized intent. Comprehensive evaluation requires measuring payment completion, intent alignment, fraud resistance, and user control.

\section{Conclusion}
\label{sec:conclusion}

Payment Transaction Foundation Models (PTFMs) are emerging as a promising paradigm for unified intelligence across financial and payment systems. From a \emph{Data--Model--Task} perspective, this paper reviewed how heterogeneous transaction data, including text, tabular records, graphs, and temporal sequences, interact with different foundation-model architectures, pretraining strategies, and downstream applications. Our analysis suggests that different model families provide complementary strengths, and that future PTFMs will likely integrate multimodal, temporal, graph-based, retrieval, and agentic components within a shared representation and reasoning framework for diverse tasks such as classification, retrieval, explanation, generation, simulation, and operational decision support.

Despite rapid progress, important challenges remain, including heterogeneous data integration, cross-domain generalization, scarce high-quality supervision, concept drift, delayed feedback, real-time deployment, privacy, robustness, interpretability, and regulatory compliance. Emerging directions such as validated synthetic data generation, continual adaptation, causal reasoning, privacy-preserving collaboration, autoresearch, and controlled self-evolution may further improve the flexibility and autonomy of PTFMs, but they also require strict validation, auditability, human oversight, and clear separation between experimentation and production.

Ultimately, the success of PTFMs should be evaluated not only by predictive performance, but also by their scalability, transferability, trustworthiness, and operational reliability under realistic payment-system constraints. We hope this paper provides a useful foundation for future research toward more unified, adaptive, and trustworthy payment transaction intelligence systems.
\section{Additional Details}
\label{sec:appendix_details}


\begingroup
\small
\setlength{\tabcolsep}{4pt}
\renewcommand{\arraystretch}{1.15}

\begin{longtable}{
    @{}
    l
    >{\raggedright\arraybackslash}p{0.13\textwidth}
    >{\raggedright\arraybackslash}p{0.39\textwidth}
    >{\raggedright\arraybackslash}p{0.17\textwidth}
    @{}
}
\caption[Models and Milestones in Figure~\ref{fig:evo_tree}.]{Models and milestones  shown in Figure~\ref{fig:evo_tree}, their
associated companies, and corresponding publications.
Gray rows denote industry reports, blog posts, whitepapers,
news releases, or official model pages; unshaded rows denote
research papers, including preprints and research technical reports.
Companies indicate the associated industry organizations rather
than an exhaustive list of author affiliations. \texttt{Txn.}\ and \texttt{Repr.}\ abbreviate \texttt{transaction} and \texttt{representation}, respectively.}
\label{tab:evolution-model-names}\\

\toprule
Abbreviation & Company & Paper / Report Title & Citation \\
\midrule
\endfirsthead

\toprule
Abbreviation & Company & Paper / Report Title & Citation \\
\midrule
\endhead

\bottomrule
\endfoot

FATA-Trans
& Visa
& FATA-Trans: Field And Time-Aware Transformer for Sequential Tabular Data
& \citep{Zhang_2023} \\

\rowcolor{industrygray}
Payments Foundation Model
& Stripe
& Stripe accelerates the utility of AI and stablecoins with major launches
& \citep{stripe2025foundationmodel} \\

\rowcolor{industrygray}
BehaviorGPT-v1
& Unbox AI
& A Foundation Model for Consumption, Transactions, and Actions:
The Inception of BehaviorGPT
& \citep{unbox2025behaviorgpt} \\

TransactionGPT
& Visa
& TransactionGPT
& \citep{dou2026transactiongpt,10.1145/3770855.3818496} \\

TREASURE
& Visa
& TREASURE: The Visa Payment Foundation Model for High-Volume Transaction Understanding
& \citep{yeh2026treasurevisapaymentfoundation} \\

PRAGMA
& Revolut
& PRAGMA: Revolut Foundation Model
& \citep{ostroukhov2026pragmarevolutfoundationmodel} \\

\rowcolor{industrygray}
NeoLDM
& NeoSpace
& NeoLDM --- Large Data Models
& \citep{neospace_neoldm} \\

Multimodal Event FM
& Sber
& A Foundation Model for Multimodal Event Sequences in Financial Applications
& \citep{Rusakov_2026} \\

\rowcolor{industrygray}
Atum
& Lloyds Banking Group
& Introducing Atum: A Foundation Model for Banking
& \citep{lloyds2026atum} \\

TallierLTM
& Featurespace
& Towards a Foundation Purchasing Model: Pretrained Generative Autoregression on Transaction Sequences
& \citep{Skalski_2023} \\

Universal Txn.\ Repr.
& Sber
& Learning Transactions Representations for Information Management in Banks:
Mastering Local, Global, and External Knowledge
& \citep{bazarova2025learningtransactionsrepresentationsinformation} \\

STEP
& Capital One
& A Simple Baseline for Predicting Events with Auto-regressive Tabular Transformers
& \citep{stein2024simple} \\

nuFormer
& Nubank
& Your Spending Needs Attention: Modeling Financial Habits with Transformers
& \citep{braithwaite2026spendingneedsattentionmodeling} \\

FraudTransformer
& HSBC
& FraudTransformer: Time-Aware GPT for Transaction Fraud Detection
& \citep{aminian2025fraudtransformertimeawaregpttransaction} \\

PANTHER
& WeChat Pay
& PANTHER: Generative Pretraining Beyond Language for Sequential User Behavior Modeling
& \citep{li2025panthergenerativepretraininglanguage} \\

Open Banking FM
& Trustly
& Open Banking Foundational Model: Learning Language Representations from Few Financial Transactions
& \citep{polleti2025open} \\

\rowcolor{industrygray}
Foundation Risk Model
& Sardine
& Building a Foundation Risk Model
& \citep{sardine2026foundationrisk} \\

\rowcolor{industrygray}
EWE-1
& sistemalabs
& Introducing EWE-1
& \citep{sistemalabs2026ewe} \\

PDT
& Visa
& PDT: Pretrained Dual Transformers for Time-aware Bipartite Graphs
& \citep{dai2023pdt} \\

MSDP
& Ant Group
& Robust User Behavioral Sequence Representation via Multi-scale Stochastic Distribution Prediction
& \citep{10.1145/3583780.3614714} \\

\rowcolor{industrygray}
Transaction FM
& Plaid
& Building a Transaction Foundation Model to Power Intelligent Finance
& \citep{plaid2026transactionfm} \\

Scalable Txn.\ Repr.
& JPMorgan Chase
& Scalable Representation Learning for Multimodal Tabular Transactions
& \citep{raman2024scalablerepresentationlearningmultimodal} \\

LLM4ES
& Sber
& LLM4ES: Learning User Embeddings from Event Sequences via Large Language Models
& \citep{shestov2025llm4eslearninguserembeddings} \\

LATTE
& Sber
& LATTE: Learning Aligned Transactions and Textual Embeddings for Bank Clients
& \citep{fadeev2025lattelearningalignedtransactions} \\

SeqLLM
& WeChat Pay
& SeqLLM: Augmenting LLMs with Behavioral-Sequence Modeling for High-Stakes Decisions at WeChat Pay
& \citep{li2026seqllmaugmentingllmsbehavioralsequence} \\

MINT
& Visa
& MINT: A Universal Zero-Shot Predictor for Transaction Data
& \citep{kamalaruban2026mint} \\

FinFRE-RAG
& Coinbase
& Understanding Structured Financial Data with LLMs: A Case Study on Fraud Detection
& \citep{tan2026understandingstructuredfinancialdata} \\

SR-Fraud
& Coinbase
& SR-Fraud: An Outcome-Supervised Reflective LLM Agent Framework for Non-Stationary Payment Fraud Detection
& \citep{tan2026srfraudoutcomesupervisedreflectivellm} \\

VRLLM
& Visa
& VRLLM: Turning LLMs into Powerful Tabular Classifiers
& \citep{dou2026vrllmturningllmspowerful} \\

PersonaAgent
& Visa
& PersonaAgent: Retrieval-Augmented Transaction Anomaly
Scoring with Refreshable Multi-Entity Persona Memory
& \citep{fang2026personaagent} \\

TabPFN-3
& Prior Labs
& TabPFN-3: Technical Report
& \citep{grinsztajn2026tabpfn3technicalreport} \\

Kumo Tabular
& NVIDIA
& NVIDIA Kumo Tabular: Pushing the Accuracy-Efficiency Frontier for Tabular Prediction
& \citep{qu2026nvidiakumotabularpushing} \\

KumoRFM-2
& NVIDIA
& KumoRFM-2: Scaling Foundation Models for Relational Learning
& \citep{hudovernik2026kumorfm2scalingfoundationmodels} \\

\rowcolor{industrygray}
ATOM
& RBC Borealis
& ATOM Foundation Model
& \citep{rbcborealis_atom} \\

\rowcolor{industrygray}
Large Tabular Model
& Mastercard
& Meet Mastercard's New Generative AI Model
& \citep{mastercard2026ltm} \\

\rowcolor{industrygray}
RiskFM
& Feedzai
& Feedzai Unveils RiskFM AI Foundation Model
& \citep{feedzai2026riskfm} \\

Large Payments Model
& JPMorgan Chase
& Large Payments Model
& \citep{raman2026large} \\

\rowcolor{industrygray}
Vulcan
& Razorpay
& Vulcan: How Razorpay Built a Foundation Model for Payment Decisions
& \citep{razorpay2026vulcan} \\

\end{longtable}
\endgroup

\begingroup
\small
\setlength{\tabcolsep}{4pt}
\renewcommand{\arraystretch}{1.15}

\begin{longtable}{
    @{}
    l
    >{\raggedright\arraybackslash}p{0.13\textwidth}
    >{\raggedright\arraybackslash}p{0.43\textwidth}
    >{\raggedright\arraybackslash}p{0.20\textwidth}
    @{}
}
\caption[Models and Methods in Figure~\ref{fig:archetypes}]{Models and methods in Figure~\ref{fig:archetypes},
their associated companies, and corresponding publications.
Gray rows denote industry online publications; unshaded rows
denote research papers. Companies indicate the associated industry
organizations rather than an exhaustive list of author affiliations.}
\label{tab:archetype-references}\\

\toprule
Abbreviation & Company & Paper / Report Title & Citation \\
\midrule
\endfirsthead

\toprule
Abbreviation & Company & Paper / Report Title & Citation \\
\midrule
\endhead

\bottomrule
\endfoot

TallierLTM
& Featurespace
& Towards a Foundation Purchasing Model: Pretrained Generative Autoregression on Transaction Sequences
& \citep{Skalski_2023} \\

Sber Event FM
& Sber
& A Foundation Model for Multimodal Event Sequences in Financial Applications
& \citep{Rusakov_2026} \\

TREASURE
& Visa
& TREASURE: The Visa Payment Foundation Model for High-Volume Transaction Understanding
& \citep{yeh2026treasurevisapaymentfoundation} \\

FATA
& Visa
& FATA-Trans: Field And Time-Aware Transformer for Sequential Tabular Data
& \citep{Zhang_2023} \\

PRAGMA
& Revolut
& PRAGMA: Revolut Foundation Model
& \citep{ostroukhov2026pragmarevolutfoundationmodel} \\

TransactionGPT
& Visa
& TransactionGPT
& \citep{dou2026transactiongpt,10.1145/3770855.3818496} \\

LPM
& JPMorgan Chase
& Large Payments Model
& \citep{raman2026large} \\

STEP
& Capital One
& A Simple Baseline for Predicting Events with Auto-regressive Tabular Transformers
& \citep{stein2024simple} \\

PANTHER
& WeChat Pay
& PANTHER: Generative Pretraining Beyond Language for Sequential User Behavior Modeling
& \citep{li2025panthergenerativepretraininglanguage} \\

nuFormer
& Nubank
& Your Spending Needs Attention: Modeling Financial Habits with Transformers
& \citep{braithwaite2026spendingneedsattentionmodeling} \\

FraudTfm
& HSBC
& FraudTransformer: Time-Aware GPT for Transaction Fraud Detection
& \citep{aminian2025fraudtransformertimeawaregpttransaction} \\

MINT
& Visa
& MINT: A Universal Zero-Shot Predictor for Transaction Data
& \citep{kamalaruban2026mint} \\

tab.LLM
& JPMorgan Chase
& Scalable Representation Learning for Multimodal Tabular Transactions
& \citep{raman2024scalablerepresentationlearningmultimodal} \\

LATTE
& Sber
& LATTE: Learning Aligned Transactions and Textual Embeddings for Bank Clients
& \citep{fadeev2025lattelearningalignedtransactions} \\

SeqLLM
& WeChat Pay
& SeqLLM: Augmenting LLMs with Behavioral-Sequence Modeling for High-Stakes Decisions at WeChat Pay
& \citep{li2026seqllmaugmentingllmsbehavioralsequence} \\

VRLLM
& Visa
& VRLLM: Turning LLMs into Powerful Tabular Classifiers
& \citep{dou2026vrllmturningllmspowerful} \\

PDT
& Visa
& PDT: Pretrained Dual Transformers for Time-aware Bipartite Graphs
& \citep{dai2023pdt} \\

MSDP
& Ant Group
& Robust User Behavioral Sequence Representation via Multi-scale Stochastic Distribution Prediction
& \citep{10.1145/3583780.3614714} \\

TabPFN-3
& Prior Labs
& Tabpfn-3: Technical report
& \citep{grinsztajn2026tabpfn3technicalreport}\\

Kumo Tabular
& NVIDIA
& NVIDIA Kumo Tabular: Pushing the Accuracy-Efficiency Frontier for Tabular Prediction
& \citep{qu2026nvidiakumotabularpushing} \\

KumoRFM-2
& NVIDIA
& KumoRFM-2: Scaling Foundation Models for Relational Learning
& \citep{hudovernik2026kumorfm2scalingfoundationmodels} \\

LoRA
& ---
& LoRA: Low-Rank Adaptation of Large Language Models
& \citep{hu2021loralowrankadaptationlarge} \\

GRU
& ---
& Learning Phrase Representations using RNN Encoder-Decoder for Statistical Machine Translation
& \citep{cho2014learningphraserepresentationsusing} \\

\end{longtable}
\endgroup

\begin{table}[!thbp]
\centering
\caption[Models and Methods in Figure~\ref{fig:graph_archetypes}]{Models and methods referenced in the graph archetypes shown in Figure~\ref{fig:graph_archetypes}.}
\label{tab:graph-method-references}
\small
\setlength{\tabcolsep}{5pt}
\renewcommand{\arraystretch}{1.15}
\begin{tabularx}{\textwidth}{
    @{}
    >{\raggedright\arraybackslash}p{0.20\textwidth}
    >{\raggedright\arraybackslash}X
    >{\raggedright\arraybackslash}p{0.16\textwidth}
    @{}
}
\toprule
Model / Method & Full Title & Reference \\
\midrule

Graph-based AML$^{*}$
& Provably Powerful Graph Neural Networks for Directed Multigraphs
& \citep{egressy2024provablypowerfulgraphneural} \\

FIW-GNN
& FIW-GNN: A Heterogeneous Graph-Based Learning Model
for Credit Card Fraud Detection
& \citep{10302538} \\

DyHDGE
& DyHDGE: Dynamic heterogeneous transaction graph embedding
for safety-centric fraud detection in financial scenarios
& \citep{WANG2024486} \\

Multi-relational GNN$^{*}$
& Anti-Money Laundering in Cryptocurrency via
Multi-Relational Graph Neural Network
& \citep{hyun2023anti} \\

ULTRA
&Towards Foundation Models for Knowledge Graph Reasoning
& \citep{galkin2024foundationmodelsknowledgegraph}\\

FiFrauD
& FiFrauD: Unsupervised Financial Fraud Detection
in Dynamic Graph Streams
& \citep{10.1145/3641857} \\

THeGCN
& THeGCN: Temporal Heterophilic Graph Convolutional Network
& \citep{yan2025thegcntemporalheterophilicgraph} \\

STG-DGR
& STG-DGR: Fraud Detection on Streaming Transaction Graphs
with Diffusion-based Generative Replay
& \citep{10.1145/3774904.3792195} \\

GAGNN
& Anti-Money Laundering by Group-Aware Deep Graph Learning
& \citep{10114503} \\

AMAP
& Towards learning to discover money laundering sub-network
in massive transaction network
& \citep{chai2023towards} \\

STA-GT
& Transaction Fraud Detection via
Spatial-Temporal-Aware Graph Transformer
& \citep{tian2023transactionfrauddetectionspatialtemporalaware} \\

FraudGT
& FraudGT: A Simple, Effective, and Efficient Graph
Transformer for Financial Fraud Detection
& \citep{10.1145/3677052.3698648} \\

UniGraph
& UniGraph: Learning a Unified Cross-Domain Foundation Model
for Text-Attributed Graphs
& \citep{he2025unigraphlearningunifiedcrossdomain} \\

KumoRFM-2
& KumoRFM-2: Scaling Foundation Models for Relational Learning
& \citep{hudovernik2026kumorfm2scalingfoundationmodels} \\
\bottomrule
\end{tabularx}
\vspace{3pt}
\begin{minipage}{\textwidth}
\footnotesize
$^{*}$Unofficial model abbreviations.\\
\end{minipage}
\end{table}

\clearpage
\bibliographystyle{unsrtnat}
\bibliography{refs}

\end{document}